\documentclass[12pt]{article}

\usepackage[margin=1in]{geometry}

\usepackage{setspace}

\usepackage{graphicx}

\usepackage{enumitem}

\usepackage{microtype}
\usepackage{subfigure}
\usepackage{booktabs}
\usepackage{comment}
\usepackage{wrapfig}
\usepackage{array}
\usepackage{arydshln}
\usepackage{enumitem}
\usepackage{multirow}
\usepackage{url}
\usepackage{natbib}
\usepackage{authblk}

\usepackage{float}
\RequirePackage[colorlinks,citecolor=blue,linkcolor=blue,urlcolor=blue,pagebackref]{hyperref}

\usepackage{amsmath}
\usepackage{amssymb}
\usepackage{mathtools}
\usepackage{amsfonts}
\usepackage{bm}
\usepackage{bbm}

\usepackage{algorithm}
\usepackage{algorithmic}

\def\1{\bm{1}}

\def\rmd{{\mathrm{d}}}

\def\rmp{{\mathrm{p}}}

\def\bmb{{\bm{b}}}

\def\bmX{{\bm{X}}}

\def\bmphi{{\bm{\phi}}}

\DeclareMathAlphabet{\mathsfit}{\encodingdefault}{\sfdefault}{m}{sl}
\SetMathAlphabet{\mathsfit}{bold}{\encodingdefault}{\sfdefault}{bx}{n}

\def\calG{{\mathcal{G}}}
\def\calH{{\mathcal{H}}}
\def\calI{{\mathcal{I}}}

\def\calW{{\mathcal{W}}}
\def\calX{{\mathcal{X}}}

\newcommand{\E}{\mathbb{E}}

\newcommand{\R}{\mathbb{R}}

\newcommand{\Var}{\mathrm{Var}}

\DeclareMathOperator*{\argmin}{arg\,min}

\newcommand{\p}[1]{\left(#1\right)}
\newcommand{\sqb}[1]{\left[#1\right]}
\newcommand{\cb}[1]{\left\{#1\right\}}

\newcommand{\bigp}[1]{\big(#1\big)}
\newcommand{\bigsqb}[1]{\big[#1\big]}
\newcommand{\bigcb}[1]{\big\{#1\big\}}

\newcommand{\Bigp}[1]{\Big(#1\Big)}

\newcommand{\Biggp}[1]{\Bigg(#1\Bigg)}

\newcommand{\abs}[1]{\left|#1\right|}

\newcommand{\norm}[1]{\left\|#1\right\|}

\usepackage{amsthm}

\theoremstyle{plain}

\newtheorem{theorem}{Theorem}[section]
\newtheorem{lemma}[theorem]{Lemma}

\newtheorem{corollary}[theorem]{Corollary}
\newtheorem{proposition}[theorem]{Proposition}

\newtheorem{assumption}{Assumption}[section]

\usepackage[textsize=tiny]{todonotes}
\usepackage{multirow}
\usepackage{wrapfig}
\usepackage{subfigure}
\usepackage{tabularx}

\usepackage{xcolor}
\newcount\Comments  
\newcommand{\kibitz}[2]{\ifnum\Comments=1\textcolor{#1}{#2}\fi}

\usepackage{listings}

\usepackage{tabularx}

\usepackage[capitalize,noabbrev]{cleveref}

\allowdisplaybreaks

\title{Adaptive Experimental Design for Efficient Treatment Effect Estimation with Automatic Neyman Error Minimization and Covariate Balancing via Riesz Regression}

\author{Masahiro Kato\thanks{Email: \texttt{mkato-csecon@g.ecc.u-tokyo.ac.jp}}$\,$}

\affil{The University of Tokyo}

\date{\today}

\begin{document}

\maketitle

\begin{abstract}
This study investigates efficient average treatment effect (ATE) estimation via adaptive experiments, where we can update the treatment assignment probability using the past observations in an experiment and estimate the ATE at the end of the experiment. For this task, existing studies have proposed using the Neyman allocation, which assigns treatments with probabilities proportional to the corresponding (conditional) standard deviations. In this study, we refine this approach by using Riesz regression, whose dual is known as covariate balancing. By assigning treatments while maintaining the balance, we reduce the effect of the estimation errors of the conditional variances on the treatment assignment. We measure the loss of efficiency due to the treatment assignment by the Neyman regret, which is the cumulative difference between the efficiency bounds under the treatment assignment probabilities used in the experiment and under the Neyman allocation. We show that the Neyman regret is equal to the cumulative squared error of the Riesz representer weighted by the conditional variances. Then, we bound the expected Neyman regret of our design, where the order of the bound depends on the smoothness of the ratio of the conditional standard deviations, and it can be smaller than the order of the expected Neyman regret when we directly assign treatments with the same estimated Neyman allocation. Finally, we show the asymptotic normality and efficiency of the adaptive augmented inverse probability weighting (A2IPW) estimator and the regression adjustment estimator and discuss how covariate balancing depends on the heterogeneity of the treatment effect.
\end{abstract}


\section{Introduction}
\label{sec:introduction}

Randomized experiments are widely used to estimate average treatment effects (ATEs) in the social sciences, medicine, and industry \citep{Neyman1923surapplications,Imbens2015causalinference}. In many of these experiments, units arrive sequentially, and the experimenter can update the treatment assignment probability using the past observations \citep{Chow2005statisticalconsideration,FDA2019adaptivedesigns}. By assigning more units to the treatment whose outcomes have a larger variance, adaptive experiments can estimate the ATE more accurately than experiments of the same sample size with a fixed treatment assignment probability \citep{Hahn2011adaptiveexperimental,Kato2020efficientadaptive}. This study investigates efficient ATE estimation via adaptive experiments, where we estimate the ATE at the end of the experiment.

For this task, existing studies have proposed using the Neyman allocation, which assigns treatments with probabilities proportional to the corresponding conditional standard deviations of the potential outcomes \citep{Neyman1934ontwo,vanderLaan2008theconstruction,Hahn2011adaptiveexperimental}. The Neyman allocation minimizes the semiparametric efficiency bound for the ATE with respect to the treatment assignment probability. Since the conditional standard deviations are unknown, existing studies estimate them from the past observations and assign treatments with the estimated Neyman allocation. \citet{Kato2020efficientadaptive} updates the estimates every time a unit arrives and proposes the adaptive augmented inverse probability weighting (A2IPW) estimator, whose asymptotic variance is equal to the efficiency bound under the Neyman allocation.

The asymptotic variance does not depend on how fast the estimated Neyman allocation converges. In finite samples, however, the estimation errors of the conditional variances affect the treatment assignment of every unit. The conditional variances are functions of covariates, and their nonparametric estimators generally converge at a rate slower than the parametric rate. If we use the estimates directly, the treatment assignment probability also converges at the slow rate in general. We measure the loss of efficiency due to these errors by the Neyman regret, which is the cumulative difference between the efficiency bounds under the treatment assignment probabilities used in the experiment and under the Neyman allocation.

In this study, we refine this approach by using Riesz regression \citep{Chernozhukov2021automaticdebiased,Kato2026generalizedriesz}. The Riesz representer of the ATE is a function of the treatment and the covariates and is determined by the treatment assignment probability. We first compute the Riesz representer under the estimated Neyman allocation. We then use Riesz regression to fit a model that is linear in basis functions of the treatment and the covariates to this Riesz representer, and assign treatments with the probability given by the fitted model. The dual of Riesz regression is known as covariate balancing, that is, the fitted Riesz representer gives weights that balance the basis functions under the estimated Neyman allocation.

When the parameter of the model is neither regularized nor restricted, the balance of the basis functions is exact. The exact balance also minimizes the Neyman error, which is the change in the Neyman orthogonal score caused by the estimation errors of its components. The Neyman error averaged over the past covariates under the estimated Neyman allocation is zero for all errors of the conditional expected outcomes that are linear in the basis functions. \citet{Kato2026generalizedriesz} calls this property automatic Neyman error minimization.

Riesz regression also reduces the effect of the errors of the estimated Neyman allocation. These errors affect the fitted Riesz representer only through their weighted averages over the past covariates, and the averages can converge to zero faster than the errors themselves. The rest of the error of the fitted Riesz representer comes from the approximation error of the model, which is small if the Riesz representer under the Neyman allocation is smooth.

\subsection{Contribution}
\label{sec:contribution}

In this study, we propose an adaptive experimental design with Riesz regression for efficient ATE estimation. Our contributions are as follows:
\begin{itemize}
    \item We propose a design that fits a model to the Riesz representer under the estimated Neyman allocation by Riesz regression and assigns treatments with the probability given by the fitted Riesz representer. Riesz regression balances the basis functions and automatically minimizes the Neyman error under the estimated Neyman allocation. At the end of the experiment, we estimate the ATE by the A2IPW estimator or the regression adjustment estimator.
    \item We show that the Neyman regret of any design is equal to the cumulative squared error of the Riesz representer weighted by the conditional variances. The Neyman regret determines the loss from the treatment assignment in the mean squared error (MSE) of the A2IPW estimator. Hence, this loss is small if the Riesz representer under the treatment assignment probability is close to that under the Neyman allocation.
    \item We bound the expected Neyman regret of our design under conditions on the basis functions and the errors of the estimated Neyman allocation. If the ratio of the conditional standard deviations has H\"older smoothness $r$ and the covariates are of dimension $d$, the bound is of order $T^{d/(2r+d)}$ for the sample size $T$. This order can be smaller than that for the design that directly uses the same estimated Neyman allocation, because the ratio can be smoother than the conditional variances. We also show a lower bound of the same order for $d\in\{1,2\}$ and $r\geq1$.
    \item We show the asymptotic normality and efficiency of the A2IPW estimator and the regression adjustment estimator. We also show how the choice of the balanced functions depends on the heterogeneity of the treatment effect. When the conditional expected outcomes are not linear in fixed basis functions, balancing functions of the covariates alone can make the asymptotic bias of the regression adjustment estimator zero under a homogeneous treatment effect, while the bias remains in general under a heterogeneous treatment effect.
    \item We extend our design to experiments in which the covariates of all the units are known before the first treatment is assigned.
\end{itemize}

\subsection{Related Work}
\label{sec:related}

This study is related to adaptive experiments for ATE estimation, the Neyman regret, and Riesz regression.

\paragraph{Adaptive experiments for ATE estimation.}
Existing studies differ in how they adapt the treatment assignment to the past observations. \citet{vanderLaan2008theconstruction} and \citet{Hahn2011adaptiveexperimental} propose adaptive designs that estimate the Neyman allocation from the outcomes of earlier units, and \citet{Cai2024onthe} investigates the case where it is estimated from a small pilot sample. The treatment assignment probability is updated for each unit in \citet{Kato2020efficientadaptive} and for each batch in \citet{Li2024doublemachine}. Some designs adapt other elements of the experiment as well. \citet{TabordMeehan2023stratificationtrees} chooses both strata and treatment assignment probabilities by decision trees, and \citet{Kato2024activeadaptive} also optimizes the distribution of covariates. \citet{Chambaz2014inference} and \citet{Zheng2015drawing} restrict the treatment assignment probability to a given set and choose the element that minimizes an estimate of the asymptotic variance. We instead choose the treatment assignment probability by fitting a model to the Riesz representer, and investigate the Neyman regret and the finite-sample MSE.

Another line of research concerns estimation and inference with adaptively collected observations. \citet{Zhang2007asymptoticproperties} studies the asymptotic properties of designs that adapt to both the outcomes and the covariates. \citet{Kato2021adaptivedoubly} replaces the treatment assignment probability in the A2IPW estimator with its estimate. Inference is studied by \citet{Hadad2021confidenceintervals}, \citet{Cook2024semiparametricefficient}, and \citet{WaudbySmith2024anytimevalid}, among others, and efficiency bounds for adaptive experiments are studied by \citet{Armstrong2022asymptoticefficiency} and \citet{Rafi2023efficientsemiparametric}.

\paragraph{Neyman regret.}
\citet{Kato2020efficientadaptive} evaluates a design by the difference between its MSE and the MSE of an estimator that uses the Neyman allocation and the true conditional expected outcomes. The Neyman regret is studied by \citet{Dai2023clipogdogd}, \citet{Noarov2025strongerneyman}, and \citet{Chen2025sigmoidftrl} for fixed potential outcomes, and by \citet{Neopane2024logarithmicneyman} and \citet{Neopane2025optimistic} for random potential outcomes without covariates. For random potential outcomes with covariates, \citet{Li2024optimaladaptive} and \citet{LiSimchiLevi2026average} derive finite-sample bounds on the difference between the MSE and the efficiency bound, and \citet{Fan2025sloaci} derives upper bounds on the regret in experiments with surrogate outcomes under nonparametric and linear models of the conditional expected outcomes. We add Riesz regression between the variance estimation and the treatment assignment.

\paragraph{Riesz regression and covariate balancing.}
Riesz regression estimates the Riesz representer in debiased machine learning \citep{Chernozhukov2018doubledebiased,Chernozhukov2021automaticdebiased,Chernozhukov2022automaticdebiased,Chernozhukov2022riesznet}. Covariate balancing chooses weights that equate the averages of functions of covariates between groups \citep{Hainmueller2012entropybalancing,Imai2013covariatebalancing,Zubizarreta2015stableweights,Zhao2019covariatebalancing}, and its relation to regression is studied by \citet{BrunsSmith2025augmentedbalancing}. \citet{Kato2026generalizedriesz} unifies these methods as generalized Riesz regression and shows that the balancing minimizes the Neyman error. \citet{Kato2026covariatebalancing} argues that balancing functions of the covariates alone is suitable when the error of the estimated conditional expected outcomes in the Neyman orthogonal score is a function of the covariates alone, while ATE estimation under treatment effect heterogeneity requires balancing functions of both the treatment and the covariates.

These studies estimate the Riesz representer from observations whose treatment assignment probability is given. In an adaptive experiment, the experimenter chooses the treatment assignment probability and hence the Riesz representer, and we use Riesz regression for this choice. \citet{LiSimchiLevi2026average} also balances covariates in an adaptive experiment by permuting treatments within bins of the covariates, while our design balances the basis functions in the estimation of the Riesz representer.

\subsection{Contents}

The rest of this study is organized as follows. Section~\ref{sec:setup} introduces the setup, and Section~\ref{sec:method} proposes our design and describes the ATE estimators. Section~\ref{sec:theory} shows their theoretical properties. Section~\ref{sec:discussion} discusses the choice of the basis functions, treatment effect heterogeneity, regularization, and the relation to existing results. Section~\ref{sec:known} considers experiments in which the covariates of all the units are known before the first treatment is assigned. Section~\ref{sec:experiments} reports the results of simulation studies, and Section~\ref{sec:conclusion} concludes. The proofs are shown in the Appendix.

\section{Setup}
\label{sec:setup}

This section introduces the variables observed in an adaptive experiment, the estimand, and the Neyman allocation. We then summarize our approach.

\subsection{Variables}
\label{sec:variables}

We consider an experiment with $T$ units and a binary treatment. For each unit $t\in[T]\coloneqq\{1,2,\dots,T\}$, let $X_t\in\calX$ be covariates and let $Y_t(1),Y_t(0)\in\R$ be the potential outcomes under treatment and control. We assume that $(X_t,Y_t(1),Y_t(0))$ is an independent copy of $(X,Y(1),Y(0))$. The units arrive sequentially, one in each round. In round $t$, we observe the covariates $X_t$ of unit $t$, assign a treatment $A_t\in\{1,0\}$, and observe the outcome
\begin{align*}
    Y_t=\mathbbm{1}\sqb{A_t=1}Y_t(1)+\mathbbm{1}\sqb{A_t=0}Y_t(0).
\end{align*}

Let $\calH_{t-1}=\{X_1,A_1,Y_1,\dots,X_{t-1},A_{t-1},Y_{t-1}\}$ be the history before unit $t$ arrives. We assign treatment $a\in\{1,0\}$ to unit $t$ with probability $\pi_t(a\mid X_t)$, where the function $\pi_t$ satisfies $\pi_t(1\mid x)+\pi_t(0\mid x)=1$ for all $x\in\calX$ and is determined by $\calH_{t-1}$. We draw $A_t$ by using a random variable that is independent of the covariates and the potential outcomes of all the units and of the random variables used for the other units. Hence, $(X_t,Y_t(1),Y_t(0))$ is independent of $\calH_{t-1}$, and $A_t$ is independent of $(Y_t(1),Y_t(0))$ given $X_t$ and $\calH_{t-1}$. We call $\pi_t$ the treatment assignment probability.

\paragraph{Notation.}
For $a\in\{1,0\}$ and $x\in\calX$, let $f_0(a,x)=\E\sqb{Y(a)\mid X=x}$ and $\sigma^2_0(a,x)=\Var\p{Y(a)\mid X=x}$ be the conditional expected outcome and the conditional variance of the potential outcome, and let $\sigma_0(a,x)$ be the square root of $\sigma^2_0(a,x)$. For a function $g\colon\calX\to\R$, let $\norm{g}_{2}=\p{\int g(x)^2dP_X(x)}^{1/2}$, where $P_X$ is the distribution of $X$. When $g$ depends on the history, the integral is taken with $g$ fixed. For two treatment assignment probabilities $\pi$ and $\pi'$, we write $\norm{\pi-\pi'}_2$ for $\norm{\pi(1\mid\cdot)-\pi'(1\mid\cdot)}_2$. For a vector and a matrix, $\norm{\cdot}$ denotes the Euclidean norm and the operator norm, respectively. The constants $C>0$ and $c>0$ do not depend on $t$ or $T$ and may differ between their appearances.

\subsection{Estimand}
\label{sec:estimand}

Our estimand is the ATE defined as
\begin{align*}
    \theta_0=\E\sqb{Y(1)-Y(0)}=\E\sqb{\tau_0(X)},\qquad \tau_0(x)=f_0(1,x)-f_0(0,x).
\end{align*}
The ATE is a linear functional of $f_0$. For a treatment assignment probability $\pi$ bounded away from zero and one, the Riesz representer of this functional is
\begin{align}
    \alpha_\pi(a,x)=\frac{\mathbbm{1}\sqb{a=1}}{\pi(1\mid x)}-\frac{\mathbbm{1}\sqb{a=0}}{\pi(0\mid x)}.
    \label{eq:representer}
\end{align}
If $A$ is drawn with probability $\pi(\cdot\mid X)$, the Riesz representer satisfies
\begin{align}
    \E\sqb{\alpha_\pi(A,X)f(A,X)\mid X}=f(1,X)-f(0,X)
    \label{eq:riesz-identity}
\end{align}
for every function $f$ such that the expectation exists. Since $\pi$ and $\alpha_\pi$ determine each other by \eqref{eq:representer}, the choice of the treatment assignment probability is equivalent to the choice of the Riesz representer.

\subsection{Neyman Allocation}
\label{sec:neyman}

If treatments are assigned with a fixed probability $\pi$, the semiparametric efficiency bound for $\theta_0$ is
\begin{align*}
    V(\pi)=\E\sqb{\frac{\sigma^2_0(1,X)}{\pi(1\mid X)}+\frac{\sigma^2_0(0,X)}{\pi(0\mid X)}+\p{\tau_0(X)-\theta_0}^2}
\end{align*}
\citep{Hahn1998ontherole}. The Neyman allocation is the minimizer of $V(\pi)$, given as
\begin{align*}
    \pi^*(a\mid x)=\frac{\sigma_0(a,x)}{\sigma_0(1,x)+\sigma_0(0,x)}.
\end{align*}
We evaluate a design by the Neyman regret defined as
\begin{align*}
    R_T=\sum^T_{t=1}\p{V(\pi_t)-V(\pi^*)},
\end{align*}
where the expectation in $V(\pi_t)$ is taken over $X$ with $\pi_t$ fixed. The Neyman regret is a random variable, since $\pi_t$ depends on $\calH_{t-1}$.

\subsection{Summary of Our Approach}
\label{sec:summary}

We use Riesz regression to determine the treatment assignment probabilities from the estimated Neyman allocation, and estimate the ATE by the A2IPW estimator or the regression adjustment estimator at the end of the experiment. We evaluate the treatment assignment by the Neyman regret, which determines one of the terms in the MSE of the A2IPW estimator. As shown in Section~\ref{sec:regret}, Riesz regression can reduce the Neyman regret, because it averages the errors of the estimated Neyman allocation over the past covariates.

In observational studies, whether the model contains the Riesz representer is an assumption. In an experiment, we choose the treatment assignment probability, and we can also choose the model so that it contains the Riesz representer under the assigned probability, as shown in Section~\ref{sec:assignment}. The model is then correctly specified by the design. Under the assigned probability, the Riesz representer minimizes the expected squared error in Riesz regression over this model, and the Neyman error is automatically zero at this minimizer for every error of the conditional expected outcomes.

\section{Adaptive Experimental Design with Riesz Regression}
\label{sec:method}

The first $T_0\geq1$ units are assigned to each treatment with probability $1/2$. Sections~\ref{sec:variance}--\ref{sec:assignment} describe the three steps for each unit $t>T_0$, and Algorithm~\ref{alg:design} summarizes the procedure. We then explain the balancing property of Riesz regression (Section~\ref{sec:balancing}) and the ATE estimators (Section~\ref{sec:estimation}).

\begin{algorithm}[t]
\caption{Adaptive experimental design with Riesz regression}
\label{alg:design}
\begin{algorithmic}
\REQUIRE Basis functions $\bmphi$ and parameter set $\calW$, which can depend on $t$, number of initial units $T_0$, bounds $\underline{v},\overline{v}$, lower bound $\eta$, and regularization parameters $\lambda_t$.
\FOR{$t=1,2,\dots,T$}
\STATE Observe $X_t$.
\IF{$t\leq T_0$}
\STATE Set $\pi_t(1\mid X_t)=\pi_t(0\mid X_t)=1/2$.
\ELSE
\STATE Estimate the conditional variances from $\calH_{t-1}$ and compute $\widetilde{\pi}_t$ in \eqref{eq:estimated-neyman}.
\STATE Compute $\widehat{w}_t$ by Riesz regression in \eqref{eq:riesz-regression}.
\STATE Compute $\pi_t(1\mid X_t)$ in \eqref{eq:assignment}.
\ENDIF
\STATE Draw $A_t$ with probability $\pi_t(\cdot\mid X_t)$ and observe $Y_t$.
\ENDFOR
\ENSURE The A2IPW estimator in \eqref{eq:a2ipw} or the regression adjustment estimator in \eqref{eq:ra}.
\end{algorithmic}
\end{algorithm}

\subsection{Estimation of the Neyman Allocation}
\label{sec:variance}

Let $\widehat{\sigma}^2_{t-1}(a,x)$ be an estimator of $\sigma^2_0(a,x)$ constructed from $\calH_{t-1}$. We can use nonparametric methods, such as nearest neighbor regression, kernel regression, and neural networks. We truncate the estimates to an interval $[\underline{v},\overline{v}]$ with $0<\underline{v}<\overline{v}$. The estimated Neyman allocation is
\begin{align}
    \widetilde{\pi}_t(a\mid x)=\frac{\widehat{\sigma}_{t-1}(a,x)}{\widehat{\sigma}_{t-1}(1,x)+\widehat{\sigma}_{t-1}(0,x)},
    \label{eq:estimated-neyman}
\end{align}
where $\widehat{\sigma}_{t-1}(a,x)$ is the square root of the truncated estimate. A design without Riesz regression assigns treatments with $\pi_t=\widetilde{\pi}_t$ \citep{Kato2020efficientadaptive}. We instead use $\widetilde{\pi}_t$ as the input to Riesz regression.

\subsection{Riesz Regression}
\label{sec:riesz}

We call the pair of the treatment and the covariates the regressor, so that the Riesz representer in \eqref{eq:representer} is a function of the regressor. In Riesz regression, we fit a model of this function to the Riesz representer under the estimated Neyman allocation.

\paragraph{Linear-in-parameter models.}
Let $\bmphi\colon\{1,0\}\times\calX\to\R^p$ be a vector of basis functions of the regressor. For $w\in\R^p$, let
\begin{align*}
    \alpha_w(a,x)=\bmphi(a,x)^\top w.
\end{align*}
We consider linear-in-parameter models of the Riesz representer, which are given by $\{\alpha_w\colon w\in\calW\}$ for a nonempty closed parameter set $\calW\subseteq\R^p$. For example, for a vector $\bmb\colon\calX\to\R^k$ of functions of the covariates, we can use the treatment-specific basis functions
\begin{align}
    \bmphi(a,x)=\bigp{\mathbbm{1}\sqb{a=1}\bmb(x)^\top,\ \mathbbm{1}\sqb{a=0}\bmb(x)^\top}^\top,
    \label{eq:specific-basis}
\end{align}
with which $\alpha_w(1,\cdot)$ and $\alpha_w(0,\cdot)$ are different linear combinations of $\bmb$. The basis functions, their number $p$, and the parameter set $\calW$ can depend on $t$, as in series regression \citep{Newey1997convergencerates,Belloni2015somenew}. In this case, we write $\bmphi_t$, $p_t$, and $\calW_t$.

\paragraph{Objective function.}
We fit the model to $\alpha_{\widetilde{\pi}_t}$ jointly for both treatments. If $A$ is drawn with probability $\widetilde{\pi}_t(\cdot\mid X)$ for fixed $\widetilde{\pi}_t$, the squared error satisfies
\begin{align}
    &\E\sqb{\p{\alpha_{\widetilde{\pi}_t}(A,X)-\alpha_w(A,X)}^2\mid X}\notag\\
    &\qquad=\sum_{a\in\{1,0\}}\widetilde{\pi}_t(a\mid X)\alpha_w(a,X)^2-2\p{\alpha_w(1,X)-\alpha_w(0,X)}+c(X),
    \label{eq:squared-error}
\end{align}
where $c(X)$ does not depend on $w$ and the equality follows from \eqref{eq:riesz-identity}. We average the right-hand side over the past covariates and estimate the parameter $w$ by
\begin{align}
    \widehat{w}_t\in\argmin_{w\in\calW}\Bigg\{&\frac{1}{t-1}\sum^{t-1}_{s=1}\Biggp{\sum_{a\in\{1,0\}}\widetilde{\pi}_t(a\mid X_s)\alpha_w(a,X_s)^2-2\bigp{\alpha_w(1,X_s)-\alpha_w(0,X_s)}}\notag\\
    &+\lambda_t\norm{w}^2\Bigg\},
    \label{eq:riesz-regression}
\end{align}
where $\lambda_t\geq0$ is a regularization parameter. If the minimizer is not unique, we choose one of the minimizers by a fixed measurable rule, and if no minimizer exists, we set $\widehat{w}_t$ to a fixed element of $\calW$. The fitted Riesz representer is $\widehat{\alpha}_t=\alpha_{\widehat{w}_t}$.

When $\calW=\R^p$, the solution has the closed form
\begin{align}
    \widehat{w}_t=&\Biggp{\frac{1}{t-1}\sum^{t-1}_{s=1}\sum_{a\in\{1,0\}}\widetilde{\pi}_t(a\mid X_s)\bmphi(a,X_s)\bmphi(a,X_s)^\top+\lambda_tI}^{-1}\notag\\
    &\times\frac{1}{t-1}\sum^{t-1}_{s=1}\bigp{\bmphi(1,X_s)-\bmphi(0,X_s)}
    \label{eq:closed-form}
\end{align}
if the inverse matrix exists, where $I$ is the identity matrix.

In \eqref{eq:squared-error}, we take the expectation over the treatment because $\widetilde{\pi}_t$ is known. We can also evaluate the squared error at the observed treatments $A_1,\dots,A_{t-1}$, and Proposition~\ref{prop:observed} in Appendix~\ref{app:observed} bounds the Neyman regret for this case under a similar assumption on the estimated Neyman allocation.

\subsection{Treatment Assignment}
\label{sec:assignment}

We compute the treatment assignment probability from the fitted Riesz representer. For any treatment assignment probability $\pi$ with values in $(0,1)$, the definition \eqref{eq:representer} implies
\begin{align}
    \alpha_\pi(1,x)-\alpha_\pi(0,x)=\frac{1}{\pi(1\mid x)\pi(0\mid x)}\geq4,\qquad
    \pi(1\mid x)=\frac{1}{2}-\frac{\alpha_\pi(1,x)+\alpha_\pi(0,x)}{2\bigp{\alpha_\pi(1,x)-\alpha_\pi(0,x)}}.
    \label{eq:inversion}
\end{align}
We apply the second equality to $\widehat{\alpha}_t$. Since $\widehat{\alpha}_t$ is not the Riesz representer of a treatment assignment probability in general, we use the lower bound $4$ in place of the difference when the difference is smaller. That is, we assign the treatment to unit $t$ with probability
\begin{align}
    \pi_t(1\mid X_t)=\sqb{\frac{1}{2}-\frac{\widehat{\alpha}_t(1,X_t)+\widehat{\alpha}_t(0,X_t)}{2\max\bigcb{\widehat{\alpha}_t(1,X_t)-\widehat{\alpha}_t(0,X_t),\,4}}}_{[\eta,1-\eta]},\qquad \pi_t(0\mid X_t)=1-\pi_t(1\mid X_t),
    \label{eq:assignment}
\end{align}
where $[z]_{[\eta,1-\eta]}=\min\cb{\max\cb{z,\eta},1-\eta}$ is the truncation of $z$ to $[\eta,1-\eta]$ for a constant $\eta\in(0,1/2)$. If $\widehat{\alpha}_t=\alpha_\pi$ holds for some $\pi$ with values in $[\eta,1-\eta]$, then we have $\pi_t=\pi$. For $w\in\calW$, let $\pi_w$ be the treatment assignment probability given by \eqref{eq:assignment} with $\alpha_w$ in place of $\widehat{\alpha}_t$, so that $\pi_t=\pi_{\widehat{w}_t}$ for $t>T_0$.

\paragraph{Models of treatment assignment probabilities.}
We can choose the parameter set $\calW$ so that every element of the model is the Riesz representer under a treatment assignment probability. Let $\Pi$ be a set of treatment assignment probabilities $\pi$ with values in $[\eta,1-\eta]$ such that $\alpha_\pi$ is linear in $\bmphi$, and let $\calW$ be the set of the corresponding parameters, which we assume to be closed. For example, consider the treatment-specific basis functions in \eqref{eq:specific-basis} with $\bmb(x)=(1,\exp(x),\exp(-x))^\top$ for a scalar covariate. For $\pi(1\mid x)=1/(1+\nu\exp(x))$ with $\nu>0$, the Riesz representer $\alpha_\pi$ is linear in $\bmphi$, since $1/\pi(1\mid x)=1+\nu\exp(x)$ and $1/\pi(0\mid x)=1+\exp(-x)/\nu$. If the covariate is bounded, we can let $\Pi$ consist of these probabilities with $\nu$ in a closed interval for which they take values in $[\eta,1-\eta]$.

With this model, the fitted Riesz representer is $\alpha_\pi$ for some $\pi\in\Pi$, and $\pi_t\in\Pi$ holds for $t>T_0$. The Riesz representer $\alpha_{\pi_t}$ under the assigned probability therefore belongs to the model by construction. Hence, the model is correctly specified for the assigned probability, that is, the squared error in \eqref{eq:squared-error} with $\pi_t$ in place of $\widetilde{\pi}_t$ is minimized over the model at $\alpha_{\pi_t}$ with the value zero.

\subsection{Regressor Balancing}
\label{sec:balancing}

When $\calW=\R^p$, Riesz regression balances the basis functions of the regressor. The first-order condition of \eqref{eq:riesz-regression} is
\begin{align}
    \frac{1}{t-1}\sum^{t-1}_{s=1}\sum_{a\in\{1,0\}}\widetilde{\pi}_t(a\mid X_s)\,\widehat{\alpha}_t(a,X_s)\,\bmphi(a,X_s)+\lambda_t\widehat{w}_t=\frac{1}{t-1}\sum^{t-1}_{s=1}\bigp{\bmphi(1,X_s)-\bmphi(0,X_s)}.
    \label{eq:balancing}
\end{align}
When $\lambda_t=0$, the equality \eqref{eq:riesz-identity} with $\pi=\widetilde{\pi}_t$ and with $\widehat{\alpha}_t$ in place of $\alpha_\pi$ holds on average over the past covariates for every function $f$ that is linear in the basis functions. \citet{Kato2026covariatebalancing} calls this property regressor balancing, and we use this name in the following sections. With the treatment-specific basis functions in \eqref{eq:specific-basis}, the averages of $\widetilde{\pi}_t(1\mid X_s)\widehat{\alpha}_t(1,X_s)\bmb(X_s)$ and $-\widetilde{\pi}_t(0\mid X_s)\widehat{\alpha}_t(0,X_s)\bmb(X_s)$ over the past units are both equal to the average of $\bmb(X_s)$.

In the dual problem of \eqref{eq:riesz-regression} with $\lambda_t=0$, we replace $\widehat{\alpha}_t(a,X_s)$ with a real number $\alpha_{a,s}$ and minimize the average of $\sum_{a}\widetilde{\pi}_t(a\mid X_s)\alpha_{a,s}^2$ under regressor balancing. A positive $\lambda_t$ allows for an imbalance. Appendix~\ref{app:dual} shows the dual problem.

\paragraph{Covariate balancing.}
Covariate balancing is the special case of regressor balancing in which the balanced functions depend only on the covariates. For a vector $\bmb\colon\calX\to\R^k$ of functions of the covariates, we set
\begin{align}
    \bmphi(a,x)=\bigp{\mathbbm{1}\sqb{a=1}-\mathbbm{1}\sqb{a=0},\ \bmb(x)^\top}^\top,\qquad \calW=\{2\}\times\R^k.
    \label{eq:covariate-basis}
\end{align}
The model is $\alpha_w(a,x)=\alpha_{1/2}(a,x)+\bmb(x)^\top w_b$ for $w=(2,w_b^\top)^\top$, where $\alpha_{1/2}(a,x)=2\,\mathbbm{1}\sqb{a=1}-2\,\mathbbm{1}\sqb{a=0}$ is the Riesz representer when both treatments are assigned with probability $1/2$. The parameter set fixes the coefficient of $\alpha_{1/2}$. We include $\alpha_{1/2}$ because a function of the covariates alone cannot approximate the Riesz representer, whose sign depends on the treatment. Let $\widehat{w}_{t,b}$ be the estimate of $w_b$. The first-order condition of \eqref{eq:riesz-regression} is
\begin{align}
    \frac{1}{t-1}\sum^{t-1}_{s=1}\sum_{a\in\{1,0\}}\widetilde{\pi}_t(a\mid X_s)\,\widehat{\alpha}_t(a,X_s)\,\bmb(X_s)+\lambda_t\widehat{w}_{t,b}=0.
    \label{eq:covariate-balancing}
\end{align}
When $\lambda_t=0$, the averages of $\widetilde{\pi}_t(1\mid X_s)\widehat{\alpha}_t(1,X_s)\bmb(X_s)$ and $-\widetilde{\pi}_t(0\mid X_s)\widehat{\alpha}_t(0,X_s)\bmb(X_s)$ over the past units are equal to each other, while the treatment-specific basis functions in \eqref{eq:specific-basis} make both of them equal to the average of $\bmb(X_s)$.

Under covariate balancing, $\widehat{\alpha}_t(1,x)-\widehat{\alpha}_t(0,x)=4$ holds for all $x$, and the treatment assignment probability in \eqref{eq:assignment} is the truncation to $[\eta,1-\eta]$ of
\begin{align}
    \frac{1}{2}+\bmb(x)^\top\Biggp{\frac{1}{t-1}\sum^{t-1}_{s=1}\bmb(X_s)\bmb(X_s)^\top+\lambda_tI}^{-1}\frac{1}{t-1}\sum^{t-1}_{s=1}\bmb(X_s)\p{\widetilde{\pi}_t(1\mid X_s)-\frac{1}{2}}
    \label{eq:covariate-assignment}
\end{align}
when the inverse matrix exists. The second term is the value at $x$ predicted by the ridge regression of $\widetilde{\pi}_t(1\mid X_s)-1/2$ on $\bmb(X_s)$ over the past covariates. Hence, covariate balancing approximates $\widetilde{\pi}_t(1\mid\cdot)-1/2$ by linear combinations of $\bmb$, while regressor balancing with \eqref{eq:specific-basis} approximates the inverses of $\widetilde{\pi}_t(1\mid\cdot)$ and $\widetilde{\pi}_t(0\mid\cdot)$.

\paragraph{Automatic Neyman error minimization.}
Regressor balancing also makes the Neyman error zero for errors of the conditional expected outcomes that are linear in the basis functions. The Neyman error is the change in the Neyman orthogonal score caused by the estimation errors of its components \citep{Kato2026generalizedriesz}. Consider the score of an observation $(X,A,Y)$ given by
\begin{align*}
    \alpha(A,X)\p{Y-f(A,X)}+f(1,X)-f(0,X).
\end{align*}
If the conditional expected outcome $f$ is estimated with an error $\gamma$, that is, $f$ is replaced with $f+\gamma$, the average of the score over the past covariates and the treatment drawn with probability $\widetilde{\pi}_t$ changes by
\begin{align}
    \Delta_t(\alpha,\gamma)=\frac{1}{t-1}\sum^{t-1}_{s=1}\Biggp{\gamma(1,X_s)-\gamma(0,X_s)-\sum_{a\in\{1,0\}}\widetilde{\pi}_t(a\mid X_s)\alpha(a,X_s)\gamma(a,X_s)}.
    \label{eq:neyman-error}
\end{align}
When $\calW=\R^p$, for $\gamma(a,x)=\bmphi(a,x)^\top\beta$, the first-order condition \eqref{eq:balancing} implies $\Delta_t(\widehat{\alpha}_t,\gamma)=\lambda_t\beta^\top\widehat{w}_t$. Hence, when $\lambda_t=0$, the Neyman error $\Delta_t(\widehat{\alpha}_t,\gamma)$ is zero for all errors $\gamma$ that are linear in the basis functions. When $\lambda_t>0$, the absolute value of the Neyman error is at most $\lambda_t\norm{\beta}\norm{\widehat{w}_t}$. Under covariate balancing, \eqref{eq:covariate-balancing} gives the same results for errors that are linear in $\bmb$. We use the Neyman error to bound the Neyman regret in Section~\ref{sec:regret} and to compare covariate balancing with regressor balancing in Section~\ref{sec:heterogeneity}.

\subsection{ATE Estimation}
\label{sec:estimation}

At the end of the experiment, we estimate the ATE by one of the following two estimators.

\paragraph{A2IPW estimator.}
Let $\widehat{f}_{t-1}(a,x)$ be an estimator of $f_0(a,x)$ constructed from $\calH_{t-1}$. The A2IPW estimator \citep{Kato2020efficientadaptive} is
\begin{align}
    \widehat{\theta}^{\mathrm{A2IPW}}_T=\frac{1}{T}\sum^T_{t=1}\Bigp{\alpha_{\pi_t}(A_t,X_t)\bigp{Y_t-\widehat{f}_{t-1}(A_t,X_t)}+\widehat{f}_{t-1}(1,X_t)-\widehat{f}_{t-1}(0,X_t)}.
    \label{eq:a2ipw}
\end{align}
The Riesz representer $\alpha_{\pi_t}$ is known because we choose $\pi_t$.

\paragraph{Regression adjustment estimator.}
Let $\widehat{\beta}_T$ be the least squares estimator of the regression of $Y_t$ on $\bmphi(A_t,X_t)$ over the $T$ units, where we use the same basis functions as in Riesz regression for unit $T$. If it is not unique, we use the one with the minimum norm. The regression adjustment estimator is
\begin{align}
    \widehat{\theta}^{\mathrm{RA}}_T=\frac{1}{T}\sum^T_{t=1}\bigp{\bmphi(1,X_t)-\bmphi(0,X_t)}^\top\widehat{\beta}_T.
    \label{eq:ra}
\end{align}
This estimator is also called the direct method \citep{Dudik2011doublyrobust}. With the treatment-specific basis functions in \eqref{eq:specific-basis}, the regression is conducted in each treatment group separately. With the basis functions in \eqref{eq:covariate-basis}, the regression assumes a constant treatment effect, and the estimator is twice the first element of $\widehat{\beta}_T$.

The residuals of least squares are orthogonal to $\bmphi(A_t,X_t)$. Therefore, for every $w\in\R^p$, it holds that
\begin{align}
    \widehat{\theta}^{\mathrm{RA}}_T=\frac{1}{T}\sum^T_{t=1}\Bigp{\alpha_w(A_t,X_t)\bigp{Y_t-\bmphi(A_t,X_t)^\top\widehat{\beta}_T}+\bigp{\bmphi(1,X_t)-\bmphi(0,X_t)}^\top\widehat{\beta}_T},
    \label{eq:ra-aipw}
\end{align}
that is, the regression adjustment estimator is equal to the augmented inverse probability weighting (AIPW) estimator that uses $\alpha_w$ in place of the Riesz representer \citep{Robins2007commentperformance,Kline2011oaxacablinder,BrunsSmith2025augmentedbalancing}.

\paragraph{Choice of the estimator.}
If neither Riesz regression nor the estimation of the conditional expected outcomes is regularized, we recommend the regression adjustment estimator, which uses all the $T$ units for the estimation of the conditional expected outcomes and does not use the treatment assignment probabilities. Section~\ref{sec:ra} gives conditions for its asymptotic efficiency. When the basis functions are fixed, we use those for which the asymptotic bias in Section~\ref{sec:outside-mean} is zero. If at least one of the two steps is regularized, we recommend the A2IPW estimator, which is unbiased for any basis functions. Section~\ref{sec:regularization} discusses this choice.

\section{Theoretical Analysis}
\label{sec:theory}

This section analyzes how the treatment assignment and the estimation of the conditional expected outcomes affect the MSE and the asymptotic distributions of the ATE estimators. The distribution of $(X,Y(1),Y(0))$, $T_0$, $\underline{v}$, $\overline{v}$, and $\eta$ do not depend on $t$ or $T$, and asymptotic statements are as $T\to\infty$. The basis functions $\bmphi_t$ and the parameter set $\calW_t$ are not random but can depend on $t$. When they do not depend on $t$, we say that the basis functions are fixed and omit the subscript. We make the following assumptions.

\begin{assumption}[Boundedness]
\label{asm:bounded}
There is a constant $C_Y<\infty$ such that $\abs{Y(a)}\leq C_Y$ holds almost surely for $a\in\{1,0\}$. The conditional variances satisfy $\underline{v}\leq\sigma^2_0(a,x)\leq\overline{v}$ for all $a\in\{1,0\}$ and $x\in\calX$.
\end{assumption}

\begin{assumption}[Basis functions]
\label{asm:basis}
There is a constant $\kappa>0$ such that, for every $t>T_0$, the smallest eigenvalue of $\E\sqb{\sum_{a\in\{1,0\}}\bmphi_t(a,X)\bmphi_t(a,X)^\top}$ is at least $\kappa$, and $\zeta_t=\sup_{a,x}\norm{\bmphi_t(a,x)}$ is finite.
\end{assumption}

\begin{assumption}[Lower bound and regularization parameters]
\label{asm:tuning}
We have $\sup_{t>T_0}\sqrt{t}\lambda_t<\infty$ and $\eta\leq\sqrt{\underline{v}}/\p{\sqrt{\underline{v}}+\sqrt{\overline{v}}}$.
\end{assumption}

Assumption~\ref{asm:bounded} implies that the interval $[\underline{v},\overline{v}]$ for the truncation in Section~\ref{sec:variance} contains the true conditional variances. Assumption~\ref{asm:basis} is standard for series regression \citep{Newey1997convergencerates}. For the basis functions in \eqref{eq:specific-basis} and \eqref{eq:covariate-basis}, it holds if $\bmb$ is bounded for each $t$ and the smallest eigenvalue of $\E\sqb{\bmb(X)\bmb(X)^\top}$ is bounded away from zero. The condition on $\eta$ in Assumption~\ref{asm:tuning} implies that $\pi^*$ and $\widetilde{\pi}_t$ take values in $[\eta,1-\eta]$.

\subsection{Mean Squared Error and Neyman Regret}
\label{sec:mse}

We first relate the MSE of the A2IPW estimator to the Neyman regret. Let
\begin{align*}
    Q_T=\sum^T_{t=1}\E\sqb{\pi_t(1\mid X_t)\pi_t(0\mid X_t)\p{\frac{\widehat{f}_{t-1}(1,X_t)-f_0(1,X_t)}{\pi_t(1\mid X_t)}+\frac{\widehat{f}_{t-1}(0,X_t)-f_0(0,X_t)}{\pi_t(0\mid X_t)}}^2}.
\end{align*}

\begin{theorem}[MSE of the A2IPW estimator]
\label{thm:mse}
Suppose that Assumption~\ref{asm:bounded} holds, that the estimators $\widehat{f}_{t-1}$ are uniformly bounded, and that $\pi_t(a\mid x)\in[\eta,1-\eta]$ for all $t$, $a$, and $x$. Then, for every $T\geq1$, we have $\E\sqb{\widehat{\theta}^{\mathrm{A2IPW}}_T}=\theta_0$ and
\begin{align}
    T\,\E\sqb{\p{\widehat{\theta}^{\mathrm{A2IPW}}_T-\theta_0}^2}=V(\pi^*)+\frac{\E\sqb{R_T}}{T}+\frac{Q_T}{T}.
    \label{eq:mse}
\end{align}
\end{theorem}

The proof is shown in Appendix~\ref{app:mse}. The theorem holds for any design whose treatment assignment probabilities are known and take values in $[\eta,1-\eta]$. The first term is the smallest efficiency bound, the second term is the loss from the treatment assignment, and the third term is the loss from the estimation of the conditional expected outcomes. A design with a smaller expected Neyman regret has a smaller MSE when the third term is the same. The next theorem shows that the loss from the treatment assignment is a weighted squared error of the Riesz representer.

\begin{theorem}[Neyman regret and the Riesz representer]
\label{thm:representer-error}
Suppose that the conditional variances are positive and bounded and that $\tau_0(X)$ has a finite variance. For every treatment assignment probability $\pi$ with values in $(0,1)$ and $\alpha_\pi$ given by \eqref{eq:representer}, it holds that
\begin{align}
    V(\pi)-V(\pi^*)=\E\sqb{\sum_{a\in\{1,0\}}\pi(a\mid X)\sigma^2_0(a,X)\bigp{\alpha_\pi(a,X)-\alpha_{\pi^*}(a,X)}^2},
    \label{eq:representer-error}
\end{align}
where both sides can be infinite. Under the conditions of Theorem~\ref{thm:mse}, for every $T\geq1$, we also have
\begin{align*}
    &T\,\E\sqb{\p{\widehat{\theta}^{\mathrm{A2IPW}}_T-\theta_0}^2}\\
    &\qquad=V(\pi^*)+\frac{1}{T}\sum^T_{t=1}\E\sqb{\sum_{a\in\{1,0\}}\pi_t(a\mid X_t)\sigma^2_0(a,X_t)\bigp{\alpha_{\pi_t}(a,X_t)-\alpha_{\pi^*}(a,X_t)}^2}+\frac{Q_T}{T}.
\end{align*}
\end{theorem}

The proof is shown in Appendix~\ref{app:representer-error}. The right-hand side of \eqref{eq:representer-error} is the expected squared difference between $\alpha_\pi(A,X)$ and $\alpha_{\pi^*}(A,X)$ weighted by $\sigma^2_0(A,X)$, where $A$ is drawn with probability $\pi$. The equality holds because $\sigma_0(a,x)\abs{\alpha_{\pi^*}(a,x)}$ takes the same value $\sigma_0(1,x)+\sigma_0(0,x)$ for both treatments under the Neyman allocation. Since choosing the treatment assignment probability is equivalent to choosing the Riesz representer, the theorem shows that the MSE depends on this choice through the distance to $\alpha_{\pi^*}$ and $Q_T$.

Riesz regression in \eqref{eq:riesz-regression} also minimizes a squared error of the Riesz representer, but the two squared errors are different. For $w\in\calW$, the right-hand side of \eqref{eq:representer-error} with $\pi=\pi_w$ evaluates $\alpha_{\pi_w}$ with the weights $\pi_w(a\mid X)\sigma^2_0(a,X)$, while Riesz regression evaluates $\alpha_w$ with the weights $\widetilde{\pi}_t(a\mid X)$, which leads to regressor balancing. When the model contains $\alpha_{\pi^*}$, $\widetilde{\pi}_t$ is equal to $\pi^*$, and $\lambda_t=0$, both are minimized at $\alpha_{\pi^*}$. When the model does not contain $\alpha_{\pi^*}$, the Neyman regret also depends on the approximation error of the model, as shown in Sections~\ref{sec:regret} and \ref{sec:outside-allocation}.

\subsection{Neyman Regret with Riesz Regression}
\label{sec:regret}

We next bound the Neyman regret of our design. As shown in Appendix~\ref{app:regret}, we have
\begin{align}
    V(\pi)-V(\pi^*)=\E\sqb{\frac{\p{\sigma_0(1,X)+\sigma_0(0,X)}^2\p{\pi(1\mid X)-\pi^*(1\mid X)}^2}{\pi(1\mid X)\pi(0\mid X)}}
    \label{eq:gap}
\end{align}
for any treatment assignment probability $\pi$ with values in $(0,1)$. Hence, if $\pi_t(a\mid x)\in[\eta,1-\eta]$, the Neyman regret is of the same order as the sum of the squared errors $\norm{\pi_t-\pi^*}_2^2$.

\paragraph{Errors of the estimated Neyman allocation.}
The squared error $\norm{\pi_t-\pi^*}_2^2$ depends on the Neyman error in \eqref{eq:neyman-error}. When $\calW_t=\R^{p_t}$ and $\lambda_t=0$, the first-order condition \eqref{eq:balancing} implies, for every $w\in\R^{p_t}$,
\begin{align}
    &\Biggp{\frac{1}{t-1}\sum^{t-1}_{s=1}\sum_{a\in\{1,0\}}\widetilde{\pi}_t(a\mid X_s)\bmphi_t(a,X_s)\bmphi_t(a,X_s)^\top}\p{\widehat{w}_t-w}\notag\\
    &\qquad=\bigp{\Delta_t(\alpha_w,\phi_{t,1}),\dots,\Delta_t(\alpha_w,\phi_{t,p_t})}^\top,
    \label{eq:parameter-error}
\end{align}
where $\phi_{t,j}$ is the $j$-th element of $\bmphi_t$. Hence, when the matrix on the left-hand side is invertible, the difference between $\widehat{w}_t$ and $w$ is determined by the Neyman errors of $\alpha_w$ under the estimated Neyman allocation. Let
\begin{align*}
    h_t(a,x)=\bigp{\widetilde{\pi}_t(a\mid x)-\pi^*(a\mid x)}\alpha_{\pi^*}(a,x).
\end{align*}
By \eqref{eq:riesz-identity} with $\pi=\pi^*$, the Neyman errors are
\begin{align*}
    &\Delta_t(\alpha_w,\phi_{t,j})\\
    &\qquad=\frac{1}{t-1}\sum^{t-1}_{s=1}\sum_{a\in\{1,0\}}\Bigp{-h_t(a,X_s)+\widetilde{\pi}_t(a\mid X_s)\bigp{\alpha_{\pi^*}(a,X_s)-\alpha_w(a,X_s)}}\phi_{t,j}(a,X_s).
\end{align*}
The second term in the parentheses comes from the approximation of $\alpha_{\pi^*}$ by the model. The first term gives the averages of $h_t$ weighted by the basis functions, which determine the least squares regression of $h_t$ on the basis functions. These averages bound the effect of the errors of $\widetilde{\pi}_t$ on $\widehat{w}_t$ when the smallest eigenvalue of the matrix in \eqref{eq:parameter-error} is bounded away from zero. For $s\leq t-1$, let $\widehat{h}_t(a,X_s)$ be the fitted values of the least squares regression of $h_t(a,X_s)$ on $\bmphi_t(a,X_s)$ over $a\in\{1,0\}$ and the past units. We make the following assumption on these fitted values.

\begin{assumption}[Errors of the estimated Neyman allocation]
\label{asm:average}
There is a constant $C$ such that, for every $t>T_0$, it holds that
\begin{align*}
    \E\sqb{\frac{1}{t-1}\sum^{t-1}_{s=1}\sum_{a\in\{1,0\}}\widehat{h}_t(a,X_s)^2}\leq C\,\frac{p_t}{t}.
\end{align*}
\end{assumption}

The left-hand side is the sum of the expected squares of at most $p_t$ averages of $h_t$ over the past covariates, where the weights are orthonormal linear combinations of the basis functions, and the assumption holds if the expected square of each average is at most $C/t$. The averages can satisfy this condition even if $\norm{\widetilde{\pi}_t-\pi^*}_2$ converges at a slower rate, because the errors of the estimated conditional variances at different covariate values can have opposite signs. Appendix~\ref{app:histogram} gives an example of such estimators when the dimension $d$ of the covariates is $1$ or $2$ and the conditional expected outcomes and the conditional variances are Lipschitz continuous.

\paragraph{Upper bound.}
Our bound depends on the errors in Assumption~\ref{asm:average} and the squared approximation error of the model, which is
\begin{align}
    \inf_{w\in\calW_t}\sum_{a\in\{1,0\}}\norm{\alpha_w(a,\cdot)-\alpha_{\pi^*}(a,\cdot)}_2^2.
    \label{eq:approximation-error}
\end{align}

\begin{theorem}[Neyman regret with Riesz regression]
\label{thm:regret}
Suppose that Assumptions~\ref{asm:bounded}--\ref{asm:average} hold. Then, for constants $r>0$ and $q\geq0$, the following statements hold for our design:
\begin{enumerate}
    \item[(i)] If, for every $t>T_0$, the squared approximation error in \eqref{eq:approximation-error} is at most $Cp_t^{-2r/d}$, $\zeta_t^2\leq Cp_t$, and $ct^{d/(2r+d)}\leq p_t\leq Ct^{d/(2r+d)}$, then $\E\sqb{R_T}\leq CT^{d/(2r+d)}$ holds for every $T\geq1$.
    \item[(ii)] If, for every $t>T_0$, the squared approximation error in \eqref{eq:approximation-error} is at most $C/t$, $\zeta_t^2\leq Cp_t^2$, and $p_t\leq C(1+\log t)^q$, then $\E\sqb{R_T}\leq C(1+\log T)^{q+1}$ holds for every $T\geq1$.
\end{enumerate}
\end{theorem}

The proof is shown in Appendix~\ref{app:regret}. It bounds $\E\sqb{\norm{\pi_t-\pi^*}_2^2}$ by a constant times the sum of $p_t/t$ and the squared approximation error in \eqref{eq:approximation-error}. In statement (i), both terms are at most of order $t^{-2r/(2r+d)}$, and their sum over $t$ is at most of order $T^{d/(2r+d)}$. If the basis functions are fixed and the model contains $\alpha_{\pi^*}$, statement (ii) holds with $q=0$ and gives $\E\sqb{R_T}=O(\log T)$.

\paragraph{Choice of the basis functions.}
The condition on the approximation error concerns only the ratio of the conditional standard deviations, since $1/\pi^*(1\mid x)=1+\sigma_0(0,x)/\sigma_0(1,x)$ and $1/\pi^*(0\mid x)=1+\sigma_0(1,x)/\sigma_0(0,x)$. For $r>0$, we say that a function on $[0,1]^d$ has H\"older smoothness $r$ if its partial derivatives up to order $\lceil r\rceil-1$ are bounded and those of order $\lceil r\rceil-1$ are H\"older continuous with exponent $r-\lceil r\rceil+1$. Suppose that the density of $X$ on $\calX=[0,1]^d$ is bounded away from zero and infinity and that $\sigma_0(0,\cdot)/\sigma_0(1,\cdot)$ has H\"older smoothness $r$. By Assumption~\ref{asm:bounded}, its inverse then has the same smoothness. If $\bmb$ in \eqref{eq:specific-basis} consists of the normalized tensor products of B-splines in Appendix~\ref{app:histogram} with a fixed degree that is at least $r$, and $p_t$ is of order $t^{d/(2r+d)}$, the conditions of statement (i) on the basis functions hold with $\calW_t=\R^{p_t}$ \citep{Newey1997convergencerates,Belloni2015somenew}. If $d=1$ and the ratio is an analytic function, polynomials satisfy those of statement (ii) with $q=1$, as shown in Appendix~\ref{app:histogram}.

\paragraph{Covariate balancing.}
For covariate balancing, the model in \eqref{eq:covariate-basis} does not approximate $\alpha_{\pi^*}$ unless $\pi^*(1\mid\cdot)$ is close to $1/2$, because the difference $\alpha_w(1,x)-\alpha_w(0,x)$ is $4$. However, the treatment assignment probability in \eqref{eq:covariate-assignment} can approximate $\pi^*$ if the linear combinations of $\bmb$ approximate $\pi^*(1\mid\cdot)-1/2$. We write $\bmb_t$ and $k_t$ for $\bmb$ and $k$ when they depend on $t$.

\begin{proposition}[Neyman regret with covariate balancing]
\label{prop:covariate}
Suppose that Assumptions~\ref{asm:bounded}--\ref{asm:tuning} hold for the basis functions and the parameter set in \eqref{eq:covariate-basis} and that Assumption~\ref{asm:average} holds with $\alpha_{1/2}$ in place of $\alpha_{\pi^*}$ in $h_t$. Then, statements (i) and (ii) of Theorem~\ref{thm:regret} hold with the squared approximation error in \eqref{eq:approximation-error} replaced by $\min_{c\in\R^{k_t}}\norm{\pi^*(1\mid\cdot)-1/2-\bmb_t^\top c}_2^2$.
\end{proposition}

The proof is shown in Appendix~\ref{app:regret}. Since $\pi^*(1\mid\cdot)$ has the same H\"older smoothness as the ratio of the conditional standard deviations, Theorem~\ref{thm:regret} with \eqref{eq:specific-basis} and Proposition~\ref{prop:covariate} give the same order for the spline basis functions.

\paragraph{Lower bound.}
When $d\in\{1,2\}$ and $r\geq1$, no design has a smaller order than that in statement (i) of Theorem~\ref{thm:regret} uniformly over the distributions for which the ratio of the conditional standard deviations has H\"older smoothness $r$.

\begin{proposition}[Lower bound on the Neyman regret]
\label{prop:lower}
Let $d\in\{1,2\}$, $r\geq1$, and $K>1$. Consider the distributions of $(X,Y(1),Y(0))$ such that $X$ is uniformly distributed on $[0,1]^d$, Assumption~\ref{asm:bounded} and Assumption~\ref{asm:smooth} in Appendix~\ref{app:histogram} hold with given constants, and $\sigma_0(0,\cdot)/\sigma_0(1,\cdot)$ has H\"older smoothness $r$ with $K$ as the bound on the ratio and its partial derivatives and as the constant in the H\"older continuity. Suppose that the Lipschitz constants in Assumption~\ref{asm:smooth} are positive and that $\underline{v}+\delta<\min\cb{\overline{v}-\delta,C_Y^2}$ holds for $\delta$ in the same assumption. Then, there is a constant $c>0$ such that, for every design and every $T\geq1$, the supremum of $\E\sqb{R_T}$ over these distributions is at least $cT^{d/(2r+d)}$.
\end{proposition}

The proof is shown in Appendix~\ref{app:lower} and uses the construction in \citet{LiSimchiLevi2026average}. In the example of Appendix~\ref{app:histogram}, our design with the spline basis functions attains this order, although the conditional variances are only assumed to be Lipschitz continuous.

\subsection{Neyman Regret without Riesz Regression}
\label{sec:comparison}

We compare our design with the design of \citet{Kato2020efficientadaptive}, which directly assigns treatments with the estimated Neyman allocation, that is, $\pi_t=\widetilde{\pi}_t$ for $t>T_0$. By \eqref{eq:gap}, the Neyman regret of this design is determined by the squared errors $\norm{\widetilde{\pi}_t-\pi^*}_2^2$.

\begin{theorem}[Neyman regret without Riesz regression]
\label{thm:direct}
Suppose that Assumption~\ref{asm:bounded} holds and that $\pi_t=\widetilde{\pi}_t$ for every $t>T_0$. For a constant $\rho\in(0,1)$, the following statements hold:
\begin{enumerate}
    \item[(i)] If $\E\sqb{\norm{\widetilde{\pi}_t-\pi^*}_2^2}\leq Ct^{-\rho}$ holds for every $t>T_0$, then $\E\sqb{R_T}\leq CT^{1-\rho}$ holds for every $T\geq1$.
    \item[(ii)] If there is $t_0>T_0$ such that $\E\sqb{\norm{\widetilde{\pi}_t-\pi^*}_2^2}\geq ct^{-\rho}$ holds for every $t\geq t_0$, then $\E\sqb{R_T}\geq cT^{1-\rho}$ holds for every $T\geq2t_0$.
\end{enumerate}
\end{theorem}

The proof is shown in Appendix~\ref{app:direct}. The constant $\rho$ depends on the estimator, the smoothness of the conditional expected outcomes and the conditional variances, and the dimension of the covariates, and Section~\ref{sec:existing} gives its value when the conditional variances are estimated at the nonparametric rate for H\"older classes. The expected Neyman regret of our design in statement (i) of Theorem~\ref{thm:regret} has a smaller order than $T^{1-\rho}$ if $2r/(2r+d)>\rho$, and that in statement (ii) has a smaller order for every $\rho\in(0,1)$.

In the example of Appendix~\ref{app:histogram} with $d\in\{1,2\}$, both designs use the same estimators of the conditional variances. Under the conditions of Proposition~\ref{prop:histogram-error}, we have $\rho=2/(d+2)$, and the expected Neyman regret without Riesz regression is of order $T^{d/(d+2)}$. If the ratio of the conditional standard deviations has H\"older smoothness $r\geq1$, the expected Neyman regret of our design with the spline basis functions is $O\bigp{T^{d/(2r+d)}}$, whose order is smaller for $r>1$. The order is smaller because the basis functions use the smoothness of the ratio, while the estimators use only the Lipschitz continuity of each conditional variance. Theorems~\ref{thm:mse}, \ref{thm:regret}, and \ref{thm:direct} imply the following result for the MSE.

\begin{corollary}[Comparison of the MSEs]
\label{cor:mse}
Suppose that our design satisfies the conditions of statement (i) of Theorem~\ref{thm:regret} with $2r/(2r+d)>\rho$ or those of statement (ii) and that the design without Riesz regression satisfies the condition in statement (ii) of Theorem~\ref{thm:direct}. Let $\widehat{\theta}^{\mathrm{A2IPW}}_T$ and $\widetilde{\theta}^{\mathrm{A2IPW}}_T$ be the A2IPW estimators under our design and under the design without Riesz regression, respectively, where the estimators $\widehat{f}_{t-1}$ are uniformly bounded in both designs. If $Q_T=o\bigp{T^{1-\rho}}$ holds under our design, then there are constants $c>0$ and $T_1$ such that
\begin{align*}
    \E\sqb{\p{\widetilde{\theta}^{\mathrm{A2IPW}}_T-\theta_0}^2}-\E\sqb{\p{\widehat{\theta}^{\mathrm{A2IPW}}_T-\theta_0}^2}\geq cT^{-(1+\rho)}
\end{align*}
holds for every $T\geq T_1$.
\end{corollary}

The proof is shown in Appendix~\ref{app:direct}. For example, the condition on $Q_T$ holds when $f_0$ is linear in fixed basis functions and $\widehat{f}_{t-1}$ is the truncated ridge regression estimator in Lemma~\ref{lem:ridge}.

\subsection{Asymptotic Normality and Efficiency of the A2IPW Estimator}
\label{sec:asymptotic}

We show the asymptotic distribution of the A2IPW estimator. Let
\begin{align*}
    \widehat{\psi}_t&=\alpha_{\pi_t}(A_t,X_t)\bigp{Y_t-\widehat{f}_{t-1}(A_t,X_t)}+\widehat{f}_{t-1}(1,X_t)-\widehat{f}_{t-1}(0,X_t),\\
    \widehat{V}_T&=\frac{1}{T}\sum^T_{t=1}\p{\widehat{\psi}_t-\widehat{\theta}^{\mathrm{A2IPW}}_T}^2.
\end{align*}

\begin{theorem}[Asymptotic normality of the A2IPW estimator]
\label{thm:clt}
Suppose that Assumption~\ref{asm:bounded} holds, that the estimators $\widehat{f}_{t-1}$ are uniformly bounded, and that $\pi_t(a\mid x)\in[\eta,1-\eta]$ for all $t$, $a$, and $x$. If $\norm{\pi_t-\pi^\dagger}_2\xrightarrow{\rmp}0$ holds for a fixed treatment assignment probability $\pi^\dagger$ and $\norm{\widehat{f}_{t-1}(a,\cdot)-f_0(a,\cdot)}_2\xrightarrow{\rmp}0$ holds for $a\in\{1,0\}$ as $t\to\infty$, then we have
\begin{align*}
    \sqrt{T}\p{\widehat{\theta}^{\mathrm{A2IPW}}_T-\theta_0}\xrightarrow{\rmd}\mathcal{N}\bigp{0,V(\pi^\dagger)},\qquad
    \widehat{V}_T\xrightarrow{\rmp}V(\pi^\dagger)
\end{align*}
as $T\to\infty$.
\end{theorem}

The proof is shown in Appendix~\ref{app:clt}. Under the conditions of either statement of Theorem~\ref{thm:regret}, the condition on $\pi_t$ holds with $\pi^\dagger=\pi^*$. If the conditions on $\widehat{f}_{t-1}$ also hold, the asymptotic variance is equal to $V(\pi^*)$, the smallest efficiency bound among all treatment assignment probabilities. \citet{Armstrong2022asymptoticefficiency} shows that adaptive experiments cannot improve this bound asymptotically.

If $\widehat{f}_{t-1}$ converges to a fixed bounded function other than $f_0$, the proof shows that the results hold with $V(\pi^\dagger)$ replaced by the sum of $V(\pi^\dagger)$ and the limit of $Q_T/T$. In both cases, an asymptotic $95\%$ confidence interval for $\theta_0$ is $\widehat{\theta}^{\mathrm{A2IPW}}_T\pm1.96\sqrt{\widehat{V}_T/T}$.

\subsection{Regression Adjustment Estimator}
\label{sec:ra}

We next consider the regression adjustment estimator. Let
\begin{align*}
    e_{\alpha,T}&=\min_{w\in\R^{p_T}}\Biggp{\sum_{a\in\{1,0\}}\norm{\alpha_{\pi^*}(a,\cdot)-\bmphi_T(a,\cdot)^\top w}_2^2}^{1/2},\\
    e_{f,T}&=\min_{\beta\in\R^{p_T}}\Biggp{\sum_{a\in\{1,0\}}\norm{f_0(a,\cdot)-\bmphi_T(a,\cdot)^\top\beta}_2^2}^{1/2}
\end{align*}
be the errors in the approximation of $\alpha_{\pi^*}$ and $f_0$ by the basis functions $\bmphi_T$ in the regression.

\begin{theorem}[Asymptotic efficiency of the regression adjustment estimator]
\label{thm:ra}
Suppose that Assumptions~\ref{asm:bounded} and \ref{asm:basis} hold and that $\pi_t(a\mid x)\in[\eta,1-\eta]$ for all $t$, $a$, and $x$. If $\zeta_T^2(1+\log p_T)=o(T)$ and
\begin{align}
    \p{\sqrt{p_T}+\sqrt{\E\sqb{R_T}}+\sqrt{T}\,e_{\alpha,T}}\p{\sqrt{p_T}+\sqrt{T}\,e_{f,T}}=o\bigp{\sqrt{T}}
    \label{eq:ra-condition}
\end{align}
hold as $T\to\infty$, then we have $\sqrt{T}\bigp{\widehat{\theta}^{\mathrm{RA}}_T-\theta_0}\xrightarrow{\rmd}\mathcal{N}\p{0,V(\pi^*)}$.
\end{theorem}

The proof is shown in Appendix~\ref{app:ra}. The theorem requires neither $\alpha_{\pi^*}$ nor $f_0$ to be linear in the basis functions. The condition \eqref{eq:ra-condition} implies that the product $e_{\alpha,T}e_{f,T}$ is $o(T^{-1/2})$, while each of the two errors can converge to zero at a slower rate, as in debiased machine learning \citep{Chernozhukov2018doubledebiased}. It depends on the design only through $\E\sqb{R_T}$, and a smaller expected Neyman regret makes it weaker.

\begin{corollary}[Regression adjustment estimator under our design]
\label{cor:ra}
Suppose that $\pi_t$ is given by our design. Then, the convergence in distribution in Theorem~\ref{thm:ra} holds in each of the following cases:
\begin{enumerate}
    \item[(i)] The conditions of statement (i) of Theorem~\ref{thm:regret} hold with $r>d/2$, and there are constants $C$ and $s>d/2$ such that $e_{f,T}\leq Cp_T^{-s/d}$ holds for every $T>T_0$.
    \item[(ii)] The conditions of statement (ii) of Theorem~\ref{thm:regret} hold, and $(1+\log T)^{(q+1)/2}e_{f,T}$ converges to zero as $T\to\infty$.
\end{enumerate}
\end{corollary}

The proof is shown in Appendix~\ref{app:ra}. For the spline basis functions in Section~\ref{sec:regret}, the condition on $e_{f,T}$ in case (i) holds if $f_0(1,\cdot)$ and $f_0(0,\cdot)$ have H\"older smoothness $s$ and the degree of the B-splines is at least $s$. If $\pi_t$ and $\widehat{f}_{t-1}$ also satisfy the conditions of Theorem~\ref{thm:clt} with $\pi^\dagger=\pi^*$, then $\widehat{\theta}^{\mathrm{RA}}_T\pm1.96\sqrt{\widehat{V}_T/T}$ is an asymptotic $95\%$ confidence interval for $\theta_0$. With the basis functions in \eqref{eq:covariate-basis}, $e_{\alpha,T}$ converges to zero only if $\pi^*(1\mid x)\pi^*(0\mid x)$ does not depend on $x$, and Section~\ref{sec:heterogeneity} considers the asymptotic bias in the other cases. Appendix~\ref{app:infinite} considers the MSE of this estimator.

The left-hand side of \eqref{eq:ra-condition} is a product of the two factors because least squares gives exact balancing over all the $T$ units. Let $\widehat{\alpha}^{\mathrm{RA}}_T(a,x)=\bmphi_T(a,x)^\top w$, where $w$ is chosen so that the average of $\widehat{\alpha}^{\mathrm{RA}}_T(A_t,X_t)\bmphi_T(A_t,X_t)$ over $t\in[T]$ is equal to that of $\bmphi_T(1,X_t)-\bmphi_T(0,X_t)$. If such $w$ exists and $f_0$ is linear in the basis functions, then we have
\begin{align}
    \widehat{\theta}^{\mathrm{RA}}_T=\frac{1}{T}\sum^T_{t=1}\Bigp{\widehat{\alpha}^{\mathrm{RA}}_T(A_t,X_t)\bigp{Y_t-f_0(A_t,X_t)}+f_0(1,X_t)-f_0(0,X_t)}.
    \label{eq:orthogonalization}
\end{align}
The right-hand side is the average of the Neyman orthogonal score with the true conditional expected outcomes, although the estimator does not use them. \citet{Kato2026generalizedriesz} calls this property automatic Neyman orthogonalization.

\section{Discussion}
\label{sec:discussion}

This section discusses how the choice of the basis functions affects the Neyman regret and the ATE estimators. We also discuss how regularization affects the ATE estimators and compare our results with existing results. The basis functions are fixed in Sections~\ref{sec:outside-allocation}--\ref{sec:heterogeneity}.

\subsection{Approximation of the Neyman Allocation}
\label{sec:outside-allocation}

We consider the case where $\alpha_{\pi^*}$ is not linear in fixed basis functions, for a convex parameter set $\calW$, such as $\R^p$ and the set in \eqref{eq:covariate-basis}. Let
\begin{align*}
    w^\dagger=\argmin_{w\in\calW}\E\sqb{\sum_{a\in\{1,0\}}\pi^*(a\mid X)\bigp{\alpha_{\pi^*}(a,X)-\alpha_w(a,X)}^2},
\end{align*}
and let $\pi^\dagger=\pi_{w^\dagger}$ be the treatment assignment probability given by $\alpha_{w^\dagger}$, as defined in Section~\ref{sec:assignment}.

\begin{proposition}[Neyman regret under misspecification]
\label{prop:outside}
Suppose that Assumptions~\ref{asm:bounded}--\ref{asm:tuning} hold with fixed basis functions, that $\calW$ is convex, and that Assumption~\ref{asm:average} holds with $\alpha_{w^\dagger}$ in place of $\alpha_{\pi^*}$ in $h_t$. Then, there is a constant $C$ such that, for every $T\geq1$, we have
\begin{align*}
    \abs{\E\sqb{R_T}-T\p{V(\pi^\dagger)-V(\pi^*)}}&\leq C\sqrt{T},\\
    V(\pi^\dagger)-V(\pi^*)&\leq C\min_{w\in\calW}\sum_{a\in\{1,0\}}\norm{\alpha_{\pi^*}(a,\cdot)-\alpha_w(a,\cdot)}_2^2.
\end{align*}
For covariate balancing in \eqref{eq:covariate-basis}, $V(\pi^\dagger)-V(\pi^*)\leq C\min_{c\in\R^k}\norm{\pi^*(1\mid\cdot)-1/2-\bmb^\top c}_2^2$ also holds.
\end{proposition}

The proof is shown in Appendix~\ref{app:outside}. If $V(\pi^\dagger)>V(\pi^*)$, the expected Neyman regret increases linearly in $T$, and the increase per unit is at most a constant times the squared error in the approximation of $\alpha_{\pi^*}$ by the basis functions. For covariate balancing, it is also at most a constant times the squared error in the approximation of $\pi^*(1\mid\cdot)-1/2$ by the linear combinations of $\bmb$. In contrast, the expected Neyman regret without Riesz regression is $O\bigp{T^{1-\rho}}$ in Theorem~\ref{thm:direct} without a condition on the basis functions, and it is therefore smaller than that of our design in this case when $T$ is sufficiently large. The bound in statement (i) of Theorem~\ref{thm:regret} does not have this linear term, because the approximation error converges to zero. The proof also shows that $\pi_t$ converges to $\pi^\dagger$ at the parametric rate, so that the condition on $\pi_t$ in Theorem~\ref{thm:clt} holds with this $\pi^\dagger$.

\subsection{Approximation of the Conditional Expected Outcomes}
\label{sec:outside-mean}

The A2IPW estimator is unbiased for any uniformly bounded $\widehat{f}_{t-1}$ by Theorem~\ref{thm:mse}. The regression adjustment estimator depends on the basis functions through least squares, and its limit depends on the treatment assignment. For a treatment assignment probability $\pi$ with values in $[\eta,1-\eta]$, let
\begin{align*}
    \beta(\pi)&=\argmin_{\beta\in\R^p}\E\sqb{\sum_{a\in\{1,0\}}\pi(a\mid X)\p{f_0(a,X)-\bmphi(a,X)^\top\beta}^2},\\
    B(\pi)&=\E\sqb{\bigp{\bmphi(1,X)-\bmphi(0,X)}^\top\beta(\pi)}-\theta_0,
\end{align*}
and let $\overline{\pi}_T=\frac{1}{T}\sum^T_{t=1}\pi_t$. We call $B(\pi)$ the asymptotic bias, because the following proposition implies that the regression adjustment estimator converges in probability to $\theta_0+B(\pi)$ if all treatments are assigned with probability $\pi$. Let $\calG_T$ be the event that the smallest eigenvalue of the average of $\bmphi(A_t,X_t)\bmphi(A_t,X_t)^\top$ over $t\in[T]$ is at least $\eta\kappa/2$. Lemma~\ref{lem:gram} shows that the probability of $\calG_T$ converges to one exponentially fast.

\begin{proposition}[Asymptotic bias of the regression adjustment estimator]
\label{prop:bias}
Suppose that Assumptions~\ref{asm:bounded} and \ref{asm:basis} hold with fixed basis functions and that $\pi_t(a\mid x)\in[\eta,1-\eta]$ for all $t$, $a$, and $x$. Then, there is a constant $C$ such that the following statements hold for every $T\geq1$:
\begin{enumerate}
    \item[(i)] $\E\sqb{\p{\widehat{\theta}^{\mathrm{RA}}_T-\theta_0-B(\overline{\pi}_T)}^2\mathbbm{1}\sqb{\calG_T}}\leq C/T$.
    \item[(ii)] If $\alpha_\pi$ is linear in the basis functions, then $B(\pi)=0$ holds.
    \item[(iii)] If $\alpha_{\pi_t}$ is linear in the basis functions for all $t\in[T]$, then $\abs{B(\overline{\pi}_T)}\leq\frac{C}{T}\sum^T_{t=1}\norm{\pi_t-\overline{\pi}_T}_2^2$ holds.
\end{enumerate}
\end{proposition}

The proof is shown in Appendix~\ref{app:bias}. By definition, $B(\pi)=0$ also holds for any $\pi$ if the conditional expected outcomes are linear in the basis functions. This fact and statement (ii) show that the regression adjustment estimator is doubly robust in the sense that the asymptotic bias is zero if either the conditional expected outcomes or the Riesz representer is linear in the basis functions. In adaptive experiments, the Riesz representer under the average $\overline{\pi}_T$ is not necessarily linear in the basis functions even if each $\alpha_{\pi_t}$ is. Statement (iii) shows that the asymptotic bias in this case converges to zero when $\pi_t$ converges.

Proposition~\ref{prop:bias} explains how the parameter set $\calW$ affects the regression adjustment estimator. With the model of treatment assignment probabilities, $\alpha_{\pi_t}$ is linear in the basis functions for all $t$ if $\alpha_{1/2}$, the Riesz representer for the first $T_0$ units, also has this property, and the regression adjustment estimator is consistent if $\pi_t$ converges. On the other hand, this model restricts $\pi_t$ to $\Pi$, and the expected Neyman regret increases linearly in $T$ if $\inf_{\pi\in\Pi}\norm{\pi-\pi^*}_2>0$. When $\calW=\R^p$, $\overline{\pi}_T$ converges to $\pi^\dagger$ under the conditions of Proposition~\ref{prop:outside}. The Riesz representer under $\pi^\dagger$ is not necessarily linear in the basis functions, and the asymptotic bias $B(\pi^\dagger)$ can remain.

\subsection{Covariate Balancing and Treatment Effect Heterogeneity}
\label{sec:heterogeneity}

The balanced functions determine for which errors of the conditional expected outcomes the Neyman error is zero \citep{Kato2026covariatebalancing}. Suppose that the treatment effect is homogeneous, that is, $\tau_0(x)=\theta_0$ for all $x\in\calX$. Then, we have $f_0(a,x)=f_0(0,x)+\mathbbm{1}\sqb{a=1}\theta_0$, and the component of $f_0$ that varies with the covariates is a function of the covariates alone. An error $\gamma$ in the estimation of this component satisfies $\gamma(1,x)=\gamma(0,x)$, and the Neyman error in \eqref{eq:neyman-error} is zero under covariate balancing with $\lambda_t=0$ if $\gamma$ is linear in $\bmb$. If the treatment effect is heterogeneous, $f_0(a,x)$ also contains the component $\mathbbm{1}\sqb{a=1}\p{\tau_0(x)-\theta_0}$. An error in the estimation of this component depends on the treatment, and covariate balancing does not balance it in general. The following proposition shows the implication of this difference for the regression adjustment estimator.

\begin{proposition}[Asymptotic bias with covariate balancing]
\label{prop:heterogeneity}
Suppose that Assumptions~\ref{asm:bounded} and \ref{asm:basis} hold for fixed basis functions $\bmphi$ in \eqref{eq:covariate-basis}. If the constant function and $\pi(1\mid\cdot)$ are linear in $\bmb$ for a treatment assignment probability $\pi$ with values in $[\eta,1-\eta]$, then we have
\begin{align*}
    \theta_0+B(\pi)=\frac{\E\sqb{\pi(1\mid X)\pi(0\mid X)\tau_0(X)}}{\E\sqb{\pi(1\mid X)\pi(0\mid X)}}.
\end{align*}
In particular, $B(\pi)=0$ holds if the treatment effect is homogeneous.
\end{proposition}

The proof is shown in Appendix~\ref{app:heterogeneity}. Under covariate balancing, $\pi_t(1\mid\cdot)$ in \eqref{eq:covariate-assignment} is linear in $\bmb$ for all $t$ if the constant function is linear in $\bmb$ and the truncation has no effect. The average $\overline{\pi}_T(1\mid\cdot)$ is then also linear in $\bmb$. Hence, if the treatment effect is homogeneous, $B(\overline{\pi}_T)=0$ holds for any function $f_0(0,\cdot)$, including those that are not linear in $\bmb$. If the treatment effect is heterogeneous, $\theta_0+B(\overline{\pi}_T)$ is a weighted average of $\tau_0(X)$, whose weights $\overline{\pi}_T(1\mid X)\overline{\pi}_T(0\mid X)$ are the overlap weights \citep{Li2018balancingcovariates}. This average differs from $\theta_0$ in general, even when both $f_0(1,\cdot)$ and $f_0(0,\cdot)$ are linear in $\bmb$.

Regressor balancing with the treatment-specific basis functions in \eqref{eq:specific-basis} does not require a homogeneous treatment effect. By Proposition~\ref{prop:bias}, $B(\pi)=0$ holds if the conditional expected outcomes are linear in $\bmb$ or if $\alpha_\pi$ is linear in the basis functions, regardless of $\tau_0$. We therefore use basis functions of both the treatment and the covariates in the definition of our design. Covariate balancing has fewer parameters and is sufficient when the treatment effect is homogeneous and both the constant function and $\overline{\pi}_T(1\mid\cdot)$ are linear in $\bmb$. For the A2IPW estimator, neither choice causes a bias, and the choice affects the MSE through $R_T$ and $Q_T$ in Theorem~\ref{thm:mse}.

\subsection{Regularization and Overfitting}
\label{sec:regularization}

This subsection explains why we recommend the A2IPW estimator when Riesz regression or the estimation of the conditional expected outcomes is regularized and when the estimators of the conditional expected outcomes interpolate the outcomes.

\paragraph{Regularization.}
When the number of basis functions is large relative to the sample size, we often regularize Riesz regression and the estimation of the conditional expected outcomes. If the conditional expected outcomes are estimated with regularization, the equality \eqref{eq:ra-aipw} does not hold in general, and the regression adjustment with these estimates can have a regularization bias. Regularization in Riesz regression affects the regression adjustment estimator only through the treatment assignment. In contrast, the A2IPW estimator is unbiased for regularized $\widehat{f}_{t-1}$ and for any treatment assignment probabilities in $[\eta,1-\eta]$ by Theorem~\ref{thm:mse}.

\paragraph{Interpolating estimators.}
When the number of basis functions exceeds the sample size, the estimators of the conditional expected outcomes can interpolate the outcomes. Such estimators can still predict the outcomes well, which is known as benign overfitting \citep{Bartlett2020benignoverfitting,Tsigler2023benignoverfitting}. If we compute an interpolating estimator from all $T$ units, all the residuals are zero, and the AIPW estimator does not depend on the Riesz representer. It is equal to the average of the differences between the estimated conditional expected outcomes under treatment and control, which is the regression adjustment estimator for the least squares estimator with the minimum norm. The A2IPW estimator evaluates the residual $Y_t-\widehat{f}_{t-1}(A_t,X_t)$ with an estimator that does not use $Y_t$, and the residual is not zero in general. Under the condition on $\pi_t$, Theorem~\ref{thm:clt} applies to an interpolating estimator $\widehat{f}_{t-1}$ if it is uniformly bounded and converges to $f_0$ in the $L^2$ norm.

\paragraph{Regression adjustment with interpolating estimators.}
The regression adjustment estimator can also be accurate in this case, depending on the eigenvalues and the eigenspaces of $\widehat{\Sigma}=\frac{1}{T}\sum^T_{t=1}\bmphi(A_t,X_t)\bmphi(A_t,X_t)^\top$. Suppose that $f_0(a,x)=\bmphi(a,x)^\top\beta_0$ holds for some $\beta_0\in\R^p$. For simplicity, suppose also that the regressors are fixed and the errors $Y_t-f_0(A_t,X_t)$ are independent with mean zero and variance $\sigma^2$, which excludes treatment assignment based on the past outcomes. Let $\overline{\bmphi}_T=\frac{1}{T}\sum^T_{t=1}\bigp{\bmphi(1,X_t)-\bmphi(0,X_t)}$, and let $\widehat{\Sigma}^+$ be the pseudo-inverse of $\widehat{\Sigma}$. The bias of the estimator for $\frac{1}{T}\sum^T_{t=1}\tau_0(X_t)$ is $-\overline{\bmphi}_T^\top\p{I-\widehat{\Sigma}^+\widehat{\Sigma}}\beta_0$, and its variance is $\frac{\sigma^2}{T}\overline{\bmphi}_T^\top\widehat{\Sigma}^+\overline{\bmphi}_T$. Hence, the bias is zero if $\overline{\bmphi}_T$ is orthogonal to the component of $\beta_0$ in the null space of $\widehat{\Sigma}$, and the variance is large if $\overline{\bmphi}_T$ has large components in the eigenspaces with small positive eigenvalues.

These eigenvalues and eigenspaces depend on the treatment assignment. For independent and identically distributed observations, \citet{Kato2022benignoverfitting} gives conditions under which the least squares estimators with the minimum norm, computed from $\bmb(X)$ in each treatment group separately, predict the conditional average treatment effect with a mean squared error that converges to zero in probability. In addition to the condition for benign overfitting on the eigenvalues of $\E\sqb{\bmb(X)\bmb(X)^\top}$, it assumes that $\E\sqb{\pi(a\mid X)\bmb(X)\bmb(X)^\top}$ is proportional to this matrix for each $a\in\{1,0\}$, where $\pi$ is the treatment assignment probability. This assumption holds if the treatment assignment probability does not depend on the covariates, but it does not hold in general in our design. Theorems~\ref{thm:mse} and \ref{thm:clt} for the A2IPW estimator do not require it.

\subsection{Relation to Existing Results}
\label{sec:existing}

We compare the order of the Neyman regret with existing bounds and our design with other models of the Neyman allocation. We then consider two special cases of the basis functions.

\paragraph{Order of the Neyman regret.}
Appendix~F.4 of \citet{LiSimchiLevi2026average} gives a minimax lower bound on $\E\sqb{V(\pi)-V(\pi^*)}$ for treatment assignment probabilities $\pi$ estimated from $n$ observations, which is of the order of the square of the rate at which the conditional variances can be estimated. For functions on $[0,1]^d$ with H\"older smoothness $s$, this rate is $n^{-s/(2s+d)}$, and the sum of its square over $n\leq T$ is of order $T^{d/(2s+d)}$. This order is equal to that in Theorem~\ref{thm:direct} with $\rho=2s/(2s+d)$. Statement (i) of Theorem~\ref{thm:regret} gives an order of the same form, in which the smoothness $s$ of the conditional variances is replaced by the smoothness $r$ of the ratio of the conditional standard deviations. The ratio is at least as smooth as the conditional variances, and the order is smaller if it is smoother. If each conditional variance also has smoothness $r$ and is estimated at the corresponding rate, Theorem~\ref{thm:direct} gives an upper bound of the same order for the design without Riesz regression. \citet{Fan2025sloaci} derives an upper bound of order $T^{d/(2s+d)}$ up to logarithmic factors for a different regret, which includes the estimation errors of the conditional expected outcomes with smoothness $s$, when the conditional variances do not depend on the covariates.

\paragraph{Other models of the Neyman allocation.}
Other estimators can also fit a model with $p_t$ parameters to the Neyman allocation, such as the minimizer of an estimate of the asymptotic variance in \citet{Chambaz2014inference} and \citet{Zheng2015drawing}. Riesz regression with $\calW_t=\R^{p_t}$ differs from these estimators in that it has the closed-form solution \eqref{eq:closed-form} and satisfies the balancing condition \eqref{eq:balancing}.

\paragraph{Designs without covariates and with strata.}
In experiments without covariates, we can set $\bmphi(a,x)=(\mathbbm{1}\sqb{a=1},\mathbbm{1}\sqb{a=0})^\top$, and the order $\log T$ in statement (ii) of Theorem~\ref{thm:regret} with $q=0$ is the same as that of the high-probability upper bound in \citet{Neopane2024logarithmicneyman} up to $\log\log T$ factors. Under Assumption~\ref{asm:tuning}, if $\lambda_t=0$ and $\bmb$ consists of the indicator functions of strata, both the treatment-specific basis functions in \eqref{eq:specific-basis} with $\calW=\R^p$ and covariate balancing give the average of $\widetilde{\pi}_t$ over the past units in each stratum that contains a past unit.

\section{Covariates Known before the Experiment}
\label{sec:known}

In some experiments, the units are recruited in advance, and the covariates $\bmX=(X_1,\dots,X_T)$ of all of them are known before the first treatment is assigned. Rerandomization \citep{Morgan2012rerandomization} and the Gram--Schmidt walk design \citep{Harshaw2024balancingcovariates} use such covariates to balance them between the treatment groups. In our design, the treatments are still assigned sequentially, because we estimate the conditional variances from the outcomes. This section shows how we use the covariates of all the units in our design (Section~\ref{sec:known-design}) and bounds the Neyman regret given these covariates (Section~\ref{sec:known-regret}).

\subsection{Basis Functions and Riesz Regression}
\label{sec:known-design}

When the covariates are known in advance, the basis functions are evaluated only at $(a,X_s)$ for $a\in\{1,0\}$ and $s\in[T]$, and we can choose them before the experiment by using all the covariates. For example, we can form strata from the covariates of all the units. Because this choice does not use the outcomes, $A_t$ remains independent of $(Y_t(1),Y_t(0))$ given $\bmX$ and $\calH_{t-1}$. The basis functions are then fixed throughout the experiment.

The objective function of Riesz regression depends on the units only through the covariates and $\widetilde{\pi}_t$. We can therefore replace the averages over the past covariates in \eqref{eq:riesz-regression} with the averages over all the units and estimate the parameter by
\begin{align}
    \widehat{w}_t\in\argmin_{w\in\calW}\Bigg\{&\frac{1}{T}\sum^T_{s=1}\Biggp{\sum_{a\in\{1,0\}}\widetilde{\pi}_t(a\mid X_s)\alpha_w(a,X_s)^2-2\bigp{\alpha_w(1,X_s)-\alpha_w(0,X_s)}}\notag\\
    &+\lambda_t\norm{w}^2\Bigg\}.
    \label{eq:known-regression}
\end{align}
When $\calW=\R^p$, the first-order condition is \eqref{eq:balancing} with the averages over all the units. When $\lambda_t=0$, regressor balancing thus holds over all the units, including those to which we have not yet assigned treatments.

We can also define the model of treatment assignment probabilities in Section~\ref{sec:assignment} at $X_1,\dots,X_T$ before the experiment. With this model, the model of the Riesz representer is correctly specified by the design for all the units after the initial ones.

\subsection{Mean Squared Error and Neyman Regret Given the Covariates}
\label{sec:known-regret}

We consider the expectations given $\bmX$. The estimand is the average of $\tau_0(X_t)$ over the units, $\theta_{\bmX}=\frac{1}{T}\sum^T_{t=1}\tau_0(X_t)$. Let $V_{\bmX}(\pi^*)=\frac{1}{T}\sum^T_{t=1}\p{\sigma_0(1,X_t)+\sigma_0(0,X_t)}^2$ and
\begin{align*}
    R_{\bmX}&=\sum^T_{t=1}\sum_{a\in\{1,0\}}\pi_t(a\mid X_t)\sigma^2_0(a,X_t)\bigp{\alpha_{\pi_t}(a,X_t)-\alpha_{\pi^*}(a,X_t)}^2,\\
    Q_{\bmX}&=\sum^T_{t=1}\E\Bigg[\pi_t(1\mid X_t)\pi_t(0\mid X_t)\\
    &\qquad\times\p{\frac{\widehat{f}_{t-1}(1,X_t)-f_0(1,X_t)}{\pi_t(1\mid X_t)}+\frac{\widehat{f}_{t-1}(0,X_t)-f_0(0,X_t)}{\pi_t(0\mid X_t)}}^2\Biggm|\bmX\Bigg],
\end{align*}
where $\pi_t$ and $\widehat{f}_{t-1}$ are determined by $\bmX$ and $\calH_{t-1}$. As in Theorem~\ref{thm:representer-error}, $R_{\bmX}$ is the Neyman regret in which the covariates of unit $t$ are fixed at $X_t$.

\begin{theorem}[Neyman regret given the covariates]
\label{thm:known}
Suppose that Assumption~\ref{asm:bounded} holds, that the estimators $\widehat{f}_{t-1}$ are uniformly bounded, and that $\pi_t(a\mid X_t)\in[\eta,1-\eta]$ for all $t$ and $a$. Then, we have $\E\sqb{\widehat{\theta}^{\mathrm{A2IPW}}_T\mid\bmX}=\theta_{\bmX}$ and
\begin{align*}
    T\,\E\sqb{\p{\widehat{\theta}^{\mathrm{A2IPW}}_T-\theta_{\bmX}}^2\Bigm|\bmX}=V_{\bmX}(\pi^*)+\frac{\E\sqb{R_{\bmX}\mid\bmX}}{T}+\frac{Q_{\bmX}}{T}.
\end{align*}
Suppose also that our design uses \eqref{eq:known-regression}, that Assumption~\ref{asm:tuning} holds, and that the following conditions hold for constants $C_\phi$, $\kappa>0$, and $C_\pi$:
\begin{enumerate}
    \item[(i)] For all $a$ and $s$, $\norm{\bmphi(a,X_s)}\leq C_\phi$ holds, and $\kappa$ is a lower bound on the smallest eigenvalue of $\frac{1}{T}\sum^T_{s=1}\sum_{a}\bmphi(a,X_s)\bmphi(a,X_s)^\top$.
    \item[(ii)] There is $w^*\in\calW$ such that $\alpha_{\pi^*}(a,X_s)=\bmphi(a,X_s)^\top w^*$ for all $a$ and $s$.
    \item[(iii)] For all $a\in\{1,0\}$, $j,l\in\{1,\dots,p\}$, and $t>T_0$, it holds that
    \begin{align*}
        t\,\E\sqb{\Biggp{\frac{1}{T}\sum^T_{s=1}\phi_j(a,X_s)\phi_l(a,X_s)\bigp{\widetilde{\pi}_t(a\mid X_s)-\pi^*(a\mid X_s)}}^2\Biggm|\bmX}\leq C_\pi.
    \end{align*}
\end{enumerate}
Then, there is a constant $C$ that depends on neither $T$ nor $\bmX$ such that $\E\sqb{R_{\bmX}\mid\bmX}\leq C\p{1+\log T}$.
\end{theorem}

The proof is shown in Appendix~\ref{app:known}. The conditions correspond to those of statement (ii) of Theorem~\ref{thm:regret} for fixed basis functions, but they concern only the units in the experiment. Condition (ii) requires $\alpha_{\pi^*}$ to be linear in the basis functions only at $X_1,\dots,X_T$. For example, if the units have a finite number of distinct covariate values and $\bmb$ in \eqref{eq:specific-basis} consists of their indicator functions, condition (ii) holds with $\calW=\R^p$ for any conditional variances. Condition (iii) corresponds to Assumption~\ref{asm:average} with the averages over all the units. It also depends on the order of the units and can fail if they arrive in the order of their covariate values. Randomizing the order makes such an order unlikely.

Since the covariates are fixed, the MSE does not include the variance of $\tau_0(X)$. The MSE for $\theta_0$ multiplied by $T$ is the sum of $\Var\p{\tau_0(X)}$ and the expectation over $\bmX$ of the right-hand side of the equality in Theorem~\ref{thm:known}.

\section{Experiments}
\label{sec:experiments}

We investigate the finite-sample performance of our design by simulation studies. We consider a setting in which the model for regressor balancing contains the Riesz representer under the Neyman allocation and a setting in which it does not. In each setting, we compare our design with the design without Riesz regression, and covariate balancing with regressor balancing, by the Neyman regret and by the bias and the MSE of the ATE estimators. We consider both homogeneous and heterogeneous treatment effects.

\subsection{Settings}
\label{sec:settings}

The covariate $X$ is uniformly distributed on $[0,1]$. Given $X$, the potential outcome $Y(a)$ is uniformly distributed with mean $f_0(a,X)$ and variance $\sigma^2_0(a,X)$ for $a\in\{1,0\}$. We use the functions $\bmb(x)=(1,\exp(2x),\exp(-2x))^\top$ of the covariate, which do not depend on $t$, for both covariate balancing and regressor balancing. We consider two settings for the conditional variances and the conditional expected outcomes under control.
\begin{itemize}
    \item Setting 1: The conditional variances are $\sigma^2_0(1,x)=\exp(-2x)$ and $\sigma^2_0(0,x)=\exp(2x)$, and the conditional expected outcome under control is $f_0(0,x)=\exp(-2x)$. The Riesz representer $\alpha_{\pi^*}$ is linear in the treatment-specific basis functions in \eqref{eq:specific-basis}, and $f_0(0,\cdot)$ is linear in $\bmb$.
    \item Setting 2: The conditional variances are $\sigma^2_0(1,x)=\exp(-2x^2)$ and $\sigma^2_0(0,x)=\exp(2x^2)$, and the conditional expected outcome under control is $f_0(0,x)=\exp(-2x)-\sin(2\pi x)$. Neither $\alpha_{\pi^*}$ nor $f_0$ is linear in the basis functions.
\end{itemize}
In each setting, we consider the homogeneous treatment effect $\tau_0(x)=1$ and the heterogeneous treatment effect $\tau_0(x)=1-\exp(-2x)$. The ATE is $1$ and $(1+\exp(-2))/2\approx0.568$, respectively. The Neyman allocation $\pi^*(1\mid\cdot)$ is not linear in $\bmb$ in either setting, and the $L^2$ distance between $\pi^*(1\mid\cdot)$ and the linear combinations of $\bmb$ is $0.006$ in Setting 1 and $0.012$ in Setting 2.

We compare the following methods of treatment assignment.
\begin{itemize}
    \item Equal allocation: The probability is $1/2$ for both treatments.
    \item \citet{Kato2020efficientadaptive}: This is the design without Riesz regression in Section~\ref{sec:comparison}, that is, $\pi_t=\widetilde{\pi}_t$ for $t>T_0$. To compare the treatment assignment, we use the same number of initial units and the same estimators of the conditional variances as in our design, instead of those in the original paper.
    \item Riesz regression: This is our design. We use three linear-in-parameter models, which are the model for covariate balancing in \eqref{eq:covariate-basis}, the model for regressor balancing with the treatment-specific basis functions in \eqref{eq:specific-basis} and $\calW=\R^p$, and the model of treatment assignment probabilities $\Pi=\{\pi\colon\pi(1\mid x)=1/(1+\nu\exp(2x)),\ \nu\in[0.4,2.5]\}$.
    \item Oracle: The probability is the Neyman allocation $\pi^*$, which is infeasible in practice.
\end{itemize}
In the design of \citet{Kato2020efficientadaptive} and Riesz regression, we estimate the conditional variances by the histogram estimators in Appendix~\ref{app:histogram} with $\lceil(t-1)^{1/3}\rceil$ intervals of equal length, $\underline{v}=0.1$, and $\overline{v}=10$, where $\widehat{\sigma}^2_{t-1}(a,x)$ is set to $1$ in an interval that contains no units with treatment $a$. The number of initial units is $T_0=50$. In Riesz regression, we set $\eta=0.05$, for which the elements of $\Pi$ take values in $[\eta,1-\eta]$. We use the regularization parameter $\lambda_t=1/(t-1)$, which satisfies Assumption~\ref{asm:tuning}, for covariate balancing and regressor balancing, and $\lambda_t=0$ for $\Pi$.

To compare the basis functions, we compute both the A2IPW estimator and the regression adjustment estimator under all the methods. For both estimators, we estimate the conditional expected outcomes with the basis functions in \eqref{eq:covariate-basis}, which assume a constant treatment effect, and with the treatment-specific basis functions in \eqref{eq:specific-basis}. The A2IPW estimator uses ridge regression, which minimizes the sum of the squared residuals and the squared norm of the parameters, and truncates the estimates to $[-10,10]$. The MSE of the regression adjustment estimator can be infinite, as shown in Appendix~\ref{app:infinite}. For this estimator, we therefore report the averages of the errors and the squared errors multiplied by $\mathbbm{1}\sqb{\calG_T}$ for the event $\calG_T$ in Section~\ref{sec:outside-mean}, and call them the bias and the MSE of this estimator. The event $\calG_T$ occurs in all the replications.

We set $T\in\{1000,2000,5000\}$ and conduct $10{,}000$ replications. In each replication, all the methods use the same covariates, potential outcomes, and random variables for the treatment assignment. We approximate the expectations over $X$ in $R_T$ and $Q_T$ by the midpoint rule with $200$ intervals.

In the tables, $\Pi$ denotes the model of treatment assignment probabilities, and Linear denotes the other two linear-in-parameter models, for which Covariate and Regressor denote covariate balancing with \eqref{eq:covariate-basis} and regressor balancing with \eqref{eq:specific-basis}. Constant effect and Treatment-specific denote the estimation of the conditional expected outcomes with the basis functions in \eqref{eq:covariate-basis} and \eqref{eq:specific-basis}, respectively.

\subsection{Results}
\label{sec:results}

\begin{figure}[t]
    \centering
    \includegraphics[width=\linewidth]{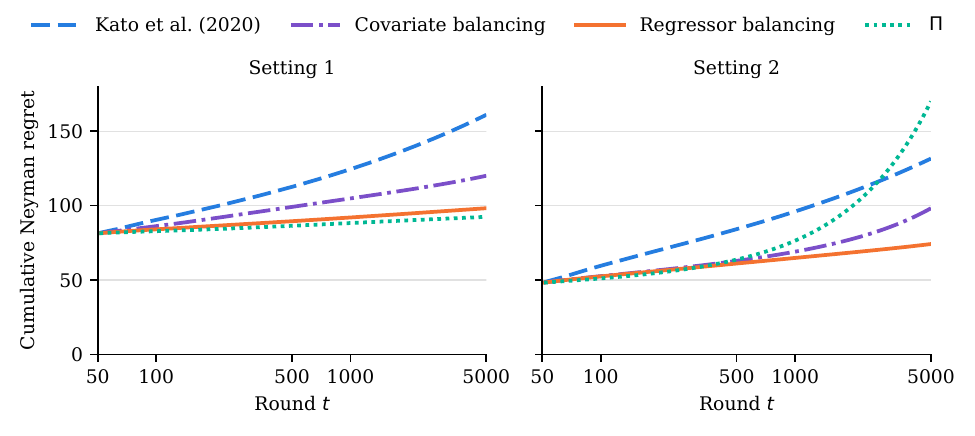}
    \caption{Averages over the replications of the Neyman regret accumulated up to round $t$ under the homogeneous treatment effect. The horizontal axis is on a logarithmic scale. Covariate balancing, regressor balancing, and $\Pi$ are Riesz regression with the three models in Section~\ref{sec:settings}. All the curves include the Neyman regret of the first $50$ units, which is the same for these methods.}
    \label{fig:regret}
\end{figure}

Figure~\ref{fig:regret} and Table~\ref{tab:regret} show the Neyman regret. Tables~\ref{tab:a2ipw} and \ref{tab:ra} show the results for the A2IPW estimator and the regression adjustment estimator at $T=5000$, respectively, and Appendix~\ref{app:additional-experiments} shows the results at $T=1000$ and $T=2000$.

\begin{table}[t!]
    \centering
    \caption{Averages of the Neyman regret $R_T$ over the replications. The first $T_0=50$ units account for $81.3$ in Setting 1 and $48.1$ in Setting 2. The Neyman regret under Oracle is zero by definition. The Monte Carlo standard errors are at most $0.3$.}
    \label{tab:regret}
    \vspace{2mm}
    \resizebox{\linewidth}{!}{
    \begin{tabular}{llllrrrrrr}
    \toprule
    \multirow{2}{*}{Setting} & \multirow{2}{*}{Method} & \multirow{2}{*}{Model} & \multirow{2}{*}{Balancing} & \multicolumn{3}{c}{Homogeneous effect} & \multicolumn{3}{c}{Heterogeneous effect} \\
    \cmidrule(lr){5-7}\cmidrule(lr){8-10}
     & & & & $T=1000$ & $T=2000$ & $T=5000$ & $T=1000$ & $T=2000$ & $T=5000$ \\
    \midrule
    \multirow{5}{*}{1} & Equal allocation & --- & --- & 1626.8 & 3253.7 & 8134.2 & 1626.8 & 3253.7 & 8134.2 \\
     & \citet{Kato2020efficientadaptive} & --- & --- & 124.5 & 138.4 & 161.0 & 124.4 & 138.3 & 160.9 \\
    \cmidrule(l){2-10}
     & \multirow{3}{*}{Riesz regression} & Linear & Covariate & 104.8 & 110.7 & 120.1 & 104.8 & 110.7 & 120.0 \\
     &  & Linear & Regressor & 92.0 & 94.7 & 98.3 & 92.1 & 94.7 & 98.3 \\
     &  & $\Pi$ & --- & 88.3 & 90.1 & 92.4 & 88.3 & 90.2 & 92.5 \\
    \midrule
    \multirow{5}{*}{2} & Equal allocation & --- & --- & 962.6 & 1925.1 & 4812.8 & 962.6 & 1925.1 & 4812.8 \\
     & \citet{Kato2020efficientadaptive} & --- & --- & 96.1 & 109.7 & 131.6 & 95.8 & 109.4 & 131.3 \\
    \cmidrule(l){2-10}
     & \multirow{3}{*}{Riesz regression} & Linear & Covariate & 69.0 & 77.8 & 98.2 & 69.2 & 78.3 & 99.2 \\
     &  & Linear & Regressor & 64.8 & 68.6 & 74.2 & 64.3 & 67.9 & 73.3 \\
     &  & $\Pi$ & --- & 76.4 & 100.4 & 170.1 & 76.4 & 100.3 & 170.1 \\
    \bottomrule
    \end{tabular}
    }
\end{table}

\begin{table}[t]
    \centering
    \caption{Two estimates of the MSE of the A2IPW estimator multiplied by $T$ at $T=5000$. The columns of Theorem~\ref{thm:mse} show $V(\pi^*)+\p{\E\sqb{R_T}+Q_T}/T$, where the expectations are replaced with the averages over the replications, and the columns of Squared errors show the averages of the squared errors multiplied by $T$. Constant effect and Treatment-specific denote the basis functions in the regression. The Monte Carlo standard errors are at most $0.003$ for the columns of Theorem~\ref{thm:mse} and $0.11$ for the columns of Squared errors.}
    \label{tab:a2ipw}
    \vspace{2mm}
    \resizebox{\linewidth}{!}{
    \begin{tabular}{llllrrrrrrrr}
    \toprule
    \multirow{3}{*}{Setting} & \multirow{3}{*}{Method} & \multirow{3}{*}{Model} & \multirow{3}{*}{Balancing} & \multicolumn{4}{c}{Homogeneous effect} & \multicolumn{4}{c}{Heterogeneous effect} \\
    \cmidrule(lr){5-8}\cmidrule(lr){9-12}
     & & & & \multicolumn{2}{c}{Theorem~\ref{thm:mse}} & \multicolumn{2}{c}{Squared errors} & \multicolumn{2}{c}{Theorem~\ref{thm:mse}} & \multicolumn{2}{c}{Squared errors} \\
    \cmidrule(lr){5-6}\cmidrule(lr){7-8}\cmidrule(lr){9-10}\cmidrule(lr){11-12}
     & & &  & \shortstack{Constant\\effect} & \shortstack{Treatment-\\specific} & \shortstack{Constant\\effect} & \shortstack{Treatment-\\specific} & \shortstack{Constant\\effect} & \shortstack{Treatment-\\specific} & \shortstack{Constant\\effect} & \shortstack{Treatment-\\specific} \\
    \midrule
    \multirow{6}{*}{1} & Equal allocation & --- & --- & 7.29 & 7.29 & 7.42 & 7.41 & 7.34 & 7.34 & 7.47 & 7.47 \\
     & \citet{Kato2020efficientadaptive} & --- & --- & 5.71 & 5.69 & 5.84 & 5.80 & 5.89 & 5.74 & 6.03 & 5.87 \\
    \cmidrule(l){2-12}
     & \multirow{3}{*}{Riesz regression} & Linear & Covariate & 5.71 & 5.68 & 5.84 & 5.80 & 5.89 & 5.74 & 6.04 & 5.85 \\
     &  & Linear & Regressor & 5.70 & 5.67 & 5.83 & 5.79 & 5.87 & 5.73 & 6.01 & 5.84 \\
     &  & $\Pi$ & --- & 5.70 & 5.67 & 5.82 & 5.78 & 5.87 & 5.73 & 6.00 & 5.84 \\
    \cmidrule(l){2-12}
     & Oracle & --- & --- & 5.70 & 5.67 & 5.83 & 5.80 & 5.88 & 5.72 & 6.03 & 5.84 \\
    \midrule
    \multirow{6}{*}{2} & Equal allocation & --- & --- & 6.82 & 6.82 & 7.09 & 7.08 & 6.88 & 6.88 & 7.15 & 7.14 \\
     & \citet{Kato2020efficientadaptive} & --- & --- & 6.14 & 6.42 & 6.26 & 6.51 & 6.23 & 6.50 & 6.37 & 6.60 \\
    \cmidrule(l){2-12}
     & \multirow{3}{*}{Riesz regression} & Linear & Covariate & 6.21 & 6.71 & 6.31 & 6.80 & 6.22 & 6.82 & 6.33 & 6.92 \\
     &  & Linear & Regressor & 6.13 & 6.38 & 6.24 & 6.49 & 6.21 & 6.47 & 6.34 & 6.57 \\
     &  & $\Pi$ & --- & 6.13 & 6.32 & 6.19 & 6.38 & 6.25 & 6.40 & 6.32 & 6.47 \\
    \cmidrule(l){2-12}
     & Oracle & --- & --- & 6.15 & 6.50 & 6.27 & 6.62 & 6.22 & 6.59 & 6.36 & 6.71 \\
    \bottomrule
    \end{tabular}
    }
\end{table}

\begin{table}[t]
    \centering
    \caption{Biases and MSEs of the regression adjustment estimator on the event $\calG_T$ at $T=5000$. Constant effect and Treatment-specific denote the basis functions in the regression. The Monte Carlo standard errors are at most $0.0004$ for the bias and $0.26$ for the MSE multiplied by $T$.}
    \label{tab:ra}
    \vspace{2mm}
    \resizebox{\linewidth}{!}{
    \begin{tabular}{llllrrrrrrrr}
    \toprule
    \multirow{3}{*}{Setting} & \multirow{3}{*}{Method} & \multirow{3}{*}{Model} & \multirow{3}{*}{Balancing} & \multicolumn{4}{c}{Homogeneous effect} & \multicolumn{4}{c}{Heterogeneous effect} \\
    \cmidrule(lr){5-8}\cmidrule(lr){9-12}
     & & & & \multicolumn{2}{c}{Bias} & \multicolumn{2}{c}{$T\times$ MSE} & \multicolumn{2}{c}{Bias} & \multicolumn{2}{c}{$T\times$ MSE} \\
    \cmidrule(lr){5-6}\cmidrule(lr){7-8}\cmidrule(lr){9-10}\cmidrule(lr){11-12}
     & & &  & \shortstack{Constant\\effect} & \shortstack{Treatment-\\specific} & \shortstack{Constant\\effect} & \shortstack{Treatment-\\specific} & \shortstack{Constant\\effect} & \shortstack{Treatment-\\specific} & \shortstack{Constant\\effect} & \shortstack{Treatment-\\specific} \\
    \midrule
    \multirow{6}{*}{1} & Equal allocation & --- & --- & 0.001 & 0.001 & 7.39 & 7.39 & 0.001 & 0.001 & 7.45 & 7.45 \\
     & \citet{Kato2020efficientadaptive} & --- & --- & 0.000 & 0.001 & 5.36 & 5.75 & $-0.053$ & 0.001 & 19.74 & 5.82 \\
    \cmidrule(l){2-12}
     & \multirow{3}{*}{Riesz regression} & Linear & Covariate & 0.000 & 0.001 & 5.36 & 5.75 & $-0.053$ & 0.001 & 19.63 & 5.81 \\
     &  & Linear & Regressor & 0.000 & 0.001 & 5.36 & 5.75 & $-0.053$ & 0.001 & 19.63 & 5.81 \\
     &  & $\Pi$ & --- & 0.000 & 0.001 & 5.35 & 5.74 & $-0.053$ & 0.001 & 19.61 & 5.80 \\
    \cmidrule(l){2-12}
     & Oracle & --- & --- & 0.000 & 0.001 & 5.37 & 5.75 & $-0.054$ & 0.001 & 20.03 & 5.82 \\
    \midrule
    \multirow{6}{*}{2} & Equal allocation & --- & --- & 0.000 & 0.000 & 7.05 & 7.06 & 0.000 & 0.000 & 7.12 & 7.12 \\
     & \citet{Kato2020efficientadaptive} & --- & --- & $-0.028$ & 0.004 & 10.27 & 7.10 & $-0.066$ & 0.004 & 28.15 & 7.16 \\
    \cmidrule(l){2-12}
     & \multirow{3}{*}{Riesz regression} & Linear & Covariate & $-0.001$ & 0.040 & 5.78 & 14.77 & $-0.038$ & 0.041 & 13.09 & 15.06 \\
     &  & Linear & Regressor & $-0.032$ & $-0.002$ & 10.94 & 6.48 & $-0.069$ & $-0.001$ & 30.04 & 6.54 \\
     &  & $\Pi$ & --- & $-0.016$ & 0.000 & 7.01 & 6.40 & $-0.051$ & 0.000 & 19.23 & 6.47 \\
    \cmidrule(l){2-12}
     & Oracle & --- & --- & $-0.026$ & 0.011 & 9.17 & 7.18 & $-0.064$ & 0.011 & 26.79 & 7.24 \\
    \bottomrule
    \end{tabular}
    }
\end{table}

\paragraph{Neyman regret.}
The Neyman regret is almost the same under the homogeneous and heterogeneous treatment effects in Table~\ref{tab:regret}, because the Neyman allocation depends only on the conditional variances and the treatment effect affects the Neyman regret only through the estimates of the conditional variances. We therefore discuss the results under the homogeneous treatment effect.

In Setting 1, the Neyman regret of the units after the first $50$ at $T=5000$ is about $80$ under the design of \citet{Kato2020efficientadaptive}, $39$ with covariate balancing, $17$ with regressor balancing, and $11$ with $\Pi$. Covariate balancing has a larger Neyman regret than regressor balancing partly because $\pi^*(1\mid\cdot)$ is not linear in $\bmb$ while $\alpha_{\pi^*}$ is linear in the treatment-specific basis functions. In Figure~\ref{fig:regret}, the curve of regressor balancing is close to a straight line on the logarithmic scale, while the curve of the design without Riesz regression becomes steeper as $t$ increases. These results are consistent with statement (ii) of Theorem~\ref{thm:regret} with $q=0$ and Theorem~\ref{thm:direct}.

In Setting 2, regressor balancing has the smallest Neyman regret among the methods that estimate the Neyman allocation. Since $\alpha_{\pi^*}$ is not linear in the basis functions in this setting, Proposition~\ref{prop:outside} implies that the expected Neyman regret per unit converges to $V(\pi^\dagger)-V(\pi^*)$, which is $0.0007$ with regressor balancing and $0.0058$ with covariate balancing. The set $\Pi$ does not contain $\pi^*$, and the Neyman regret with $\Pi$ exceeds that without Riesz regression at $T=5000$.

\paragraph{A2IPW estimator.}
The A2IPW estimator is unbiased for all the methods by Theorem~\ref{thm:mse}, and the coverage ratios of the $95\%$ confidence intervals in Section~\ref{sec:asymptotic} are between $94.5\%$ and $95.3\%$ for all the settings, methods, and sample sizes. We compare the MSEs by the estimates from Theorem~\ref{thm:mse} in Table~\ref{tab:a2ipw}, whose Monte Carlo standard errors are smaller. In this table, the averages of the squared errors are larger than these estimates by at most $2.7$ times their Monte Carlo standard errors.

Compared with Equal allocation, both the design of \citet{Kato2020efficientadaptive} and regressor balancing reduce the MSE by about $20\%$ to $22\%$ in Setting 1 and by about $5\%$ to $10\%$ in Setting 2. The MSE with regressor balancing is smaller than that without Riesz regression by about $0.2\%$ to $0.5\%$. The difference is small because the Neyman regret is already small relative to $T$ under both methods. The average of $R_T/T$ is about $0.03$ without Riesz regression and at most $0.02$ with regressor balancing, while $V(\pi^*)$ is between $4.96$ and $5.69$.

In Setting 2, the conditional expected outcomes are not linear in the basis functions, and $Q_T$ has a larger effect than the Neyman regret on the ranking of the methods other than Equal allocation. With the treatment-specific basis functions in the regression, $\Pi$ has the smallest MSE although its Neyman regret is larger than that without Riesz regression. Under the homogeneous treatment effect, for example, the average of $R_T/T$ is $0.034$ with $\Pi$ and $0.015$ with regressor balancing, while the estimates of $Q_T/T$ are $1.32$ and $1.41$, respectively. The Neyman allocation minimizes $V(\pi)$ but not $Q_T$, and it minimizes the MSE asymptotically when $Q_T/T$ converges to zero.

\paragraph{Regression adjustment estimator.}
We first compare the cases where Riesz regression and the regression adjustment use the same basis functions in Table~\ref{tab:ra}. When the treatment effect is homogeneous, the absolute value of the bias with covariate balancing is at most $0.001$ in both settings, although $f_0(0,\cdot)$ is not linear in $\bmb$ in Setting 2, which is consistent with Proposition~\ref{prop:heterogeneity}. The MSE is also smaller with covariate balancing than with regressor balancing. With covariate balancing, the regression uses the restriction that the treatment effect is constant, and the MSE multiplied by $T$ in Setting 1 is $5.36$, which is smaller than the efficiency bound without this restriction, $V(\pi^*)\approx5.63$. When the treatment effect is heterogeneous, the restriction does not hold. The bias with covariate balancing is $-0.053$ in Setting 1 and $-0.038$ in Setting 2, while the absolute value of the bias with regressor balancing is less than $0.002$, and regressor balancing has the smaller MSE.

In Setting 1, the bias and the MSE depend mainly on the basis functions in the regression and are almost the same under all the methods other than Equal allocation. In Setting 2, they also depend on the treatment assignment. Under the homogeneous treatment effect, the bias is $-0.032$ when regressor balancing is combined with the regression that assumes a constant treatment effect, and it is $0.040$ when covariate balancing is combined with the regression on the treatment-specific basis functions. Hence, the absolute value of the bias is smaller in this case when Riesz regression and the regression adjustment use the same basis functions.

With the treatment-specific basis functions in the regression, regressor balancing and $\Pi$ have the smallest MSEs in Setting 2. They reduce the MSE by $7\%$ to $10\%$ relative to the design without Riesz regression for all the sample sizes and both treatment effects in Tables~\ref{tab:ra} and \ref{tab:ra-additional}, and most of the reduction comes from the variance. The MSE of the A2IPW estimator depends less on the basis functions than that of the regression adjustment estimator. For the heterogeneous treatment effect in Setting 2, the averages of the squared errors multiplied by $T$ under the methods other than Equal allocation are between $6.32$ and $6.92$ for the A2IPW estimator, while they are between $6.47$ and $30.04$ for the regression adjustment estimator.

\section{Conclusion}
\label{sec:conclusion}

This study proposed an adaptive experimental design for efficient ATE estimation, in which Riesz regression determines the treatment assignment probabilities from the estimated Neyman allocation. We showed that the Neyman regret of any design is the cumulative squared error of the Riesz representer weighted by the conditional variances. Riesz regression balances the basis functions and minimizes the Neyman error under the estimated Neyman allocation, and it averages the errors of this allocation over the past covariates, which can reduce their effect on the treatment assignment. The order of the expected Neyman regret of our design depends on the smoothness of the ratio of the conditional standard deviations, and if the ratio is smoother than the conditional variances, it can be smaller than the order for the design that directly uses the same estimated Neyman allocation. The A2IPW estimator and the regression adjustment estimator attain the efficiency bound under the Neyman allocation asymptotically under the conditions in Section~\ref{sec:theory}. The choice of the balanced functions depends on the heterogeneity of the treatment effect. When the treatment effect is homogeneous, covariate balancing, in which the balanced functions depend only on the covariates, is sufficient for the consistency of the regression adjustment estimator under the conditions in Proposition~\ref{prop:heterogeneity}. When the treatment effect is heterogeneous, covariate balancing leaves an asymptotic bias of this estimator in general. We also applied the design to experiments in which the covariates of all the units are known in advance.

\bibliography{arXiv2.bbl}

\bibliographystyle{tmlr}

\onecolumn

\appendix

\section{Proofs for the Mean Squared Error and the Neyman Regret}
\label{app:regret-proofs}

This appendix shows the proofs of the results on the MSE of the A2IPW estimator and the Neyman regret. For a random variable $Z$, let $\norm{Z}_{L^2}=\p{\E\sqb{Z^2}}^{1/2}$, and by the $L^2$ norm of $Z$ on an event $\mathcal{E}$, we mean $\norm{Z\mathbbm{1}\sqb{\mathcal{E}}}_{L^2}$. For $a\in\{1,0\}$, let $\varepsilon_t(a)=Y_t(a)-f_0(a,X_t)$ and $\varepsilon_t=\varepsilon_t(A_t)$.

\subsection{Proof of Theorem~\ref{thm:mse}}
\label{app:mse}

The A2IPW estimator is the average of $\widehat{\psi}_t$ in Section~\ref{sec:asymptotic} over $t\in[T]$. Let $\delta_t(a,x)=\widehat{f}_{t-1}(a,x)-f_0(a,x)$. We decompose $\widehat{\psi}_t-\theta_0$ as
\begin{align*}
    \widehat{\psi}_t-\theta_0&=\bigp{\tau_0(X_t)-\theta_0}+\alpha_{\pi_t}(A_t,X_t)\varepsilon_t+D_t,\\
    D_t&=\delta_t(1,X_t)-\delta_t(0,X_t)-\alpha_{\pi_t}(A_t,X_t)\delta_t(A_t,X_t).
\end{align*}
The first term has mean zero given $\calH_{t-1}$. The second term has mean zero given $\calH_{t-1}$, $X_t$, and $A_t$, because $A_t$ is independent of the potential outcomes given $X_t$ and $\calH_{t-1}$, and the third term has mean zero given $\calH_{t-1}$ and $X_t$ by \eqref{eq:riesz-identity}. Hence, $\widehat{\psi}_t-\theta_0$ is a martingale difference sequence, and the estimator is unbiased. The three terms are uncorrelated given $\calH_{t-1}$. The conditional second moments of the first two terms sum to $V(\pi_t)$. For the third term, we have
\begin{align*}
    D_t=\bigp{\mathbbm{1}\sqb{A_t=0}\pi_t(1\mid X_t)-\mathbbm{1}\sqb{A_t=1}\pi_t(0\mid X_t)}\p{\frac{\delta_t(1,X_t)}{\pi_t(1\mid X_t)}+\frac{\delta_t(0,X_t)}{\pi_t(0\mid X_t)}},
\end{align*}
and the conditional second moment of the first factor given $\calH_{t-1}$ and $X_t$ is $\pi_t(1\mid X_t)\pi_t(0\mid X_t)$. Therefore, the sum of $\E\sqb{D_t^2}$ over $t$ is $Q_T$. Since martingale differences are uncorrelated, we obtain
\begin{align*}
    T^2\,\E\sqb{\p{\widehat{\theta}^{\mathrm{A2IPW}}_T-\theta_0}^2}=\sum^T_{t=1}\E\sqb{V(\pi_t)}+Q_T=TV(\pi^*)+\E\sqb{R_T}+Q_T,
\end{align*}
and dividing both sides by $T$ gives \eqref{eq:mse}. \qed

\subsection{Proof of Theorem~\ref{thm:representer-error}}
\label{app:representer-error}

Fix $x\in\calX$ and let $s(x)=\sigma_0(1,x)+\sigma_0(0,x)$. By the definition of $\pi^*$, we have $\sigma_0(a,x)=s(x)\pi^*(a\mid x)$ and hence $\sigma_0(a,x)\abs{\alpha_{\pi^*}(a,x)}=s(x)$ for $a\in\{1,0\}$. Since $\alpha_\pi(a,x)$ and $\alpha_{\pi^*}(a,x)$ have the same sign, it follows that
\begin{align}
    \sum_{a\in\{1,0\}}\pi(a\mid x)\sigma^2_0(a,x)\bigp{\alpha_\pi(a,x)-\alpha_{\pi^*}(a,x)}^2
    &=\sum_{a\in\{1,0\}}\pi(a\mid x)\p{\frac{\sigma_0(a,x)}{\pi(a\mid x)}-s(x)}^2\notag\\
    &=\sum_{a\in\{1,0\}}\frac{\sigma^2_0(a,x)}{\pi(a\mid x)}-2s(x)\sum_{a\in\{1,0\}}\sigma_0(a,x)+s(x)^2\notag\\
    &=\sum_{a\in\{1,0\}}\frac{\sigma^2_0(a,x)}{\pi(a\mid x)}-s(x)^2.
    \label{eq:pointwise-error}
\end{align}
The left-hand side is zero for $\pi=\pi^*$, which gives $\sum_a\sigma^2_0(a,x)/\pi^*(a\mid x)=s(x)^2$. Taking the expectation over $X$ gives \eqref{eq:representer-error}. Since $X_t$ is independent of $\calH_{t-1}$, the expectation of the left-hand side of \eqref{eq:pointwise-error} at $x=X_t$ and $\pi=\pi_t$ given $\calH_{t-1}$ is equal to $V(\pi_t)-V(\pi^*)$. The second statement then follows from Theorem~\ref{thm:mse}. \qed

\subsection{Proofs of Theorem~\ref{thm:regret} and Proposition~\ref{prop:covariate}}
\label{app:regret}

We first show \eqref{eq:gap} and two lemmas, and then prove Theorem~\ref{thm:regret} and Proposition~\ref{prop:covariate}. For a fixed $x$, let $q=\pi(1\mid x)$, $q^*=\pi^*(1\mid x)$, $s_1=\sigma_0(1,x)$, and $s_0=\sigma_0(0,x)$. Since $s_1^2/q^*+s_0^2/(1-q^*)=(s_1+s_0)^2$, we have
\begin{align*}
    \frac{s_1^2}{q}+\frac{s_0^2}{1-q}-(s_1+s_0)^2
    =\frac{\p{s_1(1-q)-s_0q}^2}{q(1-q)}
    =\frac{(s_1+s_0)^2(q-q^*)^2}{q(1-q)},
\end{align*}
and taking the expectation over $X$ gives \eqref{eq:gap}. By Assumption~\ref{asm:bounded}, it follows that
\begin{align}
    16\,\underline{v}\norm{\pi-\pi^*}_2^2\leq V(\pi)-V(\pi^*)\leq\frac{4\overline{v}}{\eta(1-\eta)}\norm{\pi-\pi^*}_2^2,
    \label{eq:gap-bounds}
\end{align}
where the second inequality holds if $\pi(a\mid x)\in[\eta,1-\eta]$. For matrices $M$ and $M'$, we write $M\succeq M'$ if $M-M'$ is positive semidefinite. Let $\Sigma_t=\E\sqb{\sum_{a\in\{1,0\}}\bmphi_t(a,X)\bmphi_t(a,X)^\top}$. The first lemma bounds the sample second moments of the basis functions from below.

\begin{lemma}
\label{lem:gram}
Suppose that Assumption~\ref{asm:basis} holds and that $\pi_s(a\mid x)\in[\eta,1-\eta]$ for all $s$, $a$, and $x$. Then, there is a constant $c>0$ such that, for every $t>T_0$ and $n\geq1$, each of
\begin{align*}
    \frac{1}{n}\sum^n_{s=1}\sum_{a\in\{1,0\}}\bmphi_t(a,X_s)\bmphi_t(a,X_s)^\top\succeq\frac{1}{2}\Sigma_t\qquad\text{and}\qquad
    \frac{1}{n}\sum^n_{s=1}\bmphi_t(A_s,X_s)\bmphi_t(A_s,X_s)^\top\succeq\frac{\eta}{2}\Sigma_t
\end{align*}
holds with probability at least $1-p_t\exp\bigp{-cn/\zeta_t^2}$. On these events, the smallest eigenvalues of the matrices on the left-hand sides are at least $\kappa/2$ and $\eta\kappa/2$, respectively.
\end{lemma}

\begin{proof}
We show the second statement. Let $Z_s=\Sigma_t^{-1/2}\bmphi_t(A_s,X_s)\bmphi_t(A_s,X_s)^\top\Sigma_t^{-1/2}$, which is positive semidefinite and whose eigenvalues are at most $\zeta_t^2/\kappa$. Let $\overline{\zeta}=\zeta_t^2/\kappa$. Since $\pi_s(a\mid x)\geq\eta$, we have $\E\sqb{Z_s\mid\calH_{s-1}}\succeq\eta I$. The convexity of the exponential function gives $\exp\p{-z/\overline{\zeta}}\leq1-(1-e^{-1})z/\overline{\zeta}$ for $z\in[0,\overline{\zeta}]$, and hence
\begin{align*}
    \bigp{1-(1-e^{-1})\eta/\overline{\zeta}}I\succeq\E\sqb{\exp\p{-Z_s/\overline{\zeta}}\mid\calH_{s-1}}.
\end{align*}
By the Golden--Thompson inequality, the expected trace of $\exp\bigp{-\sum^n_{s=1}Z_s/\overline{\zeta}}$ is at most the expected trace of the product of $\exp\bigp{-\sum^{n-1}_{s=1}Z_s/\overline{\zeta}}$ and $\E\sqb{\exp\p{-Z_n/\overline{\zeta}}\mid\calH_{n-1}}$. Repeating this argument bounds it by $p_t\exp\bigp{-(1-e^{-1})\eta n/\overline{\zeta}}$. If the smallest eigenvalue of $\sum^n_{s=1}Z_s$ is smaller than $\eta n/2$, the trace is larger than $\exp\bigp{-\eta n/(2\overline{\zeta})}$. By Markov's inequality, the probability of this event is at most $p_t\exp\bigp{-(1/2-e^{-1})\eta n/\overline{\zeta}}$, which proves the second statement. The first statement follows in the same way from the matrices $\Sigma_t^{-1/2}\sum_a\bmphi_t(a,X_s)\bmphi_t(a,X_s)^\top\Sigma_t^{-1/2}$, whose expectation is $I$ and whose eigenvalues are at most $2\zeta_t^2/\kappa$. The last statement holds because the smallest eigenvalue of $\Sigma_t$ is at least $\kappa$.
\end{proof}

\paragraph{Error of the treatment assignment probability.}
For $n=t-1$ and functions $f$ and $g$ on $\{1,0\}\times\calX$, let
\begin{align*}
    \norm{f}_n^2=\frac{1}{n}\sum^n_{s=1}\sum_{a\in\{1,0\}}f(a,X_s)^2,\qquad
    \norm{f}_P^2=\sum_{a\in\{1,0\}}\norm{f(a,\cdot)}_2^2.
\end{align*}
The second lemma bounds the error of $\pi_t$, from which Theorem~\ref{thm:regret} follows.

\begin{lemma}
\label{lem:rate}
Suppose that Assumptions~\ref{asm:bounded}--\ref{asm:tuning} hold. Then, there are constants $C,c>0$ such that, for every $t>T_0$, we have
\begin{align*}
    \E\sqb{\norm{\pi_t-\pi^*}_2^2}\leq C\p{\E\sqb{\norm{\widehat{h}_t}_n^2}+\inf_{w\in\calW_t}\norm{\alpha_w-\alpha_{\pi^*}}_P^2+\lambda_t^2+p_t\exp\p{-ct/\zeta_t^2}}.
\end{align*}
\end{lemma}

\begin{proof}
Fix $t>T_0$ and $w\in\calW_t$, and let $n=t-1$, $u=\widehat{w}_t-w$, $g_u(a,x)=\bmphi_t(a,x)^\top u$, and $e_w=\alpha_{\pi^*}-\alpha_w$. Let $\mathcal{E}_t$ be the event that the first inequality in Lemma~\ref{lem:gram} holds. Since $\widetilde{\pi}_t(a\mid x)\geq\eta$ by Assumption~\ref{asm:tuning}, the objective in \eqref{eq:riesz-regression} diverges on $\mathcal{E}_t$ as the norm of the parameter goes to infinity, and it has a minimizer in the closed set $\calW_t$. We consider the event $\mathcal{E}_t$.

By \eqref{eq:riesz-identity} with $\pi=\widetilde{\pi}_t$, the objective at $v\in\calW_t$ is equal to
\begin{align*}
    \frac{1}{n}\sum^n_{s=1}\sum_{a\in\{1,0\}}\widetilde{\pi}_t(a\mid X_s)\Bigp{\alpha_v(a,X_s)^2-2\alpha_{\widetilde{\pi}_t}(a,X_s)\alpha_v(a,X_s)}+\lambda_t\norm{v}^2.
\end{align*}
Its value at $\widehat{w}_t$ is not larger than that at $w\in\calW_t$, which implies
\begin{align}
    &\frac{1}{n}\sum^n_{s=1}\sum_{a\in\{1,0\}}\widetilde{\pi}_t(a\mid X_s)g_u(a,X_s)^2+\lambda_t\norm{u}^2\notag\\
    &\qquad\leq\frac{2}{n}\sum^n_{s=1}\sum_{a\in\{1,0\}}\widetilde{\pi}_t(a\mid X_s)\bigp{\alpha_{\widetilde{\pi}_t}(a,X_s)-\alpha_w(a,X_s)}g_u(a,X_s)-2\lambda_tw^\top u.
    \label{eq:basic-inequality}
\end{align}
By \eqref{eq:representer}, we have $\widetilde{\pi}_t(a\mid x)\alpha_{\widetilde{\pi}_t}(a,x)=\pi^*(a\mid x)\alpha_{\pi^*}(a,x)$ for $a\in\{1,0\}$, and therefore $\widetilde{\pi}_t\p{\alpha_{\widetilde{\pi}_t}-\alpha_w}=-h_t+\widetilde{\pi}_te_w$. Since $g_u$ is linear in the basis functions, the average of $h_tg_u$ is equal to that of $\widehat{h}_tg_u$. The Cauchy--Schwarz inequality bounds the right-hand side of \eqref{eq:basic-inequality} by
\begin{align*}
    2\p{\norm{\widehat{h}_t}_n+\norm{e_w}_n}\norm{g_u}_n+2\lambda_t\norm{w}\norm{u}.
\end{align*}
On $\mathcal{E}_t$, the smallest eigenvalue of the sample second moment is at least $\kappa/2$, and we have $\norm{u}\leq\sqrt{2/\kappa}\,\norm{g_u}_n$. Since the left-hand side of \eqref{eq:basic-inequality} is at least $\eta\norm{g_u}_n^2$, we obtain
\begin{align}
    \norm{g_u}_n\leq\frac{2}{\eta}\p{\norm{\widehat{h}_t}_n+\norm{e_w}_n+\sqrt{2/\kappa}\,\lambda_t\norm{w}}.
    \label{eq:fitted-error}
\end{align}

We next bound the error of the treatment assignment probability. The right-hand side of \eqref{eq:assignment} is a function of the sum and the difference of $\widehat{\alpha}_t(1,x)$ and $\widehat{\alpha}_t(0,x)$. For real numbers $m$ and $m'$, consider the function $\p{m,m'}\mapsto\sqb{1/2-m/\p{2\max\cb{m',4}}}_{[\eta,1-\eta]}$. It is continuous and piecewise continuously differentiable. Where the truncation has no effect, we have $\abs{m}\leq\max\cb{m',4}$, and the partial derivatives are at most $1/8$ in absolute value. Where the truncation has an effect, the function is constant. Hence, the function is Lipschitz continuous. Because $\pi^*$ takes values in $[\eta,1-\eta]$, the function gives $\pi^*(1\mid x)$ for $\alpha_{\pi^*}$ by \eqref{eq:inversion}, and we have
\begin{align}
    \abs{\pi_t(1\mid x)-\pi^*(1\mid x)}\leq\sum_{a\in\{1,0\}}\abs{\widehat{\alpha}_t(a,x)-\alpha_{\pi^*}(a,x)}
    \label{eq:lipschitz}
\end{align}
for all $x\in\calX$. Since $\widehat{\alpha}_t-\alpha_{\pi^*}=g_u-e_w$ and $\norm{g_u}_P^2=u^\top\Sigma_tu\leq2\norm{g_u}_n^2$ on $\mathcal{E}_t$, it follows that
\begin{align*}
    \norm{\pi_t-\pi^*}_2^2\leq2\norm{\widehat{\alpha}_t-\alpha_{\pi^*}}_P^2\leq4\norm{g_u}_P^2+4\norm{e_w}_P^2\leq8\norm{g_u}_n^2+4\norm{e_w}_P^2.
\end{align*}

Finally, we take the expectation. Since $w$ is not random, we have $\E\sqb{\norm{e_w}_n^2}=\norm{e_w}_P^2$. We also have $\kappa\norm{w}^2\leq\norm{\alpha_w}_P^2\leq2\norm{\alpha_{\pi^*}}_P^2+2\norm{e_w}_P^2$, where $\alpha_{\pi^*}$ is bounded, and $\lambda_t$ is bounded by Assumption~\ref{asm:tuning}. Hence, \eqref{eq:fitted-error} implies
\begin{align*}
    \E\sqb{\norm{\pi_t-\pi^*}_2^2\mathbbm{1}\sqb{\mathcal{E}_t}}\leq C\p{\E\sqb{\norm{\widehat{h}_t}_n^2}+\norm{e_w}_P^2+\lambda_t^2}.
\end{align*}
On the complement of $\mathcal{E}_t$, $\norm{\pi_t-\pi^*}_2$ is at most one, and the probability of the complement is at most $p_t\exp\bigp{-c(t-1)/\zeta_t^2}$ by Lemma~\ref{lem:gram}. The constants do not depend on $w$, and taking the infimum over $w\in\calW_t$ gives the result.
\end{proof}

\paragraph{Proof of Theorem~\ref{thm:regret}.}
By Assumption~\ref{asm:average}, the first term in the bound of Lemma~\ref{lem:rate} is at most $Cp_t/t$, and Assumption~\ref{asm:tuning} gives $\lambda_t^2\leq C/t$. Under the conditions of statement (i), both $p_t/t$ and $p_t^{-2r/d}$ are at most $Ct^{-2r/(2r+d)}$, and $t/\zeta_t^2\geq ct^{2r/(2r+d)}$ implies $p_t\exp\p{-ct/\zeta_t^2}\leq C/t$. Hence, we have $\E\sqb{\norm{\pi_t-\pi^*}_2^2}\leq Ct^{-2r/(2r+d)}$ for $t>T_0$. The second inequality in \eqref{eq:gap-bounds} and the sum over $t$, in which the first $T_0$ units add at most a constant, give statement (i). Under the conditions of statement (ii), $t/\zeta_t^2\geq ct/(1+\log t)^{2q}$ also implies $p_t\exp\p{-ct/\zeta_t^2}\leq C/t$, and we have $\E\sqb{\norm{\pi_t-\pi^*}_2^2}\leq C(1+\log t)^q/t$. The sum over $t$ is at most $C(1+\log T)^{q+1}$, which gives statement (ii). \qed

\paragraph{Proof of Proposition~\ref{prop:covariate}.}
Let $\widehat{w}_t=(2,\widehat{w}_{t,b}^\top)^\top$ and $\widehat{c}_t=-\widehat{w}_{t,b}/4$. For $c\in\R^{k_t}$, let $u=\widehat{c}_t-c$ and $e_c(x)=\pi^*(1\mid x)-1/2-\bmb_t(x)^\top c$. Since $\sum_a\widetilde{\pi}_t(a\mid x)\widehat{\alpha}_t(a,x)=4\bigp{\widetilde{\pi}_t(1\mid x)-1/2-\bmb_t(x)^\top\widehat{c}_t}$, the first-order condition \eqref{eq:covariate-balancing} is
\begin{align*}
    \frac{1}{n}\sum^n_{s=1}\bmb_t(X_s)\Bigp{\widetilde{\pi}_t(1\mid X_s)-\frac{1}{2}-\bmb_t(X_s)^\top\widehat{c}_t}=\lambda_t\widehat{c}_t.
\end{align*}
Taking the inner product with $u$ gives
\begin{align*}
    \frac{1}{n}\sum^n_{s=1}\bigp{\bmb_t(X_s)^\top u}^2+\lambda_t\norm{u}^2=\frac{1}{n}\sum^n_{s=1}\bigp{\widetilde{\pi}_t(1\mid X_s)-\pi^*(1\mid X_s)+e_c(X_s)}\bmb_t(X_s)^\top u-\lambda_tc^\top u.
\end{align*}
With $\alpha_{1/2}$ in place of $\alpha_{\pi^*}$, we have $h_t(a,x)=2\bigp{\widetilde{\pi}_t(1\mid x)-\pi^*(1\mid x)}$ for both $a\in\{1,0\}$. The product of a function of the covariates alone and the first element $\mathbbm{1}\sqb{a=1}-\mathbbm{1}\sqb{a=0}$ of $\bmphi_t$ sums to zero over $a$. Hence, $\widehat{h}_t(a,X_s)/2$ is the fitted value of the least squares regression of $\widetilde{\pi}_t(1\mid X_s)-\pi^*(1\mid X_s)$ on $\bmb_t(X_s)$ over the past units, and Assumption~\ref{asm:average} bounds the average of its square.

For the basis functions in \eqref{eq:covariate-basis}, the matrix $\Sigma_t$ is block diagonal with the blocks $2$ and $2\,\E\sqb{\bmb_t(X)\bmb_t(X)^\top}$, and Lemma~\ref{lem:gram} applies to the second block. On the event that the first inequality in Lemma~\ref{lem:gram} holds, the argument in the proof of Lemma~\ref{lem:rate} gives the same bound on the error of $\bmb_t^\top\widehat{c}_t$, in which the approximation error is $\norm{e_c}_2^2$. On the complement of the event, $\norm{\pi_t-\pi^*}_2$ is at most one. The treatment assignment probability $\pi_t(1\mid x)$ is the truncation of $1/2+\bmb_t(x)^\top\widehat{c}_t$ to $[\eta,1-\eta]$, and the truncation does not increase the distance from $\pi^*(1\mid x)$. Therefore, $\E\sqb{\norm{\pi_t-\pi^*}_2^2}$ has the bound in Lemma~\ref{lem:rate} with the infimum replaced by $\min_{c}\norm{e_c}_2^2$. The remaining part is the same as in the proof of Theorem~\ref{thm:regret}. \qed

\subsection{Proof of Proposition~\ref{prop:lower}}
\label{app:lower}

The proof uses the construction in \citet{LiSimchiLevi2026average} and Assouad's lemma \citep{Tsybakov2008introductionnonparametric}. We modify the construction for bounded outcomes and use the same distributions for all rounds to bound the sum over $t$. Fix $T\geq1$, let $m=\lceil T^{1/(2r+d)}\rceil$, and divide $[0,1]^d$ into cubes $U_1,\dots,U_J$ with side length $1/m$, where $J=m^d$ and $x_j$ is the center of $U_j$. Let $\varphi$ be a nonnegative and infinitely differentiable function on $\R^d$ that is not identically zero and is zero outside $(-1/2,1/2)^d$, and let $\varphi_j(x)=c_0m^{-r}\varphi\bigp{m(x-x_j)}$ for a constant $c_0>0$. Take $v_c\in\bigp{\underline{v}+\delta,\min\cb{\overline{v}-\delta,C_Y^2}}$. For $\omega=(\omega_1,\dots,\omega_J)\in\{0,1\}^J$, consider the distribution $P_\omega$ under which $X$ is uniformly distributed on $[0,1]^d$, the conditional expected outcomes are zero, the conditional variances are
\begin{align*}
    \sigma^2_0(1,x)=v_c\Biggp{1+\sum^J_{j=1}\omega_j\varphi_j(x)},\qquad \sigma^2_0(0,x)=v_c,
\end{align*}
and $Y(a)$ takes the values $C_Y$ and $-C_Y$ with probability $\sigma^2_0(a,X)/(2C_Y^2)$ each and the value $0$ otherwise. The derivatives of $\varphi_j$ of order $l$ are at most $Cc_0m^{l-r}$ in absolute value, and those of order $\lceil r\rceil-1$ are H\"older continuous with exponent $r-\lceil r\rceil+1$ and a constant of at most $Cc_0$. Since $r\geq1$ and $K>1$, all the distributions $P_\omega$ belong to the set in the proposition if $c_0$ is sufficiently small.

Let $\pi^*_\omega$ be the Neyman allocation under $P_\omega$. On $U_j$, it depends on $\omega$ only through $\omega_j$. If $\omega$ and $\omega'$ differ only in the $j$-th element, we have
\begin{align*}
    \int_{U_j}\bigp{\pi^*_\omega(1\mid x)-\pi^*_{\omega'}(1\mid x)}^2dx\geq cc_0^2m^{-2r-d}.
\end{align*}
The treatment assignment probability is determined by the history in the same way under both distributions. The Kullback--Leibler divergence between the distributions of $\calH_{t-1}$ for $t\leq T$ therefore comes only from the outcomes of the treated units with $X_s\in U_j$. Since the probabilities of the three values of the outcome are bounded away from zero, the divergence for such a unit is at most $C\varphi_j(X_s)^2\leq Cc_0^2m^{-2r}$. The probability of $X_s\in U_j$ is $m^{-d}$, and the divergence for $\calH_{t-1}$ is at most $CTc_0^2m^{-2r-d}\leq Cc_0^2$. The total variation distance is at most $1/2$ if $c_0$ is sufficiently small.

For any two values $q$ and $q'$, every real number $z$ satisfies $(z-q)^2+(z-q')^2\geq(q-q')^2/2$. The integral of the minimum of the densities of $\calH_{t-1}$ under the two distributions is one minus the total variation distance, which is at least $1/2$. Hence, for each $j$ and $t\leq T$, the sum of the expectations of $\int_{U_j}\p{\pi_t(1\mid x)-\pi^*_\omega(1\mid x)}^2dx$ under $P_\omega$ and of the same integral with $\omega'$ in place of $\omega$ under $P_{\omega'}$ is at least $cc_0^2m^{-2r-d}$. Averaging over $\omega\in\{0,1\}^J$ and summing over $j$, we find that the average over $\omega$ of the expectation of $\norm{\pi_t-\pi^*_\omega}_2^2$ under $P_\omega$ is at least $cc_0^2Jm^{-2r-d}=cc_0^2m^{-2r}$. The first inequality in \eqref{eq:gap-bounds} and the sum over $t\leq T$ show that the average of $\E\sqb{R_T}$ over these distributions is at least $cc_0^2Tm^{-2r}\geq cT^{d/(2r+d)}$, and the supremum is not smaller than the average. \qed

\subsection{Proofs of Theorem~\ref{thm:direct} and Corollary~\ref{cor:mse}}
\label{app:direct}

We first show Theorem~\ref{thm:direct}. The truncation of the estimates of the conditional variances implies $\widetilde{\pi}_t(a\mid x)\geq\sqrt{\underline{v}}/\p{\sqrt{\underline{v}}+\sqrt{\overline{v}}}$. Hence, \eqref{eq:gap-bounds} holds for $\pi=\widetilde{\pi}_t$ with $\eta$ replaced by this lower bound. Under the condition in statement (i), the second inequality in \eqref{eq:gap-bounds} and the sum over $t$ give
\begin{align*}
    \E\sqb{R_T}\leq C\Biggp{1+\sum^T_{t=1}t^{-\rho}}\leq CT^{1-\rho},
\end{align*}
where the first $T_0$ units add at most a constant. Under the condition in statement (ii), the first inequality in \eqref{eq:gap-bounds} gives
\begin{align*}
    \E\sqb{R_T}\geq c\sum^T_{t=t_0}t^{-\rho}\geq c\p{T-t_0+1}T^{-\rho}\geq\frac{c}{2}T^{1-\rho}
\end{align*}
for every $T\geq2t_0$, because $V(\pi_t)-V(\pi^*)$ is nonnegative for every $t$. \qed

We next show Corollary~\ref{cor:mse}. Let $R_T$ and $Q_T$ be those under our design, and let $\widetilde{R}_T$ and $\widetilde{Q}_T$ be those under the design without Riesz regression. Theorem~\ref{thm:mse} gives
\begin{align*}
    T^2\p{\E\sqb{\p{\widetilde{\theta}^{\mathrm{A2IPW}}_T-\theta_0}^2}-\E\sqb{\p{\widehat{\theta}^{\mathrm{A2IPW}}_T-\theta_0}^2}}
    =\E\bigsqb{\widetilde{R}_T}-\E\sqb{R_T}+\widetilde{Q}_T-Q_T.
\end{align*}
By Theorem~\ref{thm:direct}, the first term on the right-hand side is at least $cT^{1-\rho}$ for every $T\geq2t_0$. By Theorem~\ref{thm:regret}, the second term is $o\bigp{T^{1-\rho}}$, where we use the equivalence between $d/(2r+d)<1-\rho$ and $2r/(2r+d)>\rho$ under the conditions of statement (i). Since $\widetilde{Q}_T\geq0$ and $Q_T=o\bigp{T^{1-\rho}}$, there is a constant $T_1$ such that the right-hand side is at least $cT^{1-\rho}/2$ for every $T\geq T_1$. \qed

The following lemma gives an example in which the condition on $Q_T$ holds.

\begin{lemma}
\label{lem:ridge}
Suppose that Assumption~\ref{asm:bounded} holds, that Assumption~\ref{asm:basis} holds for fixed basis functions $\bmphi$, that $\pi_t(a\mid x)\in[\eta,1-\eta]$ for all $t$, $a$, and $x$, and that $f_0(a,x)=\bmphi(a,x)^\top\beta_0$. Let $\widehat{f}_{t-1}(a,x)$ be the truncation of $\bmphi(a,x)^\top\widetilde{\beta}_{t-1}$ to a bounded interval that contains $[-C_Y,C_Y]$, where $\widetilde{\beta}_{t-1}$ minimizes $\sum_{s\leq t-1}\p{Y_s-\bmphi(A_s,X_s)^\top\beta}^2+\norm{\beta}^2$. Then, $Q_T\leq C(1+\log T)$ holds for every $T\geq1$.
\end{lemma}

\begin{proof}
Let $n=t-1\geq1$ and $H=\sum_{s\leq n}\bmphi(A_s,X_s)\bmphi(A_s,X_s)^\top$. The definition of $\widetilde{\beta}_n$ gives
\begin{align*}
    \widetilde{\beta}_n-\beta_0=\p{H+I}^{-1}\Biggp{\sum_{s\leq n}\bmphi(A_s,X_s)\varepsilon_s-\beta_0}.
\end{align*}
The sum on the right-hand side is a sum of bounded martingale differences, and the expectation of its squared norm is at most $Cn$. By Lemma~\ref{lem:gram}, the smallest eigenvalue of $H$ is at least $\eta\kappa n/2$ with probability at least $1-C\exp(-cn)$. On this event, the squared norm of $\widetilde{\beta}_n-\beta_0$ has expectation at most $C/n$, and the truncation does not increase the distance from $f_0(a,x)$. On the complement, the error of $\widehat{f}_{t-1}$ is bounded. Hence, $\E\sqb{\norm{\widehat{f}_{t-1}(a,\cdot)-f_0(a,\cdot)}_2^2}\leq C/t$ holds for $a\in\{1,0\}$, and the sum over $t$ gives the result.
\end{proof}

\subsection{Proof of Proposition~\ref{prop:outside}}
\label{app:outside}

We first show $\E\sqb{\norm{\pi_t-\pi^\dagger}_2^2}\leq C/t$. Let
\begin{align*}
    G=\E\sqb{\sum_{a\in\{1,0\}}\pi^*(a\mid X)\bmphi(a,X)\bmphi(a,X)^\top},\qquad
    g=\E\sqb{\bmphi(1,X)-\bmphi(0,X)}.
\end{align*}
By \eqref{eq:riesz-identity}, the objective function in the definition of $w^\dagger$ is equal to $w^\top Gw-2g^\top w$ up to a constant. Since $\pi^*(a\mid x)\geq\eta$, the smallest eigenvalue of $G$ is at least $\eta\kappa$, and $w^\dagger$ is unique. Because $\calW$ is convex, the first-order condition for the minimization over $\calW$ is
\begin{align}
    \p{w-w^\dagger}^\top\p{g-Gw^\dagger}\leq0\qquad\text{for all }w\in\calW.
    \label{eq:variational}
\end{align}
Fix $t>T_0$, let $n=t-1$ and $u=\widehat{w}_t-w^\dagger$, and define
\begin{align*}
    \widehat{G}=\frac{1}{n}\sum^n_{s=1}\sum_{a\in\{1,0\}}\widetilde{\pi}_t(a\mid X_s)\bmphi(a,X_s)\bmphi(a,X_s)^\top,\qquad
    \widehat{g}=\frac{1}{n}\sum^n_{s=1}\bigp{\bmphi(1,X_s)-\bmphi(0,X_s)}.
\end{align*}
The objective in \eqref{eq:riesz-regression} is equal to $w^\top\widehat{G}w-2\widehat{g}^\top w+\lambda_t\norm{w}^2$. Consider the event in the first statement of Lemma~\ref{lem:gram}, on which the smallest eigenvalue of $\widehat{G}$ is at least $\eta\kappa/2$. On this event, the objective has a minimizer in the closed set $\calW$, and its value at $\widehat{w}_t$ is not larger than that at $w^\dagger$. By \eqref{eq:variational} with $w=\widehat{w}_t$, it follows that
\begin{align*}
    u^\top\p{\widehat{G}+\lambda_tI}u\leq2u^\top\p{z_t-\lambda_tw^\dagger},\qquad
    z_t=\p{\widehat{g}-\widehat{G}w^\dagger}-\p{g-Gw^\dagger}.
\end{align*}
For $\xi(x)=\bmphi(1,x)-\bmphi(0,x)-\sum_a\pi^*(a\mid x)\bmphi(a,x)\bmphi(a,x)^\top w^\dagger$ and $h_t$ defined with $\alpha_{w^\dagger}$ in place of $\alpha_{\pi^*}$, we have
\begin{align*}
    z_t=\frac{1}{n}\sum^n_{s=1}\bigp{\xi(X_s)-\E\sqb{\xi(X)}}
    -\frac{1}{n}\sum^n_{s=1}\sum_{a\in\{1,0\}}\widehat{h}_t(a,X_s)\bmphi(a,X_s).
\end{align*}
The first term is an average of independent and bounded random vectors with mean zero, and the norm of the second term is at most $C\norm{\widehat{h}_t}_n$. Therefore, Assumption~\ref{asm:average} gives $\E\sqb{\norm{z_t}^2}\leq C/t$. On the event, we have $\norm{u}\leq\frac{4}{\eta\kappa}\norm{z_t-\lambda_tw^\dagger}$. Since the basis functions are bounded and the function in the proof of Lemma~\ref{lem:rate} is Lipschitz continuous, $\abs{\pi_t(1\mid x)-\pi^\dagger(1\mid x)}\leq C\norm{u}$ holds for all $x\in\calX$. The probability of the complement of the event is at most $C\exp(-ct)$, and $\lambda_t\leq C/\sqrt{t}$ holds by Assumption~\ref{asm:tuning}. Hence, we obtain $\E\sqb{\norm{\pi_t-\pi^\dagger}_2^2}\leq C/t$ for $t>T_0$, and it also holds for $t\leq T_0$ with a sufficiently large $C$.

Since $\abs{V(\pi_t)-V(\pi^\dagger)}\leq C\norm{\pi_t-\pi^\dagger}_2$ by the lower bound $\eta$ on the probabilities, we have $\E\sqb{\abs{V(\pi_t)-V(\pi^\dagger)}}\leq C/\sqrt{t}$, and the sum over $t$ gives the first inequality.

For the second inequality, $\pi^*$ is the treatment assignment probability obtained from \eqref{eq:assignment} with $\alpha_{\pi^*}$ in place of $\widehat{\alpha}_t$. The Lipschitz continuity in the proof of Lemma~\ref{lem:rate} and \eqref{eq:gap-bounds} imply
\begin{align*}
    V(\pi^\dagger)-V(\pi^*)\leq C\norm{\pi^\dagger-\pi^*}_2^2\leq C\sum_{a\in\{1,0\}}\norm{\alpha_{w^\dagger}(a,\cdot)-\alpha_{\pi^*}(a,\cdot)}_2^2.
\end{align*}
Because $w^\dagger$ minimizes the squared error weighted by $\pi^*(a\mid\cdot)\in[\eta,1-\eta]$, the last sum is at most $(1-\eta)/\eta$ times its minimum over $w\in\calW$.

For covariate balancing, let $w^\dagger=(2,w_b^{\dagger\top})^\top$ and $c^\dagger=-w^\dagger_b/4$. The first-order condition is $\E\bigsqb{\bmb(X)\bigp{4\pi^*(1\mid X)-2-4\bmb(X)^\top c^\dagger}}=0$, which means that $c^\dagger$ minimizes $\norm{\pi^*(1\mid\cdot)-1/2-\bmb^\top c}_2$ over $c\in\R^k$. The probability $\pi^\dagger(1\mid x)$ is the truncation of $1/2+\bmb(x)^\top c^\dagger$ to $[\eta,1-\eta]$, and the truncation does not increase the distance from $\pi^*(1\mid x)\in[\eta,1-\eta]$. The third inequality follows from \eqref{eq:gap-bounds}. \qed

\subsection{Proof of Theorem~\ref{thm:known}}
\label{app:known}

Given $\bmX$, the pairs $(Y_t(1),Y_t(0))$ are independent across $t$, and $\pi_t$ and $\widehat{f}_{t-1}$ are determined by $\bmX$ and $\calH_{t-1}$. With $D_t$ in Appendix~\ref{app:mse}, we have
\begin{align*}
    \widehat{\psi}_t-\tau_0(X_t)=\alpha_{\pi_t}(A_t,X_t)\varepsilon_t+D_t.
\end{align*}
Both terms on the right-hand side have mean zero given $\bmX$ and $\calH_{t-1}$ and are uncorrelated, and their second moments are $\sum_a\sigma^2_0(a,X_t)/\pi_t(a\mid X_t)$ and the term inside the expectation in $Q_{\bmX}$. Since the sum of $\widehat{\psi}_t-\tau_0(X_t)$ over $t$ is a martingale given $\bmX$, the estimator is unbiased for $\theta_{\bmX}$, and
\begin{align*}
    T^2\,\E\sqb{\p{\widehat{\theta}^{\mathrm{A2IPW}}_T-\theta_{\bmX}}^2\Bigm|\bmX}=\sum^T_{t=1}\E\sqb{\sum_{a\in\{1,0\}}\frac{\sigma^2_0(a,X_t)}{\pi_t(a\mid X_t)}\Biggm|\bmX}+Q_{\bmX}.
\end{align*}
By \eqref{eq:pointwise-error} at $x=X_t$ and $\pi=\pi_t$, the first term on the right-hand side is $TV_{\bmX}(\pi^*)+\E\sqb{R_{\bmX}\mid\bmX}$, which gives the first statement.

We next bound $R_{\bmX}$. Fix $t>T_0$ and let $u=\widehat{w}_t-w^*$. For a treatment assignment probability $\pi$, let $G(\pi)=\frac{1}{T}\sum^T_{s=1}\sum_a\pi(a\mid X_s)\bmphi(a,X_s)\bmphi(a,X_s)^\top$. By \eqref{eq:riesz-identity} with $\pi=\pi^*$ and condition (ii), we have
\begin{align*}
    \frac{1}{T}\sum^T_{s=1}\bigp{\bmphi(1,X_s)-\bmphi(0,X_s)}=\frac{1}{T}\sum^T_{s=1}\sum_{a\in\{1,0\}}\pi^*(a\mid X_s)\alpha_{\pi^*}(a,X_s)\bmphi(a,X_s)=G(\pi^*)w^*.
\end{align*}
The objective in \eqref{eq:known-regression} is therefore $w^\top G(\widetilde{\pi}_t)w-2w^\top G(\pi^*)w^*+\lambda_t\norm{w}^2$. Since $\widetilde{\pi}_t(a\mid X_s)\geq\eta$ by Assumption~\ref{asm:tuning}, the smallest eigenvalue of $G(\widetilde{\pi}_t)$ is at least $\eta\kappa$ by condition (i), and the objective has a minimizer in the closed set $\calW$. Because the value of the objective at $\widehat{w}_t$ is not larger than that at $w^*\in\calW$, we have
\begin{align*}
    \eta\kappa\norm{u}^2\leq u^\top\p{G(\widetilde{\pi}_t)+\lambda_tI}u\leq-2u^\top\bigp{\p{G(\widetilde{\pi}_t)-G(\pi^*)}w^*+\lambda_tw^*}.
\end{align*}
The Cauchy--Schwarz inequality gives $\norm{u}\leq\frac{2}{\eta\kappa}\p{\norm{G(\widetilde{\pi}_t)-G(\pi^*)}+\lambda_t}\norm{w^*}$. By conditions (i) and (ii), $\kappa\norm{w^*}^2$ is at most the average of $\sum_a\alpha_{\pi^*}(a,X_s)^2$ over $s\in[T]$, which is at most $2/\eta^2$. Condition (iii) implies $\E\sqb{\norm{G(\widetilde{\pi}_t)-G(\pi^*)}^2\mid\bmX}\leq C/t$, and Assumption~\ref{asm:tuning} implies $\lambda_t\leq C/\sqrt{t}$. Therefore, we have $\E\sqb{\norm{u}^2\mid\bmX}\leq C/t$.

Since $\pi_{w^*}=\pi^*$ holds at $X_1,\dots,X_T$ by \eqref{eq:inversion}, \eqref{eq:lipschitz} gives $\abs{\pi_t(1\mid X_t)-\pi^*(1\mid X_t)}\leq C\norm{u}$. By the pointwise equality in Appendix~\ref{app:regret} that leads to \eqref{eq:gap}, the $t$-th term of $R_{\bmX}$ is at most $\frac{4\overline{v}}{\eta(1-\eta)}\p{\pi_t(1\mid X_t)-\pi^*(1\mid X_t)}^2$. Hence, its expectation given $\bmX$ is at most $C/t$ for $t>T_0$, and it is bounded for $t\leq T_0$. The sum over $t$ gives the second statement. \qed

\section{Proofs for the ATE Estimators}
\label{app:estimator-proofs}

This appendix shows the proofs of the asymptotic normality of the A2IPW estimator and the results on the regression adjustment estimator.

\subsection{Proof of Theorem~\ref{thm:clt}}
\label{app:clt}

As shown in Appendix~\ref{app:mse}, $\widehat{\psi}_t-\theta_0$ is a martingale difference sequence, and its conditional second moment given $\calH_{t-1}$ is $V(\pi_t)+q_t$, where
\begin{align*}
    q_t=\E\sqb{D_t^2\mid\calH_{t-1}}\leq C\sum_{a\in\{1,0\}}\norm{\widehat{f}_{t-1}(a,\cdot)-f_0(a,\cdot)}_2^2.
\end{align*}
The sequence is bounded because the outcomes, the estimators $\widehat{f}_{t-1}$, and the inverses of the probabilities are bounded. Since the probabilities are at least $\eta$, we also have $\abs{V(\pi_t)-V(\pi^\dagger)}\leq C\norm{\pi_t-\pi^\dagger}_2$. The assumptions imply $V(\pi_t)+q_t\xrightarrow{\rmp}V(\pi^\dagger)$ as $t\to\infty$. Because these random variables are bounded, the convergence also holds in $L^1$, and their average over $t\in[T]$ converges in probability to $V(\pi^\dagger)$ as $T\to\infty$. The Lindeberg condition holds because the martingale differences are bounded. The central limit theorem for martingales \citep{Brown1971} gives the asymptotic normality. If $\norm{\widehat{f}_{t-1}(a,\cdot)-f^\dagger(a,\cdot)}_2\xrightarrow{\rmp}0$ holds for a fixed bounded function $f^\dagger$ other than $f_0$, then $q_t$ converges in probability to a constant $q^\dagger$, which is also the limit of $Q_T/T$. The same argument, including that for the variance estimator below, then holds with $V(\pi^\dagger)+q^\dagger$ in place of $V(\pi^\dagger)$.

For the variance estimator, the average of $\bigp{\widehat{\psi}_t-\theta_0}^2-V(\pi_t)-q_t$ over $t\in[T]$ is an average of bounded martingale differences and converges in probability to zero. Hence, $\frac{1}{T}\sum^T_{t=1}\bigp{\widehat{\psi}_t-\theta_0}^2\xrightarrow{\rmp}V(\pi^\dagger)$. Since $\widehat{V}_T$ is equal to this average minus $\bigp{\widehat{\theta}^{\mathrm{A2IPW}}_T-\theta_0}^2$, we have $\widehat{V}_T\xrightarrow{\rmp}V(\pi^\dagger)$. \qed

\subsection{Proofs of Theorem~\ref{thm:ra} and Corollary~\ref{cor:ra}}
\label{app:ra}

Fix $T>T_0$ and write $\bmphi$ for $\bmphi_T$. Let $w$ and $\beta$ be the parameters that attain the minima in the definitions of $e_{\alpha,T}$ and $e_{f,T}$, and let $e_w(a,x)=\alpha_{\pi^*}(a,x)-\bmphi(a,x)^\top w$ and $e_\beta(a,x)=f_0(a,x)-\bmphi(a,x)^\top\beta$. We define
\begin{align*}
    \widehat{\Sigma}&=\frac{1}{T}\sum^T_{t=1}\bmphi(A_t,X_t)\bmphi(A_t,X_t)^\top,\qquad
    S=\frac{1}{T}\sum^T_{t=1}\bmphi(A_t,X_t)\varepsilon_t,\\
    \Gamma&=\frac{1}{T}\sum^T_{t=1}\bigp{\bmphi(1,X_t)-\bmphi(0,X_t)-\alpha_{\pi^*}(A_t,X_t)\bmphi(A_t,X_t)},\\
    S_\alpha&=\frac{1}{T}\sum^T_{t=1}\bmphi(A_t,X_t)e_w(A_t,X_t),\qquad
    S_f=\frac{1}{T}\sum^T_{t=1}\bmphi(A_t,X_t)e_\beta(A_t,X_t).
\end{align*}
Let $\mathcal{E}_T$ be the event that the second inequality in Lemma~\ref{lem:gram} holds for $\bmphi_T$ and $n=T$, on which $\widehat{\Sigma}\succeq\frac{\eta}{2}\Sigma_T$ holds.

\paragraph{Expansion.}
When $\widehat{\Sigma}$ is invertible, which holds on $\mathcal{E}_T$, we have $\widehat{\beta}_T-\beta=\widehat{\Sigma}^{-1}\p{S+S_f}$, because $Y_t=\bmphi(A_t,X_t)^\top\beta+e_\beta(A_t,X_t)+\varepsilon_t$. We also have $\frac{1}{T}\sum^T_{t=1}\bigp{\bmphi(1,X_t)-\bmphi(0,X_t)}=\widehat{\Sigma}w+\Gamma+S_\alpha$, because $\alpha_{\pi^*}(a,x)=\bmphi(a,x)^\top w+e_w(a,x)$. The average of $\bigp{\bmphi(1,X_t)-\bmphi(0,X_t)}^\top\beta$ is that of $\tau_0(X_t)-e_\beta(1,X_t)+e_\beta(0,X_t)$, and $w^\top\p{S+S_f}$ is the average of $\bigp{\alpha_{\pi^*}(A_t,X_t)-e_w(A_t,X_t)}\bigp{\varepsilon_t+e_\beta(A_t,X_t)}$. Therefore, we have
\begin{align}
    \widehat{\theta}^{\mathrm{RA}}_T-\theta_0&=M_T+K_1-K_2+K_3,\qquad
    M_T=\frac{1}{T}\sum^T_{t=1}\bigp{\tau_0(X_t)-\theta_0+\alpha_{\pi^*}(A_t,X_t)\varepsilon_t},
    \label{eq:ra-expansion}\\
    K_1&=\frac{1}{T}\sum^T_{t=1}\bigp{\alpha_{\pi^*}(A_t,X_t)e_\beta(A_t,X_t)-e_\beta(1,X_t)+e_\beta(0,X_t)},\notag\\
    K_2&=\frac{1}{T}\sum^T_{t=1}e_w(A_t,X_t)\bigp{\varepsilon_t+e_\beta(A_t,X_t)},\qquad
    K_3=\p{\Gamma+S_\alpha}^\top\widehat{\Sigma}^{-1}\p{S+S_f}.\notag
\end{align}
The summands of $M_T$ are martingale differences. Since $\sigma_0(a,x)/\pi^*(a\mid x)=\sigma_0(1,x)+\sigma_0(0,x)$ holds for each $a\in\{1,0\}$, their conditional second moments given $\calH_{t-1}$ are
\begin{align}
    \E\sqb{\p{\tau_0(X)-\theta_0}^2}+\E\sqb{\sum_{a\in\{1,0\}}\pi_t(a\mid X)\p{\sigma_0(1,X)+\sigma_0(0,X)}^2\mid\calH_{t-1}}=V(\pi^*)
    \label{eq:ra-variance}
\end{align}
for any $\pi_t$.

\paragraph{Bound on the remainder.}
We show that there is a constant $C$ that does not depend on $T$ such that
\begin{align}
    \E\sqb{\p{\abs{K_1}+\abs{K_2}+\abs{K_3}}\mathbbm{1}\sqb{\mathcal{E}_T}}\leq\frac{C}{T}\p{\sqrt{p_T}+\sqrt{\E\sqb{R_T}}+\sqrt{T}\,e_{\alpha,T}}\p{\sqrt{p_T}+\sqrt{T}\,e_{f,T}}.
    \label{eq:ra-remainder}
\end{align}
Let $\overline{\delta}_T^2=\frac{1}{T}\sum^T_{t=1}\E\sqb{\norm{\pi_t-\pi^*}_2^2}$, which is at most $C\,\E\sqb{R_T}/T$ by \eqref{eq:gap-bounds}. By \eqref{eq:riesz-identity} with $\pi=\pi^*$, the conditional expectation of the $t$-th summand of $K_1$ given $\calH_{t-1}$ is
\begin{align*}
    \E\sqb{\sum_{a\in\{1,0\}}\bigp{\pi_t(a\mid X)-\pi^*(a\mid X)}\alpha_{\pi^*}(a,X)e_\beta(a,X)\mid\calH_{t-1}},
\end{align*}
which is at most $C\norm{\pi_t-\pi^*}_2e_{f,T}$ in absolute value, because $\alpha_{\pi^*}$ is bounded. The differences from the conditional expectations are martingale differences whose second moments are at most $Ce_{f,T}^2$. Hence, we have $\E\sqb{\abs{K_1}}\leq Ce_{f,T}\p{T^{-1/2}+\overline{\delta}_T}$. The average of $e_w(A_t,X_t)\varepsilon_t$ is an average of martingale differences whose second moments are at most $Ce_{\alpha,T}^2$, and the Cauchy--Schwarz inequality gives $\E\sqb{\abs{e_w(A_t,X_t)e_\beta(A_t,X_t)}}\leq e_{\alpha,T}e_{f,T}$. Hence, we have $\E\sqb{\abs{K_2}}\leq Ce_{\alpha,T}\p{T^{-1/2}+e_{f,T}}$.

For $K_3$, we have $\widehat{\Sigma}^{-1}\preceq\frac{2}{\eta}\Sigma_T^{-1}$ on $\mathcal{E}_T$. The summands of $S$ are martingale differences, and we have
\begin{align*}
    \E\sqb{\norm{\Sigma_T^{-1/2}S}^2}\leq\frac{C}{T}\,\E\sqb{\sum_{a\in\{1,0\}}\bmphi(a,X)^\top\Sigma_T^{-1}\bmphi(a,X)}=C\,\frac{p_T}{T}.
\end{align*}
By the same calculation, the average of the differences between the summands of $\Sigma_T^{-1/2}\Gamma$ and their conditional expectations has an expected squared norm of at most $Cp_T/T$. By \eqref{eq:riesz-identity}, the conditional expectation of the $t$-th summand of $\Gamma$ given $\calH_{t-1}$ is
\begin{align*}
    \gamma_t=\E\sqb{\sum_{a\in\{1,0\}}\bigp{\pi^*(a\mid X)-\pi_t(a\mid X)}\alpha_{\pi^*}(a,X)\bmphi(a,X)\mid\calH_{t-1}}.
\end{align*}
For every $v\in\R^{p_T}$ with $\norm{v}=1$, the expectation of $\sum_a\bigp{\bmphi(a,X)^\top\Sigma_T^{-1/2}v}^2$ is one, and the Cauchy--Schwarz inequality gives $\norm{\Sigma_T^{-1/2}\gamma_t}\leq C\norm{\pi_t-\pi^*}_2$. Therefore, we have
\begin{align}
    \E\sqb{\norm{\Sigma_T^{-1/2}\Gamma}^2}\leq C\p{\frac{p_T}{T}+\overline{\delta}_T^2}.
    \label{eq:gamma-bound}
\end{align}
Since $\norm{\widehat{\Sigma}^{-1/2}S_\alpha}^2$ is the average of the squared fitted values in the least squares regression of $e_w(A_t,X_t)$ on $\bmphi(A_t,X_t)$, it is at most the average of $e_w(A_t,X_t)^2$, whose expectation is at most $e_{\alpha,T}^2$. In the same way, the expectation of $\norm{\widehat{\Sigma}^{-1/2}S_f}^2$ on $\mathcal{E}_T$ is at most $e_{f,T}^2$. By the Cauchy--Schwarz inequality, it follows that
\begin{align*}
    \E\sqb{\abs{K_3}\mathbbm{1}\sqb{\mathcal{E}_T}}\leq C\p{\sqrt{\frac{p_T}{T}}+\overline{\delta}_T+e_{\alpha,T}}\p{\sqrt{\frac{p_T}{T}}+e_{f,T}}.
\end{align*}
Since $p_T\geq1$ and $\overline{\delta}_T\leq C\sqrt{\E\sqb{R_T}/T}$, the bounds on $K_1$, $K_2$, and $K_3$ imply \eqref{eq:ra-remainder}.

\paragraph{Proof of Theorem~\ref{thm:ra}.}
The summands of $M_T$ are bounded martingale differences whose conditional second moments are equal to $V(\pi^*)$. The central limit theorem for martingales \citep{Brown1971} gives $\sqrt{T}M_T\xrightarrow{\rmd}\mathcal{N}\p{0,V(\pi^*)}$. By \eqref{eq:ra-condition} and \eqref{eq:ra-remainder}, $\sqrt{T}\p{K_1-K_2+K_3}\mathbbm{1}\sqb{\mathcal{E}_T}$ converges in probability to zero. By Lemma~\ref{lem:gram}, the probability of the complement of $\mathcal{E}_T$ is at most $\exp\bigp{\log p_T-cT/\zeta_T^2}$, which converges to zero because $\zeta_T^2(1+\log p_T)=o(T)$. This proves the theorem. \qed

\paragraph{Proof of Corollary~\ref{cor:ra}.}
The minimum in the definition of $e_{\alpha,T}$ is taken over $\R^{p_T}$, and $e_{\alpha,T}^2$ is at most the squared approximation error in \eqref{eq:approximation-error} for $t=T$. In case (i), $p_T$ and $\E\sqb{R_T}$ are at most $CT^{d/(2r+d)}$, and $e_{\alpha,T}$ and $e_{f,T}$ are at most $CT^{-r/(2r+d)}$ and $CT^{-s/(2r+d)}$, respectively. Hence, the first factor on the left-hand side of \eqref{eq:ra-condition} is at most $CT^{d/(4r+2d)}$, and the left-hand side is at most
\begin{align*}
    C\p{T^{d/(2r+d)}+T^{1/2+(d-2s)/(4r+2d)}}.
\end{align*}
The first term is $o(\sqrt{T})$ because $r>d/2$, and the second term is $o(\sqrt{T})$ because $s>d/2$. The condition on $\zeta_T$ holds because $\zeta_T^2\leq Cp_T$. In case (ii), the first factor is at most $C(1+\log T)^{(q+1)/2}$, and the left-hand side of \eqref{eq:ra-condition} is at most $C(1+\log T)^{(q+1)/2}\bigp{(1+\log T)^{q/2}+\sqrt{T}\,e_{f,T}}$, which is $o(\sqrt{T})$. The condition on $\zeta_T$ holds because $\zeta_T^2\leq Cp_T^2$. \qed

\subsection{Proof of Proposition~\ref{prop:bias}}
\label{app:bias}

For a treatment assignment probability $\pi$ with values in $[\eta,1-\eta]$, let
\begin{align*}
    \Sigma(\pi)&=\E\sqb{\sum_{a\in\{1,0\}}\pi(a\mid X)\bmphi(a,X)\bmphi(a,X)^\top},\\
    q(\pi)&=\E\sqb{\sum_{a\in\{1,0\}}\pi(a\mid X)\bmphi(a,X)f_0(a,X)},
\end{align*}
so that $\beta(\pi)=\Sigma(\pi)^{-1}q(\pi)$. The vector $\beta(\pi)$ is bounded uniformly in $\pi$, because the smallest eigenvalue of $\Sigma(\pi)$ is at least $\eta\kappa$.

\paragraph{Statement (i).}
Let $\widehat{\Sigma}$ be the matrix in Appendix~\ref{app:ra} and let $\widehat{q}=\frac{1}{T}\sum^T_{t=1}\bmphi(A_t,X_t)Y_t$. Since $\Sigma(\pi)$ and $q(\pi)$ are linear in $\pi$, the differences $\widehat{\Sigma}-\Sigma(\overline{\pi}_T)$ and $\widehat{q}-q(\overline{\pi}_T)$ are averages of bounded martingale differences, and their $L^2$ norms are at most $C/\sqrt{T}$. On $\calG_T$, we have
\begin{align*}
    \widehat{\beta}_T-\beta(\overline{\pi}_T)=\widehat{\Sigma}^{-1}\Bigp{\widehat{q}-q(\overline{\pi}_T)-\bigp{\widehat{\Sigma}-\Sigma(\overline{\pi}_T)}\beta(\overline{\pi}_T)},
\end{align*}
whose $L^2$ norm on $\calG_T$ is at most $C/\sqrt{T}$. The average of $\bmphi(1,X_t)-\bmphi(0,X_t)$ over $t\in[T]$ also differs from its expectation by at most $C/\sqrt{T}$ in the $L^2$ norm. Combining these bounds gives statement (i).

\paragraph{Statement (ii).}
Let $e_\pi(a,x)=f_0(a,x)-\bmphi(a,x)^\top\beta(\pi)$. By definition, we have $B(\pi)=-\E\sqb{e_\pi(1,X)-e_\pi(0,X)}$. Since $\E\sqb{\sum_a\pi(a\mid X)\bmphi(a,X)e_\pi(a,X)}=0$ is the first-order condition for $\beta(\pi)$, \eqref{eq:riesz-identity} implies
\begin{align}
    B(\pi)=\E\sqb{\sum_{a\in\{1,0\}}\pi(a\mid X)\bigp{\alpha_w(a,X)-\alpha_\pi(a,X)}e_\pi(a,X)}
    \label{eq:bias-identity}
\end{align}
for all $w\in\R^p$. If $\alpha_\pi=\alpha_w$ for some $w\in\R^p$, the right-hand side is zero.

\paragraph{Statement (iii).}
By the assumption, there is $w\in\R^p$ such that $\alpha_w=\frac{1}{T}\sum^T_{t=1}\alpha_{\pi_t}$. For this parameter and $a\in\{1,0\}$, we have
\begin{align*}
    \overline{\pi}_T(a\mid x)\abs{\alpha_w(a,x)-\alpha_{\overline{\pi}_T}(a,x)}
    &=\abs{\frac{1}{T}\sum^T_{t=1}\p{\frac{\overline{\pi}_T(a\mid x)}{\pi_t(a\mid x)}+\frac{\pi_t(a\mid x)}{\overline{\pi}_T(a\mid x)}-2}}\\
    &=\frac{1}{T}\sum^T_{t=1}\frac{\p{\pi_t(a\mid x)-\overline{\pi}_T(a\mid x)}^2}{\overline{\pi}_T(a\mid x)\pi_t(a\mid x)}.
\end{align*}
Since $e_{\overline{\pi}_T}$ is bounded and the probabilities are at least $\eta$, \eqref{eq:bias-identity} with $\pi=\overline{\pi}_T$ gives statement (iii). \qed

\subsection{Proof of Proposition~\ref{prop:heterogeneity}}
\label{app:heterogeneity}

Let $e_\pi$ be the function in Appendix~\ref{app:bias} for $\bmphi$ in \eqref{eq:covariate-basis}, and let $\beta_1$ be the first element of $\beta(\pi)$. The first-order conditions for $\beta(\pi)$ are
\begin{align*}
    \E\bigsqb{\pi(1\mid X)e_\pi(1,X)-\pi(0\mid X)e_\pi(0,X)}&=0,\\
    \E\bigsqb{\bmb(X)\bigp{\pi(1\mid X)e_\pi(1,X)+\pi(0\mid X)e_\pi(0,X)}}&=0.
\end{align*}
Since the constant function is linear in $\bmb$, they imply $\E\sqb{\pi(1\mid X)e_\pi(1,X)}=0$. Since $\pi(1\mid\cdot)$ is linear in $\bmb$, the second condition also implies
\begin{align*}
    \E\bigsqb{\pi(1\mid X)\bigp{\pi(1\mid X)e_\pi(1,X)+\pi(0\mid X)e_\pi(0,X)}}=0.
\end{align*}
Since $\E\sqb{\pi(1\mid X)e_\pi(1,X)}=0$, it follows that $\E\sqb{\pi(1\mid X)\pi(0\mid X)\p{e_\pi(1,X)-e_\pi(0,X)}}=0$. Because $e_\pi(1,x)-e_\pi(0,x)=\tau_0(x)-2\beta_1$ and $B(\pi)=2\beta_1-\theta_0$, we obtain the equality in the proposition. If $\tau_0(x)=\theta_0$ for all $x$, the right-hand side of the equality is $\theta_0$. \qed

\section{Additional Results}
\label{app:additional}

This appendix shows the dual problem of Riesz regression, the Neyman regret when Riesz regression uses the observed treatments, the MSE of the regression adjustment estimator, and an example of estimators of the conditional variances and basis functions that satisfy the conditions of Theorem~\ref{thm:regret}.

\subsection{Dual Problem of Riesz Regression}
\label{app:dual}

We consider $\calW=\R^p$ for $t>T_0$ and let $n=t-1$. Let $(\alpha_{a,s})_{a\in\{1,0\},s\leq n}\in\R^{2n}$ be values of the Riesz representer at both treatments for the past units, and let $\widehat{g}=\frac{1}{n}\sum^n_{s=1}\bigp{\bmphi(1,X_s)-\bmphi(0,X_s)}$. When $\lambda_t>0$, the dual problem of \eqref{eq:riesz-regression} is
\begin{align}
    \min_{(\alpha_{a,s})\in\R^{2n}}\cb{\frac{1}{n}\sum^n_{s=1}\sum_{a\in\{1,0\}}\widetilde{\pi}_t(a\mid X_s)\alpha_{a,s}^2+\frac{1}{\lambda_t}\norm{\widehat{g}-\frac{1}{n}\sum^n_{s=1}\sum_{a\in\{1,0\}}\widetilde{\pi}_t(a\mid X_s)\alpha_{a,s}\bmphi(a,X_s)}^2}.
    \label{eq:dual}
\end{align}
The first-order condition of \eqref{eq:dual} is $\alpha_{a,s}=\bmphi(a,X_s)^\top w$ with
\begin{align*}
    \lambda_tw=\widehat{g}-\frac{1}{n}\sum^n_{s=1}\sum_{a\in\{1,0\}}\widetilde{\pi}_t(a\mid X_s)\alpha_{a,s}\bmphi(a,X_s),
\end{align*}
which is the first-order condition \eqref{eq:balancing} of Riesz regression. Hence, the solution is $\alpha_{a,s}=\widehat{\alpha}_t(a,X_s)$, and the minimum of \eqref{eq:dual} is equal to the minimum of \eqref{eq:riesz-regression} multiplied by $-1$. When $\lambda_t=0$ and the matrix in \eqref{eq:closed-form} is invertible, the dual problem is
\begin{align*}
    &\min_{(\alpha_{a,s})\in\R^{2n}}\frac{1}{n}\sum^n_{s=1}\sum_{a\in\{1,0\}}\widetilde{\pi}_t(a\mid X_s)\alpha_{a,s}^2\\
    &\text{subject to}\quad\frac{1}{n}\sum^n_{s=1}\sum_{a\in\{1,0\}}\widetilde{\pi}_t(a\mid X_s)\alpha_{a,s}\bmphi(a,X_s)=\widehat{g},
\end{align*}
whose constraint is regressor balancing.

\subsection{Riesz Regression with the Observed Treatments}
\label{app:observed}

Instead of \eqref{eq:riesz-regression}, we can evaluate the squared error at the observed treatments. With the same rule for choosing the minimizer, we estimate the parameter by
\begin{align}
    \widehat{w}_t\in\argmin_{w\in\calW}\cb{\frac{1}{t-1}\sum^{t-1}_{s=1}\Bigp{\alpha_w(A_s,X_s)^2-2\alpha_{\widetilde{\pi}_t}(A_s,X_s)\alpha_w(A_s,X_s)}+\lambda_t\norm{w}^2}.
    \label{eq:observed-regression}
\end{align}

\begin{proposition}
\label{prop:observed}
For $s\leq t-1$, let $\widehat{h}^{\mathrm{obs}}_{t,s}$ be the fitted values of the least squares regression of $\alpha_{\widetilde{\pi}_t}(A_s,X_s)-\alpha_{\pi^*}(A_s,X_s)$ on $\bmphi_t(A_s,X_s)$ over the past units. Suppose that Assumptions~\ref{asm:bounded}--\ref{asm:tuning} hold and that there is a constant $C$ such that
\begin{align*}
    \E\sqb{\frac{1}{t-1}\sum^{t-1}_{s=1}\bigp{\widehat{h}^{\mathrm{obs}}_{t,s}}^2}\leq C\,\frac{p_t}{t}
\end{align*}
holds for every $t>T_0$. Then, statements (i) and (ii) of Theorem~\ref{thm:regret} hold for the design with \eqref{eq:observed-regression}.
\end{proposition}

\begin{proof}
We modify the proof of Lemma~\ref{lem:rate}. Let $n=t-1$, let $w$, $u$, $g_u$, and $e_w$ be those in the proof, and consider the event that the second inequality in Lemma~\ref{lem:gram} holds. The value of the objective at $\widehat{w}_t$ is not larger than that at $w$, which implies
\begin{align*}
    &\frac{1}{n}\sum^n_{s=1}g_u(A_s,X_s)^2+\lambda_t\norm{u}^2\\
    &\qquad\leq\frac{2}{n}\sum^n_{s=1}\bigp{\alpha_{\widetilde{\pi}_t}(A_s,X_s)-\alpha_{\pi^*}(A_s,X_s)+e_w(A_s,X_s)}g_u(A_s,X_s)-2\lambda_tw^\top u.
\end{align*}
Since $g_u$ is linear in the basis functions, we can replace $\alpha_{\widetilde{\pi}_t}(A_s,X_s)-\alpha_{\pi^*}(A_s,X_s)$ with $\widehat{h}^{\mathrm{obs}}_{t,s}$. On the event, $\norm{u}^2$ and $\norm{g_u}_P^2=u^\top\Sigma_tu$ are at most $\frac{2}{\eta\kappa}$ and $\frac{2}{\eta}$ times the average of $g_u(A_s,X_s)^2$, respectively. The expectation of the average of $e_w(A_s,X_s)^2$ is at most $\norm{e_w}_P^2$. The remaining part is the same as in the proofs of Lemma~\ref{lem:rate} and Theorem~\ref{thm:regret}.
\end{proof}

\subsection{Mean Squared Error of the Regression Adjustment Estimator}
\label{app:infinite}

With fixed basis functions, the following proposition bounds the MSE of the regression adjustment estimator on the event $\calG_T$ in Section~\ref{sec:outside-mean}.

\begin{proposition}
\label{prop:ra-mse}
Suppose that Assumptions~\ref{asm:bounded} and \ref{asm:basis} hold with fixed basis functions and that $\pi_t(a\mid x)\in[\eta,1-\eta]$ for all $t$, $a$, and $x$. If both $f_0$ and $\alpha_{\pi^*}$ are linear in the basis functions, then there is a constant $C$ such that, for every $T\geq1$, we have
\begin{align*}
    \abs{T\,\E\sqb{\p{\widehat{\theta}^{\mathrm{RA}}_T-\theta_0}^2\mathbbm{1}\sqb{\calG_T}}-V(\pi^*)}\leq\frac{C}{\sqrt{T}}\p{1+\sqrt{\E\sqb{R_T}}}.
\end{align*}
\end{proposition}

If the conditions of statement (ii) of Theorem~\ref{thm:regret} also hold with $q=0$, the right-hand side of the inequality is $O\bigp{\sqrt{\log T/T}}$.

\begin{proof}
We use the notation in Appendix~\ref{app:ra}, where $e_w$ and $e_\beta$ are zero under the assumptions. On $\calG_T$, the matrix $\widehat{\Sigma}$ is invertible, and \eqref{eq:ra-expansion} gives $\widehat{\theta}^{\mathrm{RA}}_T-\theta_0=M_T+\Gamma^\top\widehat{\Sigma}^{-1}S$. By \eqref{eq:ra-variance}, we have $T\,\E\sqb{M_T^2}=V(\pi^*)$. The random variable $M_T$ and the elements of $S$ are averages of bounded martingale differences, and their $L^4$ norms are at most $C/\sqrt{T}$. By \eqref{eq:gamma-bound} and the bound on $\overline{\delta}_T$, we also have
\begin{align}
    \E\sqb{\norm{\Gamma}^2}\leq\frac{C}{T}\p{1+\E\sqb{R_T}}.
    \label{eq:ea-bound}
\end{align}
On $\calG_T$, the operator norm of $\widehat{\Sigma}^{-1}$ is at most $2/(\eta\kappa)$. Let $K_T=\Gamma^\top\widehat{\Sigma}^{-1}S$ on $\calG_T$ and $K_T=0$ on its complement. By the Cauchy--Schwarz inequality and \eqref{eq:ea-bound}, we have
\begin{align*}
    \E\sqb{\abs{M_TK_T}}&\leq C\p{\E\sqb{\norm{\Gamma}^2}}^{1/2}\p{\E\sqb{M_T^2\norm{S}^2}}^{1/2}\leq\frac{C}{T^{3/2}}\p{1+\sqrt{\E\sqb{R_T}}},\\
    \E\sqb{K_T^2}&\leq C\p{\E\sqb{\norm{\Gamma}^4}}^{1/2}\p{\E\sqb{\norm{S}^4}}^{1/2}\leq\frac{C}{T^{3/2}}\p{1+\sqrt{\E\sqb{R_T}}},
\end{align*}
where the last inequality uses $\norm{\Gamma}^4\leq C\norm{\Gamma}^2$, which holds because $\Gamma$ is bounded. By Lemma~\ref{lem:gram}, the probability of the complement of $\calG_T$ is at most $C\exp(-cT)$, and we have $\E\sqb{M_T^2\p{1-\mathbbm{1}\sqb{\calG_T}}}\leq C\exp(-cT/2)/T$ by the Cauchy--Schwarz inequality. Combining these bounds gives the result.
\end{proof}

The following proposition gives conditions under which the MSE of the regression adjustment estimator without regularization is infinite.

\begin{proposition}
\label{prop:infinite}
Consider the treatment-specific basis functions in \eqref{eq:specific-basis}. Suppose that $\pi_t(a\mid x)\in[\eta,1-\eta]$ for all $t$, $a$, and $x$, that $\sigma^2_0(1,x)\geq\underline{v}>0$ for all $x$, and that $T\geq k+1$ with $k\geq2$. Suppose also that there is a connected open set $U$ on which $X$ has a density bounded away from zero, that the elements of $\bmb$ are continuously differentiable and linearly independent on $U$, and that some linear combination of them is equal to one on $U$. Then, we have $\E\sqb{\bigp{\widehat{\theta}^{\mathrm{RA}}_T-\theta_0}^2}=\infty$.
\end{proposition}

\begin{proof}
Consider the event that the first $k$ units are treated and the other units are not. Given the covariates and the potential outcomes of all the units, this event has probability at least $\eta^T$. Hence, it is sufficient to show that the expected squared error is infinite when this assignment is fixed.

Under the fixed assignment, if the matrix $\Phi=\p{\bmb(X_1),\dots,\bmb(X_k)}$ is invertible, the average of the estimated conditional expected outcome under treatment is $\sum^k_{s=1}\ell_sY_s$ with $(\ell_1,\dots,\ell_k)^\top=\Phi^{-1}\frac{1}{T}\sum^T_{t=1}\bmb(X_t)$. Given the covariates, the outcomes are independent, and the conditional MSE is at least $\underline{v}\,\ell_1^2$. For $x_2,\dots,x_k\in U$, let $\nu\in\R^k$ be the vector that satisfies $\nu^\top u=\det\p{u,\bmb(x_2),\dots,\bmb(x_k)}$ for all $u\in\R^k$. Cramer's rule gives
\begin{align*}
    \ell_1=\frac{1}{T}\p{1+\frac{\nu^\top\sum_{s>k}\bmb(X_s)}{\nu^\top\bmb(X_1)}}
\end{align*}
at $(X_2,\dots,X_k)=(x_2,\dots,x_k)$.

We show that the gradient of $x\mapsto\nu^\top\bmb(x)$ at $x=x_2$ is not zero for some $(x_2,\dots,x_k)$. Suppose that it is zero for all $(x_2,\dots,x_k)\in U^{k-1}$. Then, for every coordinate $i$ of the covariates, the determinant of $\p{\partial_i\bmb(x_2),\bmb(x_2),\bmb(x_3),\dots,\bmb(x_k)}$ is zero. Since $\{\bmb(x)\colon x\in U\}$ spans $\R^k$, the vectors $\partial_i\bmb(x_2)$ and $\bmb(x_2)$ are linearly dependent for every $x_2\in U$. Let $c^\top\bmb=1$ on $U$. Then, $\bmb(x_2)\neq0$ and $\partial_i\bmb(x_2)=m\bmb(x_2)$ for some $m\in\R$, and $0=c^\top\partial_i\bmb(x_2)=m$. Hence, $\bmb$ is constant on the connected set $U$, which contradicts the linear independence with $k\geq2$.

Take $(x_2,\dots,x_k)$ at which the gradient is not zero. Then, $\nu\neq0$, and there is $y\in U$ with $\nu^\top\bmb(y)\neq0$. The vector $\nu$ is continuous in $(x_2,\dots,x_k)$. We consider $(X_2,\dots,X_k)$ close to $(x_2,\dots,x_k)$ and let $\nu$ be the vector defined with $(X_2,\dots,X_k)$ in place of $(x_2,\dots,x_k)$. When $X_s$ is also close to $y$ for all $s>k$, the numerator $\abs{\nu^\top\sum_{s>k}\bmb(X_s)}$ is bounded away from zero. The denominator $\nu^\top\bmb(X_1)$ is zero at $X_1=X_2$ and has a nonzero gradient there. By taking $\nu^\top\bmb(X_1)$ as one of the local coordinates around $X_2$, we find that the integral of $\p{\nu^\top\bmb(X_1)}^{-2}$ over $X_1$ in a neighborhood of $X_2$ is infinite, and we obtain $\E\sqb{\ell_1^2}=\infty$.
\end{proof}

\subsection{Histogram Estimators of the Conditional Variances}
\label{app:histogram}

This appendix shows that the following histogram estimators of the conditional variances satisfy Assumption~\ref{asm:average} for examples of the basis functions. Let $\calX=[0,1]^d$ and $\ell_n=1/\lceil n^{1/(d+2)}\rceil$. Given $n=t-1$ observations, we divide $\calX$ into cubes with side length $\ell_n$. For $x$ in a cube $B$, let
\begin{align*}
    \widehat{N}_{B}(a)=\sum_{s\leq n\colon X_s\in B}\frac{\mathbbm{1}\sqb{A_s=a}}{\pi_s(a\mid X_s)},\qquad
    \overline{Y}_{B}(a)=\frac{1}{\widehat{N}_{B}(a)}\sum_{s\leq n\colon X_s\in B}\frac{\mathbbm{1}\sqb{A_s=a}}{\pi_s(a\mid X_s)}Y_s,
\end{align*}
and let $\widehat{\sigma}^2_n(a,x)$ be the truncation to $[\underline{v},\overline{v}]$ of
\begin{align}
    \frac{1}{\widehat{N}_{B}(a)}\sum_{s\leq n\colon X_s\in B}\frac{\mathbbm{1}\sqb{A_s=a}}{\pi_s(a\mid X_s)}\p{Y_s-\overline{Y}_{B}(a)}^2.
    \label{eq:histogram-variance}
\end{align}
We set $\widehat{\sigma}^2_n(a,x)$ to a fixed value in $[\underline{v},\overline{v}]$ if $\widehat{N}_{B}(a)=0$. For Lipschitz functions, the side length $\ell_n$ balances the upper bounds on the squared bias and the variance, which are of order $\ell_n^2$ and $1/(n\ell_n^d)$, respectively.

\begin{assumption}[Smoothness]
\label{asm:smooth}
It holds that $\calX=[0,1]^d$ with $d\in\{1,2\}$, and $X$ has a density bounded away from zero and infinity. The functions $f_0(a,\cdot)$ and $\sigma^2_0(a,\cdot)$ are Lipschitz continuous, and $\sigma^2_0(a,x)\in[\underline{v}+\delta,\overline{v}-\delta]$ holds for some $\delta>0$.
\end{assumption}

\begin{proposition}[Histogram estimators]
\label{prop:histogram}
Suppose that Assumptions~\ref{asm:bounded}, \ref{asm:basis}, and \ref{asm:smooth} hold, and let $\alpha(1,\cdot)$ and $\alpha(0,\cdot)$ be bounded and Lipschitz continuous functions on $\calX$. Then, for any design with $\pi_t(a\mid x)\in[\eta,1-\eta]$, the estimated Neyman allocation with the histogram estimators satisfies Assumption~\ref{asm:average} with $\alpha$ in place of $\alpha_{\pi^*}$ in $h_t$ if the basis functions are \eqref{eq:specific-basis} or \eqref{eq:covariate-basis} with one of the following functions $\bmb_t$:
\begin{enumerate}
    \item[(a)] the tensor products of B-splines of a fixed degree that is at least one, with $m_t$ knot intervals of equal length in each coordinate, multiplied by $m_t^{d/2}$, where $m_t\leq Ct^{1/(d+2)}$;
    \item[(b)] the Legendre polynomials on $[0,1]$ of degree at most $m_t$, normalized in the $L^2$ norm, where $d=1$ and $m_t\leq C(1+\log t)^q$ for a constant $q\geq0$;
    \item[(c)] functions that are Lipschitz continuous and do not depend on $t$.
\end{enumerate}
\end{proposition}

Under Assumption~\ref{asm:smooth}, the functions $\alpha_{\pi^*}(a,\cdot)$ are bounded and Lipschitz continuous. The proposition therefore covers Assumption~\ref{asm:average} in Theorem~\ref{thm:regret}, and also the versions with $\alpha_{1/2}$ in Proposition~\ref{prop:covariate} and with $\alpha_{w^\dagger}$ in Proposition~\ref{prop:outside}, where the functions in (c) are used.

The functions in (a) and (b) give the two examples in Section~\ref{sec:regret}. If $X$ is uniformly distributed, the smallest eigenvalue of $\E\sqb{\bmb_t(X)\bmb_t(X)^\top}$ is bounded away from zero in (a) by the stability of the B-spline basis in the $L^2$ norm, and the matrix is the identity matrix in (b). Since the density of $X$ is bounded away from zero, the smallest eigenvalue is also bounded away from zero in general. In (a), the number of functions is of order $m_t^d$, $\zeta_t^2\leq Cp_t$ holds, and a function whose H\"older smoothness $r$ is at most the degree is approximated with an error of at most $Cm_t^{-r}$ \citep{Newey1997convergencerates,Belloni2015somenew}. If $m_t$ is of order $t^{1/(2r+d)}$ and $r\geq1$, the condition on $m_t$ in (a) and the conditions of statement (i) of Theorem~\ref{thm:regret} on the basis functions hold. The approximated functions are $\alpha_{\pi^*}(1,\cdot)$ and $\alpha_{\pi^*}(0,\cdot)$ in Theorem~\ref{thm:regret} with \eqref{eq:specific-basis} and $\pi^*(1\mid\cdot)-1/2$ in Proposition~\ref{prop:covariate}.

In (b), $\zeta_t^2\leq C(m_t+1)^2$ holds. Suppose that the ratio $\sigma_0(0,\cdot)/\sigma_0(1,\cdot)$ extends to an analytic function on an open set of the complex plane that contains $[0,1]$. Since the ratio is positive on $[0,1]$, its inverse and $\pi^*(1\mid\cdot)$ also extend to analytic functions on such a set. By Bernstein's theorem on polynomial approximation, $\alpha_{\pi^*}(1,\cdot)$, $\alpha_{\pi^*}(0,\cdot)$, and $\pi^*(1\mid\cdot)$ are then approximated by polynomials of degree $m$ with an error of at most $Ce^{-cm}$. If $m_t=\lceil C_0\log t\rceil$ with a sufficiently large constant $C_0$, the squared approximation error is at most $C/t$, and the conditions of statement (ii) hold with $q=1$. For example, this case includes $\log\p{\sigma_0(0,x)/\sigma_0(1,x)}=c_0+c_1x$ with unknown $c_0$ and $c_1$.

\begin{proposition}[Squared errors of the histogram estimators]
\label{prop:histogram-error}
Suppose that Assumptions~\ref{asm:bounded} and \ref{asm:smooth} hold. Then, for any design with $\pi_t(a\mid x)\in[\eta,1-\eta]$, there is a constant $C$ such that the estimated Neyman allocation with the histogram estimators satisfies $\E\sqb{\norm{\widetilde{\pi}_t-\pi^*}_2^2}\leq Ct^{-2/(d+2)}$ for every $t>T_0$. If, in addition, $\pi^*(1\mid\cdot)$ is continuously differentiable with a nonzero gradient at some point in the interior of $\calX$, then there are constants $c>0$ and $t_0>T_0$ such that $\norm{\widetilde{\pi}_t-\pi^*}_2^2\geq ct^{-2/(d+2)}$ holds for every $t\geq t_0$.
\end{proposition}

The proofs are shown in Appendix~\ref{app:histogram-proof}. The lower bound holds because the estimated Neyman allocation is constant in each cube, while $\pi^*(1\mid\cdot)$ is not constant in the cubes near the point with a nonzero gradient. If the gradient of $\pi^*(1\mid\cdot)$ satisfies the condition in Proposition~\ref{prop:histogram-error}, both conditions in Theorem~\ref{thm:direct} hold with $\rho=2/(d+2)$, and the expected Neyman regret without Riesz regression is of order $T^{d/(d+2)}$. With the same estimators and the functions in (a), the expected Neyman regret of our design is $O\bigp{T^{d/(2r+d)}}$ if the ratio of the conditional standard deviations has H\"older smoothness $r\geq1$ and the degree is at least $r$.

\subsection{Proofs for the Histogram Estimators}
\label{app:histogram-proof}

Fix $t>T_0$ and let $n=t-1$ and $\ell=\ell_n$. Let $B_1,\dots,B_J$ be the cubes, where $J=\ell^{-d}$. By Assumption~\ref{asm:smooth}, the probabilities $P_X(B_j)$ are bounded from above and below by constants times $\ell^d$. We first expand the errors of $\widetilde{\pi}_t$ at the past covariates and then prove the propositions.

\paragraph{Notation and moment bounds.}
Let $\bmX_n=(X_1,\dots,X_n)$. Given $\bmX_n$, the potential outcomes of the units are independent, and the treatments are drawn as in Section~\ref{sec:variables}, because the covariates of the later units are independent of the past observations. Let $\omega_s(a)=\mathbbm{1}\sqb{A_s=a}/\pi_s(a\mid X_s)$, which is at most $1/\eta$, has conditional expectation one given $\bmX_n$ and $\calH_{s-1}$, and is conditionally independent of $Y_s(a)$. Let $\calI_j=\{s\leq n\colon X_s\in B_j\}$, let $N_j$ be the number of elements of $\calI_j$, and let $\widehat{N}_j(a)=\sum_{s\in\calI_j}\omega_s(a)$. For $N_j\geq1$, let $\overline{f}_{a,j}$, $\overline{v}_{a,j}$, and $\overline{q}_j$ be the averages of $f_0(a,X_s)$, $\sigma^2_0(a,X_s)$, and $\pi^*(1\mid X_s)$ over $s\in\calI_j$, which are determined by $\bmX_n$. For $s\in\calI_j$, let
\begin{align*}
    \xi_s(a)&=\p{Y_s(a)-\overline{f}_{a,j}}^2-\E\sqb{\p{Y_s(a)-\overline{f}_{a,j}}^2\mid\bmX_n},\\
    z_s(a)&=\omega_s(a)\xi_s(a)+\p{\omega_s(a)-1}\p{\sigma^2_0(a,X_s)-\overline{v}_{a,j}},\\
    z'_s(a)&=\omega_s(a)\varepsilon_s(a)+\p{\omega_s(a)-1}\p{f_0(a,X_s)-\overline{f}_{a,j}},
\end{align*}
and let $M_j(a)=\sum_{s\in\calI_j}z_s(a)$ and $M'_j(a)=\sum_{s\in\calI_j}z'_s(a)$. Given $\bmX_n$, each of $M_j(a)$, $M'_j(a)$, and $\widehat{N}_j(a)-N_j$ is a sum of $N_j$ bounded martingale differences. By the Azuma--Hoeffding inequality, the conditional probability that the absolute value of each sum exceeds $u>0$ is at most $2\exp\p{-cu^2/N_j}$. Integrating this bound gives
\begin{align}
    \E\sqb{M_j(a)^4+M'_j(a)^4+\p{\widehat{N}_j(a)-N_j}^4\mid\bmX_n}\leq CN_j^2,
    \label{eq:cell-moments}
\end{align}
and the conditional probability of $\widehat{N}_j(a)<N_j/2$ is at most $C\exp(-cN_j)$.

\paragraph{Errors of the histogram estimators.}
Let $S_j(a)$ be \eqref{eq:histogram-variance} for $B=B_j$, and let $\widehat{v}_{a,j}$ be its truncation to $[\underline{v},\overline{v}]$. We show that, for $N_j\geq1$,
\begin{align}
    \widehat{v}_{a,j}=\overline{v}_{a,j}+\frac{M_j(a)}{N_j}+K_j(a),\qquad \E\sqb{K_j(a)^2\mid\bmX_n}\leq C\p{\ell^4+\frac{1}{N_j^2}}.
    \label{eq:variance-expansion}
\end{align}
If $\widehat{N}_j(a)>0$, then $\overline{Y}_{B_j}(a)-\overline{f}_{a,j}=M'_j(a)/\widehat{N}_j(a)$ holds, because the sum of $f_0(a,X_s)-\overline{f}_{a,j}$ over $s\in\calI_j$ is zero. Since $\overline{Y}_{B_j}(a)$ is the weighted average of $Y_s$ and the sum of $\sigma^2_0(a,X_s)-\overline{v}_{a,j}$ over $s\in\calI_j$ is also zero, we have
\begin{align*}
    S_j(a)-\overline{v}_{a,j}=\frac{M_j(a)}{\widehat{N}_j(a)}+\frac{1}{\widehat{N}_j(a)}\sum_{s\in\calI_j}\omega_s(a)\bigp{f_0(a,X_s)-\overline{f}_{a,j}}^2-\frac{M'_j(a)^2}{\widehat{N}_j(a)^2},
\end{align*}
where the second term is at most $C\ell^2$ by the Lipschitz continuity. On the event $\widehat{N}_j(a)\geq N_j/2$, replacing $\widehat{N}_j(a)$ with $N_j$ in the first term changes it by at most $2\abs{M_j(a)}\abs{\widehat{N}_j(a)-N_j}/N_j^2$. Because $\overline{v}_{a,j}\in[\underline{v}+\delta,\overline{v}-\delta]$, the truncation changes $S_j(a)$ only if $\abs{S_j(a)-\overline{v}_{a,j}}>\delta$, which implies $\abs{\widehat{v}_{a,j}-S_j(a)}\leq\abs{S_j(a)-\overline{v}_{a,j}}^2/\delta$. On the event $\widehat{N}_j(a)\geq N_j/2$, the ratio $M'_j(a)/\widehat{N}_j(a)$ is also bounded, and \eqref{eq:cell-moments} implies that the conditional fourth moment of $S_j(a)-\overline{v}_{a,j}$ is at most $C\p{\ell^8+1/N_j^2}$. Hence, the conditional second moments of these differences and of $M'_j(a)^2/\widehat{N}_j(a)^2$ on this event are at most $C\p{\ell^4+1/N_j^2}$. On the complement, $\widehat{v}_{a,j}$, $\overline{v}_{a,j}$, and $M_j(a)/N_j$ are bounded, and the conditional probability is at most $C\exp(-cN_j)\leq C/N_j^2$. This proves \eqref{eq:variance-expansion}. The same bounds give
\begin{align}
    \E\sqb{\abs{\widehat{v}_{a,j}-\overline{v}_{a,j}}^2\mid\bmX_n}\leq C\p{\ell^4+\frac{1}{N_j}},\qquad
    \E\sqb{\abs{\widehat{v}_{a,j}-\overline{v}_{a,j}}^4\mid\bmX_n}\leq C\p{\ell^4+\frac{1}{N_j^2}}.
    \label{eq:cell-errors}
\end{align}

\paragraph{Expansion of the estimated Neyman allocation.}
Let $\Psi(v_1,v_0)=\sqrt{v_1}/\p{\sqrt{v_1}+\sqrt{v_0}}$, whose second derivatives are bounded on $[\underline{v},\overline{v}]^2$. For $i\in\calI_j$, we have $\widetilde{\pi}_t(1\mid X_i)=\Psi(\widehat{v}_{1,j},\widehat{v}_{0,j})$ and $\pi^*(1\mid X_i)=\Psi\p{\sigma^2_0(1,X_i),\sigma^2_0(0,X_i)}$. Let $c_{a,j}=\partial\Psi(\overline{v}_{1,j},\overline{v}_{0,j})/\partial v_a$. An expansion of $\pi^*(1\mid X_i)$ around $(\overline{v}_{1,j},\overline{v}_{0,j})$, whose first-order terms sum to zero over $i\in\calI_j$, gives $\abs{\Psi(\overline{v}_{1,j},\overline{v}_{0,j})-\overline{q}_j}\leq C\ell^2$. Expanding $\widetilde{\pi}_t(1\mid X_i)$ around the same point and using \eqref{eq:variance-expansion} and \eqref{eq:cell-errors}, we obtain
\begin{align}
    \widetilde{\pi}_t(1\mid X_i)-\pi^*(1\mid X_i)&=\bigp{\overline{q}_j-\pi^*(1\mid X_i)}+\sum_{a\in\{1,0\}}\frac{c_{a,j}M_j(a)}{N_j}+K'_j,\notag\\
    \E\sqb{K'^2_j\mid\bmX_n}&\leq C\p{\ell^4+\frac{1}{N_j^2}}.
    \label{eq:allocation-expansion}
\end{align}

\paragraph{Proof of Proposition~\ref{prop:histogram}.}
Let $\alpha^\circ(1,x)=\alpha(1,x)$ and $\alpha^\circ(0,x)=-\alpha(0,x)$. Since $\widetilde{\pi}_t(0\mid x)-\pi^*(0\mid x)=-\bigp{\widetilde{\pi}_t(1\mid x)-\pi^*(1\mid x)}$, the function $h_t$ with $\alpha$ in place of $\alpha_{\pi^*}$ is $h_t(a,x)=\alpha^\circ(a,x)\bigp{\widetilde{\pi}_t(1\mid x)-\pi^*(1\mid x)}$. By \eqref{eq:allocation-expansion}, its values at the past covariates are the sum of three terms, which are $\alpha^\circ(a,X_i)$ multiplied by the three terms in \eqref{eq:allocation-expansion}. The fitted values $\widehat{h}_t$ are the sum of the fitted values for the three terms. We bound the expectation of $\norm{\cdot}_n^2$ in Appendix~\ref{app:regret} for each of them.

For the third term, the squared norm of the fitted values is at most that of the term itself, whose expectation is at most
\begin{align*}
    C\,\E\sqb{\frac{1}{n}\sum_{j\colon N_j\geq1}N_j\p{\ell^4+\frac{1}{N_j^2}}}\leq C\p{\ell^4+\frac{J}{n}\cdot\frac{1}{n\ell^d}}\leq C\p{\ell^4+\frac{1}{(n\ell^d)^2}}\leq\frac{C}{n},
\end{align*}
where the first inequality uses $\E\sqb{N_j^{-1}\mathbbm{1}\sqb{N_j\geq1}}\leq2/\bigp{(n+1)P_X(B_j)}$ and the last inequality uses $d\leq2$.

For the second term, let $g_1,\dots,g_{p'}$ with $p'\leq p_t$ be linear combinations of the basis functions that are orthonormal with respect to $\norm{\cdot}_n$ and span the fitted values. They are determined by $\bmX_n$. The squared norm of the fitted values is the sum over $k\leq p'$ of the squares of
\begin{align*}
    \frac{1}{n}\sum_{j\colon N_j\geq1}\sum_{i\in\calI_j}\sum_{a'\in\{1,0\}}\alpha^\circ(a',X_i)g_k(a',X_i)\sum_{a\in\{1,0\}}\frac{c_{a,j}M_j(a)}{N_j}
    =\sum_{a\in\{1,0\}}\sum_{j\colon N_j\geq1}\sum_{s\in\calI_j}\frac{c_{a,j}G_{k,j}}{nN_j}z_s(a),
\end{align*}
where $G_{k,j}=\sum_{i\in\calI_j}\sum_{a'}\alpha^\circ(a',X_i)g_k(a',X_i)$. Given $\bmX_n$, the variables $z_s(a)$ are bounded martingale differences for each $a$, and the coefficients are not random. The conditional second moment of the right-hand side is therefore at most
\begin{align*}
    C\sum_{j\colon N_j\geq1}N_j\frac{G_{k,j}^2}{n^2N_j^2}\leq\frac{C}{n^2}\sum^J_{j=1}\sum_{i\in\calI_j}\sum_{a'\in\{1,0\}}g_k(a',X_i)^2=\frac{C}{n},
\end{align*}
where we use $G_{k,j}^2\leq CN_j\sum_{i\in\calI_j}\sum_{a'}g_k(a',X_i)^2$. The sum over $k$ is at most $Cp_t/n$.

For the first term, let $g$ be a linear combination of the basis functions with $\norm{g}_n=1$, and let $\overline{g}=\alpha^\circ(1,\cdot)g(1,\cdot)+\alpha^\circ(0,\cdot)g(0,\cdot)$. For a function $f$ on $\calX$, let $\mathrm{osc}_j(f)$ be the difference between its supremum and infimum over $B_j$. The norm of the fitted values is the supremum over $g$ of
\begin{align*}
    \abs{\frac{1}{n}\sum^J_{j=1}\sum_{i\in\calI_j}\bigp{\overline{q}_j-\pi^*(1\mid X_i)}\overline{g}(X_i)}\leq\frac{C\ell}{n}\sum^J_{j=1}N_j\,\mathrm{osc}_j(\overline{g}),
\end{align*}
where the inequality holds because $\overline{q}_j-\pi^*(1\mid X_i)$ sums to zero over $i\in\calI_j$ and is at most $C\ell$ in absolute value. The Lipschitz continuity of $\alpha$ implies $\mathrm{osc}_j(\overline{g})\leq C\sum_a\bigp{\mathrm{osc}_j(g(a,\cdot))+\ell\abs{g(a,X_i)}}$ for every $i\in\calI_j$. Consider the event that $N_j\leq Cn\ell^d$ holds for all $j$ and that the first inequality in Lemma~\ref{lem:gram} holds, which implies $\norm{g}_P^2\leq2$. On this event, the right-hand side is at most
\begin{align*}
    C\ell\Biggp{\sum^J_{j=1}\ell^d\sum_{a\in\{1,0\}}\mathrm{osc}_j(g(a,\cdot))+\ell}\leq C\ell\Biggp{\Bigp{\sum^J_{j=1}\ell^d\sum_{a\in\{1,0\}}\mathrm{osc}_j(g(a,\cdot))^2}^{1/2}+\ell}.
\end{align*}
We show below that there is $L_t\geq1$ such that, for every linear combination $g$ of the basis functions,
\begin{align}
    \sum^J_{j=1}\ell^d\sum_{a\in\{1,0\}}\mathrm{osc}_j(g(a,\cdot))^2\leq L_t^2\ell^2\norm{g}_P^2\qquad\text{and}\qquad
    L_t^2\ell^4\leq C\,\frac{p_t}{n}.
    \label{eq:oscillation}
\end{align}
The squared norm of the fitted values is then at most $CL_t^2\ell^4\leq Cp_t/n$ on the event. By Lemma~\ref{lem:gram} and Bernstein's inequality, the probability of the complement of the event is at most $p_t\exp\bigp{-cn/\zeta_t^2}+J\exp\bigp{-cn\ell^d}\leq Cp_t/n$, since $\zeta_t^2$ is at most $Cn^{d/(d+2)}$ and $n\ell^d$ is at least $cn^{2/(d+2)}$, and the squared norm is bounded there. Combining the bounds for the three terms gives the proposition.

It remains to show \eqref{eq:oscillation}. For the basis functions in \eqref{eq:covariate-basis}, the first element is constant in $x$ and does not affect the left-hand side of the first inequality. Hence, it is sufficient to consider linear combinations of $\bmb_t$ for each $a$. The $L^2$ norm with respect to $P_X$ and that with respect to the uniform distribution on $\calX$ are equivalent.

In (a), $\ell\leq C/m_t$ holds, and $g(a,\cdot)$ is continuous and is a polynomial of a fixed degree on each cube $D$ given by the knots, whose side length is $1/m_t$. Hence, the squared supremum of the norm of its gradient over $D$ is at most $Cm_t^{2+d}\int_Dg(a,x)^2dx$, and $\mathrm{osc}_j(g(a,\cdot))$ is at most $C\ell$ times the sum of these suprema over the cubes $D$ that intersect $B_j$. Each $B_j$ intersects at most $C$ cubes $D$, and the total volume of the cubes $B_j$ that intersect $D$ is at most $Cm_t^{-d}$. Therefore, the first inequality holds with $L_t=Cm_t$. The second inequality follows from $m_t^2\leq Cp_t^{2/d}$ and $\ell^4\leq Cn^{-4/(d+2)}$. It is immediate for $d=2$, and for $d=1$, it follows from $p_t\leq Cn^{1/3}$.

In (b), a polynomial $g(a,\cdot)$ of degree at most $m_t$ satisfies $\sup_x\abs{g(a,x)}\leq C(m_t+1)\norm{g(a,\cdot)}_2$, and the supremum of its derivative is at most $2m_t^2\sup_x\abs{g(a,x)}$ by the Markov inequality for polynomials. The first inequality then holds with $L_t=C(m_t+1)^3$, and the second one follows from $\ell^4\leq Cn^{-4/3}$.

In (c), Assumption~\ref{asm:basis} bounds the norm of the parameter of $g$ by $C\norm{g}_P$, and both inequalities hold with a constant $L_t$, since $\ell^4\leq C/n$. \qed

\paragraph{Upper bound in Proposition~\ref{prop:histogram-error}.}
For $x\in B_j$ with $N_j\geq1$, the Lipschitz continuity gives
\begin{align*}
    \abs{\widetilde{\pi}_t(1\mid x)-\pi^*(1\mid x)}\leq C\Biggp{\ell+\sum_{a\in\{1,0\}}\abs{\widehat{v}_{a,j}-\overline{v}_{a,j}}}.
\end{align*}
The probability of $N_j=0$ is at most $\exp(-cn\ell^d)$. By \eqref{eq:cell-errors} and the bound on the expectation of $N_j^{-1}\mathbbm{1}\sqb{N_j\geq1}$, we have
\begin{align*}
    \E\sqb{\norm{\widetilde{\pi}_t-\pi^*}_2^2}\leq C\p{\ell^2+\frac{1}{n\ell^d}}\leq Cn^{-2/(d+2)}\leq Ct^{-2/(d+2)}.
\end{align*}

\paragraph{Lower bound in Proposition~\ref{prop:histogram-error}.}
By the continuity of the gradient, there are a coordinate $i$, a constant $c_0>0$, and a cube $U\subset\calX$ on which $\partial\pi^*(1\mid x)/\partial x_i$ has a constant sign and an absolute value of at least $c_0$. For $t>T_0$, the function $\widetilde{\pi}_t(1\mid\cdot)$ is constant on each cube $B_j$. On a line segment of length $\ell$ in $U$ in the direction of the $i$-th coordinate, the integral of the squared difference between $\pi^*(1\mid\cdot)$ and any constant is at least $c_0^2\ell^3/12$. Hence, if $B_j\subset U$, we have
\begin{align*}
    \int_{B_j}\p{\widetilde{\pi}_t(1\mid x)-\pi^*(1\mid x)}^2dx\geq\frac{c_0^2\ell^{d+2}}{12}.
\end{align*}
Since the side length $\ell$ converges to zero, there is $t_0>T_0$ such that the number of the cubes contained in $U$ is at least $c\ell^{-d}$ for every $t\geq t_0$. Since the density of $X$ is bounded away from zero, $\norm{\widetilde{\pi}_t-\pi^*}_2^2\geq c\ell_{t-1}^2\geq ct^{-2/(d+2)}$ holds for every $t\geq t_0$. \qed

\section{Additional Experimental Results}
\label{app:additional-experiments}

This appendix shows the results of the experiments in Section~\ref{sec:experiments} at $T=1000$ and $T=2000$. Table~\ref{tab:a2ipw-additional} shows the results for the A2IPW estimator, and Table~\ref{tab:ra-additional} shows those for the regression adjustment estimator.

\begin{table}[ht]
    \centering
    \caption{Two estimates of the MSE of the A2IPW estimator multiplied by $T$ at $T=1000$ and $T=2000$. The columns are the same as in Table~\ref{tab:a2ipw}. The Monte Carlo standard errors are at most $0.004$ for the columns of Theorem~\ref{thm:mse} and $0.11$ for the columns of Squared errors.}
    \label{tab:a2ipw-additional}
    \vspace{2mm}
    \resizebox{\linewidth}{!}{
    \begin{tabular}{llllrrrrrrrr}
    \toprule
    \multirow{3}{*}{Setting} & \multirow{3}{*}{Method} & \multirow{3}{*}{Model} & \multirow{3}{*}{Balancing} & \multicolumn{4}{c}{Homogeneous effect} & \multicolumn{4}{c}{Heterogeneous effect} \\
    \cmidrule(lr){5-8}\cmidrule(lr){9-12}
     & & & & \multicolumn{2}{c}{Theorem~\ref{thm:mse}} & \multicolumn{2}{c}{Squared errors} & \multicolumn{2}{c}{Theorem~\ref{thm:mse}} & \multicolumn{2}{c}{Squared errors} \\
    \cmidrule(lr){5-6}\cmidrule(lr){7-8}\cmidrule(lr){9-10}\cmidrule(lr){11-12}
     & & &  & \shortstack{Constant\\effect} & \shortstack{Treatment-\\specific} & \shortstack{Constant\\effect} & \shortstack{Treatment-\\specific} & \shortstack{Constant\\effect} & \shortstack{Treatment-\\specific} & \shortstack{Constant\\effect} & \shortstack{Treatment-\\specific} \\
    \midrule
    \multicolumn{12}{l}{$T=1000$} \\
    \midrule
    \multirow{6}{*}{1} & Equal allocation & --- & --- & 7.38 & 7.37 & 7.47 & 7.47 & 7.43 & 7.42 & 7.53 & 7.52 \\
     & \citet{Kato2020efficientadaptive} & --- & --- & 5.93 & 5.86 & 5.95 & 5.85 & 6.08 & 5.91 & 6.09 & 5.90 \\
    \cmidrule(l){2-12}
     & \multirow{3}{*}{Riesz regression} & Linear & Covariate & 5.93 & 5.84 & 5.96 & 5.85 & 6.10 & 5.89 & 6.12 & 5.92 \\
     &  & Linear & Regressor & 5.90 & 5.82 & 5.93 & 5.83 & 6.05 & 5.87 & 6.07 & 5.88 \\
     &  & $\Pi$ & --- & 5.90 & 5.82 & 5.96 & 5.86 & 6.04 & 5.87 & 6.10 & 5.92 \\
    \cmidrule(l){2-12}
     & Oracle & --- & --- & 5.94 & 5.84 & 5.95 & 5.83 & 6.11 & 5.84 & 6.12 & 5.83 \\
    \midrule
    \multirow{6}{*}{2} & Equal allocation & --- & --- & 6.91 & 6.90 & 6.93 & 6.92 & 6.97 & 6.96 & 6.99 & 6.98 \\
     & \citet{Kato2020efficientadaptive} & --- & --- & 6.32 & 6.46 & 6.34 & 6.48 & 6.41 & 6.57 & 6.42 & 6.58 \\
    \cmidrule(l){2-12}
     & \multirow{3}{*}{Riesz regression} & Linear & Covariate & 6.38 & 6.69 & 6.44 & 6.78 & 6.39 & 6.84 & 6.43 & 6.93 \\
     &  & Linear & Regressor & 6.27 & 6.40 & 6.30 & 6.44 & 6.36 & 6.51 & 6.35 & 6.52 \\
     &  & $\Pi$ & --- & 6.28 & 6.37 & 6.28 & 6.39 & 6.39 & 6.48 & 6.38 & 6.49 \\
    \cmidrule(l){2-12}
     & Oracle & --- & --- & 6.34 & 6.60 & 6.33 & 6.60 & 6.41 & 6.72 & 6.37 & 6.71 \\
    \midrule
    \multicolumn{12}{l}{$T=2000$} \\
    \midrule
    \multirow{6}{*}{1} & Equal allocation & --- & --- & 7.33 & 7.32 & 7.39 & 7.38 & 7.38 & 7.37 & 7.45 & 7.44 \\
     & \citet{Kato2020efficientadaptive} & --- & --- & 5.80 & 5.75 & 5.84 & 5.79 & 5.97 & 5.81 & 6.02 & 5.85 \\
    \cmidrule(l){2-12}
     & \multirow{3}{*}{Riesz regression} & Linear & Covariate & 5.80 & 5.74 & 5.87 & 5.80 & 5.98 & 5.80 & 6.06 & 5.86 \\
     &  & Linear & Regressor & 5.78 & 5.73 & 5.83 & 5.77 & 5.95 & 5.79 & 6.00 & 5.82 \\
     &  & $\Pi$ & --- & 5.78 & 5.73 & 5.82 & 5.76 & 5.94 & 5.78 & 6.00 & 5.82 \\
    \cmidrule(l){2-12}
     & Oracle & --- & --- & 5.80 & 5.74 & 5.85 & 5.78 & 5.97 & 5.77 & 6.03 & 5.80 \\
    \midrule
    \multirow{6}{*}{2} & Equal allocation & --- & --- & 6.86 & 6.85 & 6.97 & 6.97 & 6.92 & 6.91 & 7.03 & 7.03 \\
     & \citet{Kato2020efficientadaptive} & --- & --- & 6.22 & 6.42 & 6.24 & 6.43 & 6.31 & 6.52 & 6.36 & 6.52 \\
    \cmidrule(l){2-12}
     & \multirow{3}{*}{Riesz regression} & Linear & Covariate & 6.28 & 6.69 & 6.35 & 6.75 & 6.29 & 6.82 & 6.38 & 6.88 \\
     &  & Linear & Regressor & 6.19 & 6.38 & 6.25 & 6.43 & 6.27 & 6.47 & 6.35 & 6.52 \\
     &  & $\Pi$ & --- & 6.19 & 6.34 & 6.22 & 6.37 & 6.31 & 6.43 & 6.36 & 6.46 \\
    \cmidrule(l){2-12}
     & Oracle & --- & --- & 6.23 & 6.54 & 6.27 & 6.59 & 6.30 & 6.65 & 6.36 & 6.69 \\
    \bottomrule
    \end{tabular}
    }
\end{table}

\begin{table}[ht]
    \centering
    \caption{Biases and MSEs of the regression adjustment estimator on the event $\calG_T$ at $T=1000$ and $T=2000$. The columns are the same as in Table~\ref{tab:ra}. The Monte Carlo standard errors are at most $0.0009$ for the bias and $0.18$ for the MSE multiplied by $T$.}
    \label{tab:ra-additional}
    \vspace{2mm}
    \resizebox{\linewidth}{!}{
    \begin{tabular}{llllrrrrrrrr}
    \toprule
    \multirow{3}{*}{Setting} & \multirow{3}{*}{Method} & \multirow{3}{*}{Model} & \multirow{3}{*}{Balancing} & \multicolumn{4}{c}{Homogeneous effect} & \multicolumn{4}{c}{Heterogeneous effect} \\
    \cmidrule(lr){5-8}\cmidrule(lr){9-12}
     & & & & \multicolumn{2}{c}{Bias} & \multicolumn{2}{c}{$T\times$ MSE} & \multicolumn{2}{c}{Bias} & \multicolumn{2}{c}{$T\times$ MSE} \\
    \cmidrule(lr){5-6}\cmidrule(lr){7-8}\cmidrule(lr){9-10}\cmidrule(lr){11-12}
     & & &  & \shortstack{Constant\\effect} & \shortstack{Treatment-\\specific} & \shortstack{Constant\\effect} & \shortstack{Treatment-\\specific} & \shortstack{Constant\\effect} & \shortstack{Treatment-\\specific} & \shortstack{Constant\\effect} & \shortstack{Treatment-\\specific} \\
    \midrule
    \multicolumn{12}{l}{$T=1000$} \\
    \midrule
    \multirow{6}{*}{1} & Equal allocation & --- & --- & 0.001 & 0.001 & 7.38 & 7.38 & 0.001 & 0.001 & 7.45 & 7.45 \\
     & \citet{Kato2020efficientadaptive} & --- & --- & 0.000 & 0.000 & 5.27 & 5.64 & $-0.049$ & 0.001 & 7.77 & 5.71 \\
    \cmidrule(l){2-12}
     & \multirow{3}{*}{Riesz regression} & Linear & Covariate & 0.000 & 0.000 & 5.31 & 5.68 & $-0.048$ & 0.000 & 7.79 & 5.75 \\
     &  & Linear & Regressor & 0.000 & 0.000 & 5.30 & 5.67 & $-0.048$ & 0.001 & 7.74 & 5.74 \\
     &  & $\Pi$ & --- & 0.000 & 0.000 & 5.31 & 5.69 & $-0.048$ & 0.000 & 7.79 & 5.76 \\
    \cmidrule(l){2-12}
     & Oracle & --- & --- & 0.000 & 0.000 & 5.29 & 5.66 & $-0.054$ & 0.000 & 8.37 & 5.73 \\
    \midrule
    \multirow{6}{*}{2} & Equal allocation & --- & --- & 0.000 & 0.000 & 6.84 & 6.85 & 0.000 & 0.000 & 6.90 & 6.91 \\
     & \citet{Kato2020efficientadaptive} & --- & --- & $-0.030$ & $-0.004$ & 7.03 & 6.89 & $-0.063$ & $-0.004$ & 10.34 & 6.92 \\
    \cmidrule(l){2-12}
     & \multirow{3}{*}{Riesz regression} & Linear & Covariate & 0.000 & 0.035 & 5.73 & 7.73 & $-0.033$ & 0.035 & 7.00 & 7.82 \\
     &  & Linear & Regressor & $-0.024$ & $-0.002$ & 6.38 & 6.36 & $-0.057$ & $-0.002$ & 9.23 & 6.39 \\
     &  & $\Pi$ & --- & $-0.014$ & 0.000 & 5.98 & 6.33 & $-0.047$ & $-0.001$ & 8.11 & 6.38 \\
    \cmidrule(l){2-12}
     & Oracle & --- & --- & $-0.026$ & 0.014 & 6.35 & 6.65 & $-0.064$ & 0.014 & 9.95 & 6.70 \\
    \midrule
    \multicolumn{12}{l}{$T=2000$} \\
    \midrule
    \multirow{6}{*}{1} & Equal allocation & --- & --- & 0.001 & 0.001 & 7.34 & 7.34 & 0.001 & 0.001 & 7.41 & 7.41 \\
     & \citet{Kato2020efficientadaptive} & --- & --- & 0.000 & 0.001 & 5.24 & 5.67 & $-0.052$ & 0.001 & 10.71 & 5.73 \\
    \cmidrule(l){2-12}
     & \multirow{3}{*}{Riesz regression} & Linear & Covariate & 0.000 & 0.001 & 5.26 & 5.70 & $-0.051$ & 0.001 & 10.71 & 5.76 \\
     &  & Linear & Regressor & 0.000 & 0.001 & 5.24 & 5.68 & $-0.051$ & 0.001 & 10.63 & 5.73 \\
     &  & $\Pi$ & --- & 0.000 & 0.001 & 5.23 & 5.67 & $-0.051$ & 0.001 & 10.65 & 5.72 \\
    \cmidrule(l){2-12}
     & Oracle & --- & --- & 0.000 & 0.001 & 5.25 & 5.68 & $-0.054$ & 0.001 & 11.22 & 5.74 \\
    \midrule
    \multirow{6}{*}{2} & Equal allocation & --- & --- & 0.000 & 0.000 & 6.91 & 6.91 & 0.000 & 0.000 & 6.96 & 6.97 \\
     & \citet{Kato2020efficientadaptive} & --- & --- & $-0.029$ & $-0.001$ & 7.90 & 6.91 & $-0.065$ & 0.000 & 14.94 & 6.96 \\
    \cmidrule(l){2-12}
     & \multirow{3}{*}{Riesz regression} & Linear & Covariate & 0.000 & 0.038 & 5.74 & 9.43 & $-0.036$ & 0.038 & 8.51 & 9.58 \\
     &  & Linear & Regressor & $-0.028$ & $-0.002$ & 7.41 & 6.41 & $-0.064$ & $-0.002$ & 14.14 & 6.45 \\
     &  & $\Pi$ & --- & $-0.015$ & $-0.001$ & 6.22 & 6.36 & $-0.050$ & $-0.001$ & 10.87 & 6.41 \\
    \cmidrule(l){2-12}
     & Oracle & --- & --- & $-0.026$ & 0.012 & 7.09 & 6.77 & $-0.064$ & 0.012 & 14.20 & 6.83 \\
    \bottomrule
    \end{tabular}
    }
\end{table}

\end{document}